\documentclass[10pt, a4paper, showabstract]{naverlabseurope}

\usepackage{ifthen}
\usepackage{graphicx}
\usepackage{alltt}
\usepackage{xspace}

\usepackage{subcaption}
\usepackage{multirow}

\usepackage{amsmath,amsfonts,bm}

\def\eqref#1{equation~\ref{#1}}
\def\Eqref#1{Equation~\ref{#1}}

\def\1{\bm{1}}

\DeclareMathAlphabet{\mathsfit}{\encodingdefault}{\sfdefault}{m}{sl}
\SetMathAlphabet{\mathsfit}{bold}{\encodingdefault}{\sfdefault}{bx}{n}

\def\gY{{\mathcal{Y}}}

\newcommand{\E}{\mathbb{E}}

\newcommand{\lr}{\eta}

\newcommand{\KL}{D_{\mathrm{KL}}}

\newcommand{\set}[1]{\{#1\}}

\usepackage{amsmath}
\usepackage{amssymb}
\usepackage{amsthm}

\theoremstyle{plain}                          %
\newtheorem{lemma}{Lemma}
\newtheorem{proposition}[lemma]{Proposition}
\newtheorem{corollary}[lemma]{Corollary}

\usepackage{url}

\newcommand{\ie}{\emph{i.e.}}
\newcommand{\eg}{\emph{e.g.}}
\newcommand{\ia}{\emph{i.a.}}

\usepackage{booktabs} %
\usepackage{tabularx}
\usepackage{algorithm}
\usepackage[noend]{algpseudocode}
\algrenewcommand\algorithmicrequire{\textbf{Input:}}
\algrenewcommand\algorithmicensure{\textbf{Output:}}

\newcommand{\cawp}{\textsc{CAP}\xspace}
\newcommand{\grpo}{\textsc{GRPO}\xspace}
\newcommand{\dpg}{\textsc{DPG}\xspace}
\newcommand{\dpgws}{\textsc{DPG-WS}\xspace}
\newcommand{\dpgthreshold}{\textsc{DPG-Step-T}\xspace}
\newcommand{\dpgthresholdfull}{\textsc{DPG-Step-Threshold}\xspace}
\newcommand{\dpgmoment}{\textsc{DPG-Step-M}\xspace}
\newcommand{\dpgmomentfull}{\textsc{DPG-Step-Moment}\xspace}

\newcommand{\scap}{$S_{\textsc{CAP}}$\xspace}
\newcommand{\picap}{$\pi_{\textsc{CAP}}$\xspace}

\newcommand{\any}{$\cdot$}

\usepackage{pifont}

\title{Climbing the Ladder: Quantile-based Curricula for the Distributional Approximation of LLMs under Rare Constraints}
\titlerunning{Climbing the Ladder: Quantile-based Curricula under Rare Constraints}

\correspondingauthor{p.m.ferreira@uva.nl, \{thibaut.thonet, jos.rozen\}@naverlabs.com, marc.dymetman@gmail.com}

\authors{Pedro Ferreira$^{1,*,\dagger}$, Thibaut Thonet$^{2,*}$, Jos Rozen$^{2}$, Marc Dymetman$^{3}$}
\affiliations{$^{1}$Institute for Logic, Language and Computation (ILLC), University of Amsterdam\quad
$^{2}$NAVER LABS Europe\quad
$^{3}$Independent~Researcher\\[0.3cm]
$^{*}$Equal contribution\quad $^{\dagger}$Work done during an internship at NAVER LABS Europe}
\website{}
\makeatletter
\websiteref{\@gobble}
\makeatother

\begin{abstract}
Constraining a language model's outputs while preserving its original distribution can be cast as approximating an energy-based target model, a problem for which Distributional Policy Gradient (DPG) provides a principled solution: it fine-tunes the model on its own samples, reweighted via importance ratios relative to the target.
DPG, however, only learns from policy samples that satisfy the constraint: when the constraint is \emph{rarely} met, training receives almost no signal and policy updates are scarce, preventing the learned policy from approaching the target distribution. We propose to address this issue through a curriculum strategy.
Instead of seeking to approximate the target distribution directly, we use a sequence of intermediate, easier targets interpolating between the base model and the final target, each approximated by DPG initialized with the policy learned at the previous stage.
Given a verifier that scores constraint satisfaction on a continuous scale, we derive these intermediate targets adaptively from the current policy's own samples through upper quantiles, in two variants: progressively stricter thresholds on the score (\dpgthresholdfull), and exponential tilts of the base model with increasing score moments (\dpgmomentfull).
On lexical constraints with base satisfaction rates down to $10^{-6}$, and on personalization constraints defined by a classifier, both variants avoid the collapse and the seed variance of vanilla DPG, and stay closer to the target distribution than a prompting-based approach.
\end{abstract}

\begin{document}

{\renewcommand{\twocolumn}[1][]{#1}\maketitle}

\section{Introduction}
\label{sec:intro}

Large language models (LLMs) are widely used in the context of natural language processing and have been increasingly applied to a range of downstream tasks, including critical domains, such as healthcare, law, and finance \citep{chen2024a,bigeard2025finance,vidgen2026apex,vishwanath2026general}.
As a result, the need to better control and guide the output of these models has become increasingly important, particularly to ensure reliability and alignment with user-defined goals.
These goals, which can be understood as constraints, can vary widely, encompassing aspects such as lexical requirements \citep{khalifa2021distributional,kim2025guaranteed}, stylistic preferences \citep{jang2024personalized,thonet-etal-2025-fast}, or structure requirements \citep{zhou2023instruction,wang2025verifiable}. %
\emph{Controllable text generation} \citep{zhang2023survey,liang2024controllable} refers to the set of techniques that aim to ensure that the output of an LLM adheres to such goals.
However, constraining the output of an LLM in this way can reduce the fluency and diversity of its outputs, and move it far from its original distribution \citep{kumar2022gradient,kim2025guaranteed}.

Among the different approaches for controllable text generation, Distributional Policy Gradient \citep[DPG]{parshakova2019distributional,khalifa2021distributional,korbak2022controlling,korbak2022reinforcement,go2023aligning,kruszewski2026whatever} emerges as a promising training-time approach, in particular, due to its ability to minimize the divergence between the trained policy and the target distribution, which corresponds to the base model restricted to the outputs that meet some desired constraint \citep{khalifa2021distributional,kim2025guaranteed}.
One key aspect of DPG training is that, for a binary constraint, its gradient updates rely only on the samples from the current policy that meet the desired constraint.
Consequently, when the constraint is rarely satisfied by the base model,\footnote{In the remainder of the paper, we will equivalently refer to such constraints as \emph{rare constraints} for the sake of brevity.} DPG might not receive any training signal for several iterations, or possibly no training signal under a realistic budget.

Previous work by \citet{kim2025guaranteed} attempts to address the low constraint satisfaction rate at the beginning of training by starting DPG from a model fine-tuned on samples obtained by prompting the base model to meet the desired constraint (referred to as \textit{warm-start} DPG).
However, prompting can result in samples that are far from the target distribution, as judged by divergence metrics.
For example, \citet{kim2025guaranteed} show that for lexical constraints~--- which correspond to the inclusion of a target word in generated sequences~--- prompting leads to a positional bias, where the desired word appears mostly at the beginning of the output, and to a reduction in the lexical diversity of the generated samples.

In this work, we propose to address the lack of training signal of DPG under rare constraints via a curriculum approach~\citep{curriculum2009bengio}.
In particular, instead of directly approximating the target distribution, which is hard to reach when the constraint is rare, we decompose the problem into a sequence of intermediate target distributions that interpolate between the base model and the final target, and apply DPG iteratively, initializing each stage with the policy obtained at the previous stage.
To build intermediate targets, we assume access to a scalar verifier score $y \mapsto s(y) \in [0,1]$ that measures how close a sequence $y$ is to satisfying the constraint, with $s(y) = 1$ exactly when the constraint holds.
We study two variants:
\emph{(i)} \dpgthresholdfull, where intermediate targets are defined through progressively stricter thresholds on the score; and
\emph{(ii)} \dpgmomentfull, where intermediate targets are exponential tilts of the base model with increasing score moments.
In both variants, the intermediate targets are determined adaptively from the policy samples through a quantile-based procedure, rather than being fixed in advance.

In summary, the main contributions of our work are:
\begin{itemize}
    \item The proposal of a curriculum approach for DPG under rare constraints (Section~\ref{subsec:dpg_curriculum}), in which the final target is approached through a sequence of intermediate targets. Each intermediate target is itself approximated via DPG, and constitutes an easier objective for the policy training. Unlike warm-start DPG \citep{kim2025guaranteed}, which requires a constraint-aware prompt, our proposed curriculum approach is based on a \emph{verifier} that scores the constraint on a continuous scale. It therefore remains applicable when the constraint cannot be easily verbalized.
    \item Two instantiations of this curriculum approach: a threshold-based variant, \dpgthresholdfull (Section~\ref{sec:hard-thresholds}), and a moment-based variant, \dpgmomentfull (Section~\ref{sec:moment-matching-curriculum}). In both cases, the successive target distributions are obtained via a quantile-based approach.
    \item Theoretical grounding for the idealized intermediate targets that each stage approximates: for \dpgthresholdfull, the divergence to the final target decomposes exactly into a sum of per-stage divergences, and for \dpgmomentfull, we show that each stage's target is well-posed and that increasing the target score moment provably brings the corresponding idealized target closer to the final one. Section~\ref{sec:targets-to-policies} discusses how these guarantees relate to the trained policies used in practice.
    \item An extensive evaluation of both variants on lexical constraints (Section \ref{subsec:lexical_constraint}) and on classifier-based personalization constraints (Section \ref{subsec:personalization_constraint}), showing that the curriculum variants avoid the training collapses and high variance that vanilla DPG exhibits on the rarest constraints.
\end{itemize}

\section{Background}
\label{sec:background}

\subsection{Constraints and Energy-based Models}

Our goal is to be able to sample outputs $y$ from a \emph{target distribution} of the form:
\begin{align}
    p(y|x) = \frac{1}{Z_x} a(y|x)\, b(x,y), \label{eq:ebm-binary-constraint}
\end{align}
where $Z_x = \sum_y a(y|x)\, b(x,y)$ is the normalizing partition function.
Here, $a(y|x)$ is our \textit{base model}, an autoregressive language model that given a context $x$ produces an output $y$, and $b(x,y)\in \set{0,1}$ is some \textit{binary constraint}, which indicates whether $y$ satisfies some desired property relative to $x$.
The target distribution $p(y|x)$ can be seen as the base distribution $a(y|x)$ filtered by the constraint $b$, \ie, the distribution of samples from $a$ that satisfy $b$.

A quantity that plays a central role in this work is the \emph{acceptance rate}, $AR_{a(\cdot|x),b} = \mathbb{E}_{y \sim a(\cdot|x)}\,b(x, y)$, that measures the probability that a sample from model $a(\cdot|x)$ satisfies the constraint $b$.
While our specific focus in this work addresses cases where the constraint is rarely met by the base model, our background lies in existing work concerned with a more general question, namely how to sample from an \textit{Energy-based Model} \cite[EBM]{lecun2006ebm}, $P(y|x)$.
An EBM is an unnormalized distribution, defined by a nonnegative function $P(y|x)$ such that $Z_x = \sum_y P(y|x)$ is finite, and associated with the normalized distribution $p(y|x) = \frac{1}{Z_x} P(y|x)$.
In the case of Equation \ref{eq:ebm-binary-constraint}, $P(y|x) = a(y|x)\, b(x,y)$, but EBMs cover more situations, \eg, the exponentially tilted models explored in Section \ref{sec:moment-matching-curriculum}.

\subsection{The Distributional Policy Gradient (DPG) Technique}
\label{subsec:dpg}

\begin{algorithm}
\caption{DPG} \label{algo:dpg}
\begin{algorithmic}[1]
\State $\pi_\theta \gets \pi_0$ \Comment{Initialize current policy, with $\pi_0 = a$,  the base model} \label{algo-line:pi-initialization}
\State{$\hat{Z}\gets 0$} \Comment{Initialize $Z$ estimate}
\For{$m = 1$ to $M$} \Comment{$M$ is the number of steps}
        \State Sample $\{y_i\}_{i=1}^{I} \sim \pi_\theta(\cdot)$ \label{algo-line:dpg-sample-from-pit} \Comment{Sample from the current policy}
        \For {$i =1$ to $I$}
            \State $P_i\gets P(y_i)$ \label{algo-line:dpg-Pi} \Comment{Evaluate under the (unnormalized) target EBM}
            \State $\pi_i\gets \pi_\theta(y_i)$ \label{algo-line:dpg-pii} \Comment{Evaluate under the current policy}
        \EndFor
        \State $\hat{Z} \gets \frac{(m-1)\hat{Z}\ +\ I^{-1} \sum_{i=1}^I \frac{P_i}{\pi_i}} {m} $ \Comment{Global $Z$ estimate (moving average)} \label{algo-line:dpg-Z-estimate}
        \If{$\hat{Z} \neq 0$} \label{algo-line:dpg-if-nonnull-Z}
            \For{$i = 1$ to $I$}
                \State {$\theta \gets \theta + \lr\ \frac{P_i}{\hat{Z} \pi_i} \nabla_\theta \log  \pi_\theta(y_i)$} \label{algo-line:dpg-update} \Comment{Policy update weighted by the importance ratio}
            \EndFor
        \EndIf
\EndFor
\State \textbf{return} $\pi_\theta$
\end{algorithmic}
\end{algorithm}

Given an EBM $P(y|x)$ with associated normalized distribution $p(y|x) = \frac{1}{Z_x}P(y|x)$, DPG \citep[\ia]{parshakova2019distributional,korbak2022controlling} trains a policy $\pi_\theta$ to approximate $p$.
Algorithm \ref{algo:dpg} provides a high-level view of the DPG technique.
For clarity, we focus here on the unconditional case (DPG), where $p(y) = \frac{1}{Z}P(y)$ does not depend on $x$, and present the conditional case~\citep[cDPG]{korbak2022controlling}, with $p(y|x)$ as above, in Appendix~\ref{app:cdpg-algo}.

\subsubsection{Details on Algorithm \ref{algo:dpg}}
\label{sec:dpg_details}

DPG minimizes the forward KL divergence $\KL(p||\pi_\theta)$, or equivalently, the cross-entropy $\mathrm{CE}(p, \pi_\theta) = -\mathbb{E}_{y\sim p} \log \pi_\theta(y)$.
The corresponding gradient~\citep{parshakova2019distributional} is:
\begin{align}
    \nabla_\theta~\mathrm{CE}(p, \pi_\theta)
    = -\mathbb{E}_{y\sim p}~\nabla_\theta \log \pi_\theta(y)
     = -\frac{1}{Z}~\mathbb{E}_{y\sim \pi_\theta} \frac{P(y)}{\pi_\theta(y)} \nabla_\theta \log \pi_\theta(y),
\end{align}
where the second equality is obtained by applying importance sampling with the policy $\pi_\theta$ as the proposal distribution.
Following Algorithm \ref{algo:dpg}, 
at each step a batch of samples is drawn from the current policy (Line~\ref{algo-line:dpg-sample-from-pit}), and each sample is evaluated by the EBM and by the current policy $\pi_\theta$ (Lines~\ref{algo-line:dpg-Pi}-\ref{algo-line:dpg-pii}).
In our case, evaluating the EBM requires evaluating the corresponding sample under the base model $a$ and the desired constraint $b$.
Then, we compute $\hat{Z}$, an estimate of $Z$ obtained by averaging the ratios $P_i/\pi_i$ over a batch, smoothed across steps to reduce variance (Line~\ref{algo-line:dpg-Z-estimate}).
Finally, each sample contributes to the minimization of $\mathrm{CE}(p, \pi_\theta)$ with the term $\nabla_\theta \log  \pi_\theta(y_i)$ weighted by $\frac{P_i}{\hat{Z} \pi_i}$ (Line~\ref{algo-line:dpg-update}), meaning that samples with high probability under the target distribution relative to the current policy are upweighted, while samples with $P(y_i)=0$ do not contribute to parameter updates.

We highlight two properties of DPG.
The first is that it is adaptive. In particular, as the proposal distribution $\pi_\theta$ approaches $p$, the frequency of gradient updates increases, improving training efficiency.
The second is that DPG converges to $p$, which corresponds to the base model $a$ conditioned on the constraint.
In other words, $p$ discards the outputs that violate the constraint and leaves the base model's relative probability among the remaining outputs unchanged --- \ie, $p(y')/p(y) = a(y')/a(y)$ when both $y$ and $y'$ respect the constraint. Equivalently, $p$ is the distribution closest to $a$ (according to the KL metric) among all distributions that fully satisfy the constraint (see Proposition \ref{prop:hardproj} in Appendix \ref{app:moment-curriculum}). 

\subsubsection{Rare Constraints}
\label{subsubsec:rare_constraints}

In our case, with a binary constraint $b$ and focusing on the unconditional case, the EBM is simply defined as $P(y) = a(y)\,b(y)$.
While this situation has previously been considered in \citet{khalifa2021distributional} (where it is referred to as a \emph{pointwise constraint}) and \citet{kim2025guaranteed}, our focus is here on \textit{rare} constraints, namely cases where samples from the base model $a =\pi_0$ rarely satisfy the constraint.
In this case, the $y_i$'s sampled from $\pi_{\theta}$ (Line \ref{algo-line:dpg-sample-from-pit} in Algorithm \ref{algo:dpg}) will, initially, not satisfy the constraint, implying in turn that $P(y_i)$ will be zero, and therefore that the estimate $\hat{Z}$ will stay zero for many iterations (Line \ref{algo-line:dpg-Z-estimate}).
Since the if-condition on Line \ref{algo-line:dpg-if-nonnull-Z} is not met, the policy update on Line \ref{algo-line:dpg-update} will not occur.
This is the challenge that is the specific focus of this work and which we will address in the next section.

\section{Handling Rare Constraints}
\label{sec:method}

When the constraint $b$ is rarely satisfied by the base model, DPG receives almost no training signal: as discussed in Section~\ref{subsubsec:rare_constraints}, its gradient updates only exploit the samples $y$ for which $b(y)=1$, and such samples may never appear within a realistic sampling budget.
We consider two approaches to address this issue.
The first one, a warm-start approach relying on a constraint-aware prompt (Section~\ref{subsec:dpg_warmstart}), does so by displacing the initial policy~--- at the risk of moving it far from the target.
The second one, which is our proposal, leaves the initial policy untouched and instead replaces the single hard approximation problem by a sequence of easier ones. We draft the corresponding curriculum approach in Section~\ref{subsec:dpg_curriculum}. We then detail the two curriculum approaches introduced in this work, \dpgthresholdfull and \dpgmomentfull, in Sections~\ref{sec:hard-thresholds} and~\ref{sec:moment-matching-curriculum}, respectively. Finally, Section~\ref{sec:targets-to-policies} draws the connection between the idealized targets considered in our formalization and those used in practice.

\subsection{A First Approach: Warm-starting DPG with a Constraint-aware Prompt}
\label{subsec:dpg_warmstart}

A first attempt at addressing this problem consists in exploiting the \textit{warm-start} extension of DPG introduced in \citet{kim2025guaranteed}. This consists in the following steps:
\begin{itemize}
    \item[(1)] Defining a constraint-aware prompt (CAP) for the base model, \ie, a prompt that attempts to verbalize the constraint. For example, for a constraint that imposes the presence of the word \textit{amazing} in the output, the prompt might be: ``\textit{Write a text that contains the word `amazing'}.'' 
    \item[(2)] Producing a set of samples \scap from the prompted model. As shown in \citet{kim2025guaranteed}, this approach tends to produce outputs that follow the constraint,\footnote{At least when the constraint can be easily verbalized in a prompt, as in the aforementioned lexical example.} but the distribution of these outputs can be far, in terms of KL divergence, from the target distribution.
    \item[(3)] Using this \scap set to train the base model into a policy \picap via supervised fine-tuning in order to shift its output distribution mass towards \scap, leading to a \picap that satisfies the constraint $b$ more often than the base model did.
    \item[(4)] Applying DPG's Algorithm \ref{algo:dpg}, substituting the policy initialization $\pi_0 = a$ on Line \ref{algo-line:pi-initialization} with $\pi_0 = \pi_{\textsc{CAP}}$.
\end{itemize}

The benefit of the warm-start approach is that the initial policy \picap provides a larger number of samples $y_i$ (Line \ref{algo-line:dpg-sample-from-pit}) that satisfy the constraint, and hence such that $P_i=P(y_i) > 0$.
This implies that after Line \ref{algo-line:dpg-Z-estimate} we obtain $\hat{Z}>0$, a condition which is maintained going forward, and that the condition on Line \ref{algo-line:dpg-if-nonnull-Z} is met, meaning that $\theta$ is updated (Line \ref{algo-line:dpg-update}).
In other words, the warm-start approach is a way to ensure that the DPG technique gets some training signal early on.
However, there exist constraints that can be assessed at training time but have no faithful verbal description that the model could act upon --- for instance, a constraint defined by a style classifier trained on a reference corpus (\eg, to match a given author's style) --- for which this approach would lack a suitable warm start.
Furthermore, it is possible that \picap diverges severely from the target $p$, making it difficult for DPG to recover a policy close to $p$.
To avoid these issues, we now describe a curriculum approach in which we seek to obtain training signal early, as the warm start does, but without requiring a verbalization of the constraint, nor moving the initial policy away from the base model.

\subsection{Towards a DPG-based Curriculum Approach}
\label{subsec:dpg_curriculum}

\subsubsection{Relaxing the Constraint: The Two-stage Case}
\label{sec:two-stage}

Consider, as a motivating example, a target model $p(y) \propto a(y)\, b(y)$ in which a sample from $a$ satisfies the constraint $b$ with probability $AR_{a,b}=10^{-6}$.
Producing a single sample from $p$ by drawing from $a$ and keeping only the outputs that satisfy $b$ then costs around $10^{6}$ draws on average.
This makes $a$ an impractical sampler for $p$, and, as discussed in Section~\ref{subsubsec:rare_constraints}, it makes $p$ a difficult target for DPG to reach starting at $a$.

Suppose now that we are able to find some binary constraint $b_1(y)$ such that:

\begin{enumerate}
    \item $b_1$ is a \textit{relaxation} of $b$, namely $\forall y\in\gY: b(y)=1 \Rightarrow b_1(y)=1$,\footnote{Such relaxation will sometimes be denoted as $b \Rightarrow b_1$ in the remainder, for the sake of brevity.} with $\gY$ the set of possible outputs;
    \item  $AR_{a,b_1} = \E_{y\sim a}\,b_1(y) = 10^{-3}$, \ie, $b_1$ is much more frequent than $b$ for samples from $a$.
\end{enumerate}

We then define the \emph{intermediate} target $p_1(y)\propto a(y)\, b_1(y)$. Target samples could, in principle, be produced in two stages:
(1) we sample from $a$ and collect the samples that satisfy $b_1$, in other words, samples from $p_1$; and
(2) for each of those samples, we check whether it actually satisfies the constraint $b$ and if so output it.

\paragraph{Validity of the two-stage procedure.}
It is easy to see that this procedure actually produces samples distributed according to $p$.
Stage~1 produces samples according to $p_1(y) = \frac{1}{Z_1} a(y)\, b_1(y)$, and stage~2 filters them by $b$, producing samples according to $p_2(y) = \frac{1}{Z_2} p_1(y)\, b(y)$, where $Z_1$ and $Z_2$ are the respective normalizing constants.
Substituting the former into the latter, and using $b_1(y)\, b(y) = b(y)$, corresponding to the relaxation $b_1$ being ``absorbed'' by the stricter $b$, gives
\begin{align}
    p_2(y) =  \frac{1}{Z_1\, Z_2}\, a(y)\, b_1(y)\, b(y) =  \frac{1}{Z_1\, Z_2}\, a(y)\, b(y).
\end{align}
Summing over $y$ and using $\sum_y p_2(y) = 1$ then identifies the product of the two normalizers,
\begin{align}
    Z_1\, Z_2 = \sum_y a(y)\, b(y) = Z, \label{eq:Z_Z1_Z2}
\end{align}
where $Z$ is the normalizer of the final target $p(y) \propto a(y)\, b(y)$, \ie, $p(y) = \frac{1}{Z} a(y)\, b(y)$.
Substituting back gives $p_2 = p$: the two-stage procedure does produce samples from the target.

\paragraph{Decomposition of the acceptance rate.}
The identity from \Eqref{eq:Z_Z1_Z2} becomes informative once we notice that these normalizers are themselves acceptance rates: $Z=\E_{y \sim a}\,b(y)=AR_{a,b}$, $Z_1=\E_{y \sim a}\,b_1(y)=AR_{a,b_1}$ and $Z_2=\E_{y \sim p_1}\,b(y)=AR_{p_1,b}$. \Eqref{eq:Z_Z1_Z2} can thus be rewritten as
\begin{align}
        AR_{a,b} = AR_{a,b_1}\cdot AR_{p_1,b}. \label{eq:AR_AR1_AR2} 
\end{align}
The value of the two-stage procedure then lies in its \textit{decomposition} of the problem: it splits a single sampling problem of difficulty $AR_{a,b} = 10^{-6}$ into two problems of difficulty $10^{-3}$ each~--- assuming one has access to $p_1$ (or its approximation) in stage~2.

Before turning this observation into a procedure, it is useful to restate \Eqref{eq:AR_AR1_AR2} in terms of the KL divergence, which is the metric optimized by DPG.
We note that
\begin{align}
    \KL(p\|a) = \E_{y \sim p} \log\frac{p(y)}{a(y)} = \E_{y \sim p} \log\frac{a(y)\, b(y)}{Z\, a(y)} = - \log Z = -\log AR_{a,b}.
\end{align}
Applying a similar derivation with the two other acceptance rates of \Eqref{eq:AR_AR1_AR2}, we obtain $\KL(p\|p_1) = -\log AR_{p_1,b}$ and $\KL(p_1\|a) = -\log AR_{a,b_1}$, so that taking $-\log$ on both sides of the multiplicative identity from \Eqref{eq:AR_AR1_AR2} turns it into an additive one:
\begin{align}
    \KL(p\|a) = \KL(p\|p_1) + \KL(p_1\|a). \label{eq:pythagore}
\end{align}
We further provide an information-geometric interpretation of this identity in Section~\ref{sec:connection-pythagore}.

\paragraph{A two-stage DPG approximation of $p$.} Instead of directly trying to approximate $p$ via DPG starting from the initial policy $a$, we first apply DPG to approximate the intermediate target $p_1$, obtaining a policy $\pi_1 \approx p_1$, and then run DPG again towards $p$, using $\pi_1$ as the initial policy.
The two identities from \Eqref{eq:AR_AR1_AR2} and \Eqref{eq:pythagore} motivate why this two-stage approximation should help. In our running example with $AR_{a,b}=10^{-6}$, sampling from $p_1$ satisfies $b$ a thousand times more often than sampling from $a$ does, by \Eqref{eq:AR_AR1_AR2}, and, equivalently, $p_1$ lies strictly closer to $p$ than $a$ does, since \Eqref{eq:pythagore} with $\KL(p_1\|a) > 0$ gives $\KL(p\|p_1) < \KL(p\|a)$.

One caveat should be stated on the proposed procedure.
Equations~\ref{eq:AR_AR1_AR2} and \ref{eq:pythagore} are identities about the intermediate \textit{target} $p_1$, whereas what the first DPG stage actually provides is a policy $\pi_1$, and it is $AR_{\pi_1,b}$, not $AR_{p_1,b}$, that governs the second stage.
The two coincide only if $\pi_1 = p_1$, which the limited descriptive power of the parametric family $\pi_\theta$ puts out of reach in practice.
We therefore rely on $\pi_1$ inheriting the improvement approximately, as it does in our experiments; we return to this gap in Section~\ref{sec:targets-to-policies}.

\subsubsection{An Information-geometric View}
\label{sec:connection-pythagore}

The identity from \Eqref{eq:pythagore} is an instance of the Pythagorean identity in Information Geometry \citep{CsiszarShields2004}, which has been similarly used in \citet{khalifa2021distributional} and \citet{kim2025guaranteed}. Beyond providing an alternative justification, this view explains \textit{why} the decomposition holds, and allows us to generalize it to more than two stages.

\begin{figure}[t]
    \centering
    \includegraphics[width=0.85\linewidth]{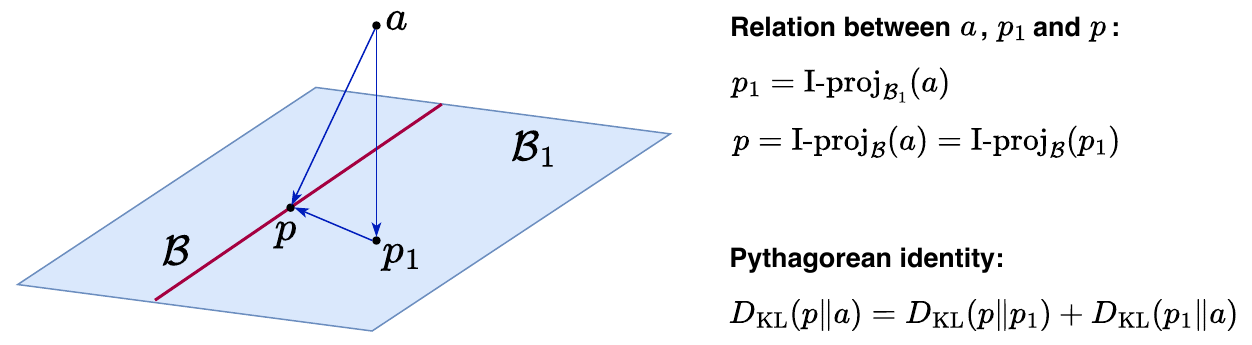}
    \caption{\textbf{Pythagorean identity in Information Geometry.} This identity relates the base model $a$, the intermediate target $p_1$, and the final target $p$. $\mathcal{B}_1$ is the manifold of distributions satisfying the constraint $b_1$, $\mathcal{B}$ the sub-manifold of $\mathcal{B}_1$ satisfying the constraint $b$; $p_1$ is the I-projection of $a$ on $\mathcal{B}_1$, and $p$ is both the I-projection of $a$ on $\mathcal{B}$ and the I-projection of $p_1$ on $\mathcal{B}$.}
    \label{fig:pythagore1}
\end{figure}

In this reading, illustrated in Figure~\ref{fig:pythagore1}, $p$ is interpreted as the \textit{I-projection} of $a$ onto the manifold of distributions over $\gY$ that satisfy the constraint $b$ everywhere, denoted as $\mathcal{B} = \{q: \forall y\in \gY,\, q(y)>0 \Rightarrow b(y)=1\}$,
where the I-projection of $a$ onto a set of distributions is the element $q$ of that set which minimizes $\KL(q\|a)$. In the case of a manifold such as $\mathcal{B}$, defined by a hard constraint $b$, it can be shown that the I-projection of $a$ is identical to our distribution $p$ (see Proposition~\ref{prop:hardproj} in Appendix~\ref{app:moment-curriculum}).

The relaxed constraint $b_1$ defines in the same way a larger manifold $\mathcal{B}_1 = \{q: \forall y\in \gY, \, q(y)>0 \Rightarrow b_1(y)=1\} \supset \mathcal{B}$, onto which $p_1$ is the I-projection of $a$. The Pythagorean identity says that for any distribution $q\in \mathcal{B}_1$, one has $\KL(q\|a) = \KL(q\|p_1) + \KL(p_1\|a)$. Taking $q=p$, which is legitimate because $p\in \mathcal{B} \subset \mathcal{B}_1$, recovers exactly \Eqref{eq:pythagore}.

Additionally, the transitivity property of I-projections \citep{Csiszar1975} implies that $p$ is both the I-projection of $a$ onto $\mathcal{B}$ and the I-projection of $p_1$ onto $\mathcal{B}$, a fact also illustrated in Figure~\ref{fig:pythagore1}. This property, which we exploit next, makes the two-stage argument iterable.

\subsubsection{More than Two Stages: The DPG Ladder Curriculum}
\label{sec:ladder}

The two-stage DPG approximation process introduced previously can be generalized to $n\geq 2$ stages.
Suppose that we have binary constraints $b_1, \ldots, b_n$ with $b_n = b$ and $b_{i+1} \Rightarrow b_i, \forall i\in \{1,\ldots,n-1\}$, and let $p_0 = a$ and $p_i\propto a\cdot b_i$, so that $p_n = p$.
Note that this index numbers intermediate \textit{targets}, each obtained by filtering the base model $a$, and not the successive stages of the sampler of Section~\ref{sec:two-stage}.
Iterating the argument of Section~\ref{sec:connection-pythagore} along the nested manifolds $\mathcal{B}_1 \supset \ldots \supset \mathcal{B}_n$ turns \Eqref{eq:pythagore} into a telescoping sum:
\begin{align}
    \KL(p_n\|p_0) = \KL(p_n\|p_{n-1}) + \KL(p_{n-1}\|p_{n-2})+ \ldots  + \KL(p_1\|p_0). \label{eq:pythagore_n}
\end{align}

\begin{figure}
    \centering
    \includegraphics[width=0.75\linewidth]{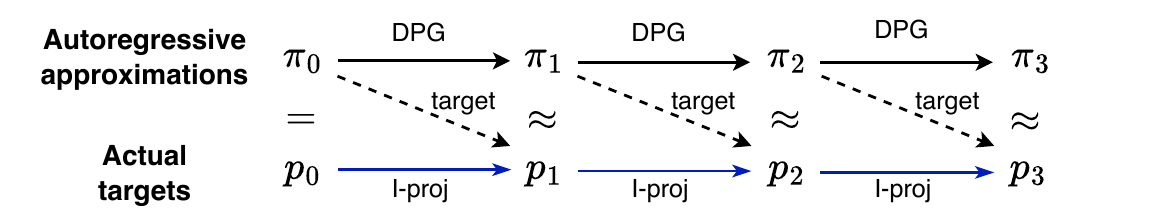}
    \caption{\textbf{Ladder curriculum with I-projections.} Illustrated for $n=3$ stages, with the final target $p=p_3$. At each stage $i$, $p_i$ is the target of the DPG approximation, and the resulting policy is $\pi_i$. This policy is then used as the initialization for the next DPG stage. The first policy $\pi_0$ is  equal to $p_0=a$. In Section~\ref{sec:hard-thresholds}, this approach is applied to the binary constraint case with $p_i(y)\propto a(y)\, b_i(y)$, where $b_i$ is a binary constraint; in the later Section \ref{sec:moment-matching-curriculum} introducing a moment-based version of the curriculum, it will be applied to exponentially tilted models of the form $p_i(y)\propto a(y)\, e^{\lambda_i s(y)}$.}
    \label{fig:ladder1}
\end{figure}

This identity suggests the following procedure, illustrated in Figure~\ref{fig:ladder1}. Instead of trying to approximate the target $p \propto a\cdot b$ directly with an autoregressive policy, we decompose the rare constraint $b$ into a sequence of progressively stricter constraints $b_1, \ldots, b_n = b$, yielding the intermediate targets $p_i$. Then, iteratively for $i = 0, \ldots, n-1$:
\begin{enumerate}
    \item We initialize $\pi_\theta$ (Line \ref{algo-line:pi-initialization} of Algorithm \ref{algo:dpg}) with the policy $\pi_i$ obtained at the previous stage, starting from $\pi_0 = a$.
    \item We run DPG to approximate the target $p_{i+1}$, yielding the policy $\pi_{i+1}$.
\end{enumerate}

Each step of this ladder is easier than the direct problem, for the reason given in Section~\ref{sec:two-stage} applied stage by stage. In the ideal case where $\pi_i$ were exactly equal to $p_i$, we would have $AR_{\pi_i,b_{i+1}} = AR_{p_i,b_{i+1}} = e^{- \KL(p_{i+1}\|p_i)}$,\footnote{This is Proposition~\ref{prop:hardproj} (Appendix~\ref{app:moment-curriculum}) applied with base distribution $p_i$ in place of $a$, and constraint $b_{i+1}$ in place of $b$.} so that the smaller the divergence between two consecutive targets, the better the acceptance rate, and hence the training signal, at the beginning of the corresponding DPG stage.
By \Eqref{eq:pythagore_n}, these per-stage divergences sum to the single large gap $\KL(p\|a)$, meaning that the curriculum does not remove that gap, but rather spreads it over $n$ tractable steps.

\subsubsection{Scores and Thresholds}
\label{sec:scores_and_thresholds}

In order to apply the procedure just sketched, we must find a way to build intermediate binary constraints $b_i$ with $b_n = b$ and $b_i$ weaker than $b_{i+1}$, \ie, $\forall y \in \gY: b_{i+1}(y) = 1 \Rightarrow b_i(y)=1$. 

One generic way of doing that is to introduce some \textit{score} $s(y)\in [0,1]$,\footnote{We assume here that the maximum score value is 1 for the sake of simplicity and without loss of generality. In our experiments described in Section~\ref{sec:experiments}, all our scores lie instead in $[0,5]$ to be consistent with the 5-point verifier adopted in Section~\ref{subsec:personalization_constraint}.} where $b(y)=1 \Leftrightarrow s(y)=1$,\footnote{We assume in the remainder that there always exists at least one $y$ such that $b(y)=1$, and hence $s(y)=1$. \label{footnote:exists_s_y=1}}
and where $s(y') > s(y)$ can be read as \textit{$y'$ is closer to satisfying $b$ according to $s$ than $y$}. 

Then, for any threshold value $\tau \in [0,1]$, the score defines a binary \textit{threshold-based} predicate $b_{(\tau)}$ through
\[
b_{(\tau)}(y) = 
\begin{cases} 
1 & \text{if } s(y)\geq \tau ,\\
0 & \text{otherwise.}
\end{cases}
\]
We then have $b_{(1)}=b$, and  $b_{(\tau')}\Rightarrow b_{(\tau)}$ for $\tau'\geq \tau$. 
Thus, defining thresholds $\tau_1 < \tau_2 < \ldots < \tau_n = 1$ and setting $b_i = b_{(\tau_i)}$ yields a sequence $b_1, \ldots, b_n$ with $b_{i+1} \Rightarrow b_i$ and $b_n = b$, exactly as required by the ladder curriculum introduced previously. 

This scheme can be applied to various situations and use cases. To give a simple example that will be further detailed in Section~\ref{subsec:lexical_constraint}, we suppose that $b$ is a lexical constraint that is satisfied in sequence $y$ if and only if a rare word $w^*$ appears in $y$. Then the score $s(y)$ could measure the maximum \textit{semantic} similarity of $w^*$ with any word from $y$; this score would be equal to $1$ when $w^*$ actually appears in $y$, and close to $1$ when some word from $y$ shares similar semantics with $w^*$. An intermediate target $p_i$, and the corresponding policy $\pi_i$, would eliminate sequences that would not display any word sufficiently similar to $w^*$, making it easier for the following stages to focus more and more on generating promising sequences.

Now that we have introduced the general principles of our ladder curriculum and detailed how intermediate constraints can be defined via a thresholded score, we describe in the next section our first DPG-based curriculum instance and elaborate how we set score thresholds $\tau_i$ in a data-driven fashion.

\subsection{\dpgthresholdfull: A Quantile-based Curriculum with Data-driven Thresholds}
\label{sec:hard-thresholds}

As described in the previous section, we assume here having access to some scoring function $y \mapsto s(y)$ that captures some partial degree of fulfillment for constraint $b$. Then, in order to apply our ladder curriculum approach, we require a sequence of thresholds $\tau_1, \tau_2,..., \tau_n=1$. One way to do that would be to take, \eg, $n=4$, and systematically divide the interval $[0,1]$ uniformly, with $\tau_1=\frac{1}{4}, \tau_2=\frac{1}{2}, \tau_3=\frac{3}{4}, \tau_4 = 1$, yielding 4 stages of DPG training. However, depending on the actual constraint $b$, and on the shape of the score $s$, this could result in highly different behaviors. For instance, it might be the case that the constraint $b_1$, imposing a score larger than $\frac{1}{4}$, would mostly be met already with the base model $p_0=a$, and that training DPG on this constraint would be a waste of resources; or it could be that moving from $\frac{1}{2}$ to $\frac{3}{4}$ would be extremely difficult, because only very few samples passing the threshold $\frac{1}{2}$ would also pass the threshold $\frac{3}{4}$.

It seems therefore preferable to adopt a data-driven approach to determine the thresholds. The efficiency of each DPG stage, namely initializing with $\pi_i$ and trying to approximate the target $p_{i+1}$, depends on a balance between two failure modes. On the one hand, the goal must not be too hard: enough of the samples from $\pi_i$ must meet the next constraint $b_{i+1}$ for DPG to receive sufficient training signal in the initial steps of the stage. On the other hand, it must not be too easy either, or the stage is wasted on a $\pi_{i+1}$ that only improves trivially over $\pi_i$. Such a balance seems difficult to obtain \textit{a priori}, but the following data-driven quantile-based approach seeks to address this.

\paragraph{Quantile-based thresholds.} 
The idea consists in selecting a certain hyperparameter $\alpha$ (\eg, $\alpha = 0.01$) such that the next threshold $\tau_{i+1}$ is estimated based on a set of samples from $\pi_i$, so that the score $\tau_{i+1}$ is reached by the $\alpha$-upper quantile (\ie, top $1\%$ with respect to $s$) of this set.\footnote{In the experiments of Section~\ref{sec:experiments}, we report this hyperparameter in its percentile form $100(1-\alpha)$, so that $\alpha=0.01$ and $\alpha=0.001$ appear there as quantiles of $99.0$ and $99.9$ respectively.} In this way, $1\%$ of the samples used by DPG in its initial steps will produce usable signal, allowing it to progress at a reasonable pace, while at the same time aiming for a $\pi_{i+1}$ which eliminates around $99\%$ of the samples from $\pi_i$.\footnote{At least under the assumption that $\pi_{i+1}$ is close enough to $p_{i+1}$, which does eliminate those $99\%$.}
The hope is then that after $n$ such stages, only the top $\alpha^{n}$ quantile from $a$ is retained, allowing the approach to dig into the highly scarce regions of $a$ that meet the constraint $b$, even when $b$ is very rare.

\begin{figure}[t]
  \centering
  \includegraphics[width=0.9\linewidth]{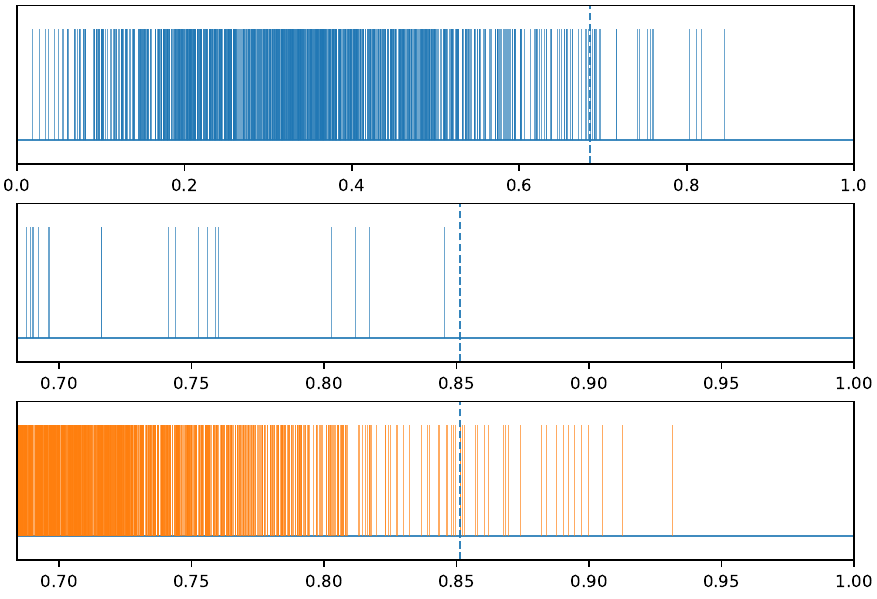}
 \caption{\textbf{Incremental quantiles}. In this simulation, we generate scores $s\in [0,1]$ according to the distribution $B = \mathrm{Beta}(3,\,5.67)$, which has mean $\mu_0 \approx 0.346$. The \textbf{top} panel shows a rug plot of $1000$ points sampled from $B$, and the dashed vertical line indicates the exact quantile score of distribution $B$ with $\alpha=0.02$, namely $Q_{1-\alpha}\approx 0.684$. In the drawn sample set, around $20$ points are beyond this threshold. The \textbf{middle} panel is a zoom-in on the interval over the threshold, and the dashed line in this panel indicates the iterated exact quantile of distribution $B$ using $\alpha^2$, corresponding to $Q_{1-\alpha^2} \approx 0.851$. The current sample set of 1000 points from $B$ happens to produce no point in this second quantile, implying that we cannot access samples from $B$ that are in the far tail. The \textbf{bottom} panel shows 1000 points resampled from the conditional distribution $B(\cdot \mid s\ge Q_{1-\alpha})$ over the same interval as the middle panel. This time, around 20 points again appear over the iterated quantile $Q_{1-\alpha^2} \approx 0.851$. Relative to $B$, $\mu_1 = \mathbb{E}[s \mid s\ge Q_{1-\alpha}] \approx 0.736$ and $\mu_2 =\mathbb{E}[s \mid s\ge Q_{1-\alpha^2}] \approx 0.874$, showing that we are iteratively shifting the mass of the empirical distribution towards the score of $1$, and thereby reaching rarer and rarer points.} \label{fig:tail-zoom-resample-alpha002}
\end{figure}

The approach is illustrated in Figure~\ref{fig:tail-zoom-resample-alpha002}, with a simulation based on a Beta distribution over the scores, which produces rare samples close to $1$. Unlike the policies $\pi_i$ encountered in practice, this distribution is fully known, so its quantiles can be computed exactly here rather than estimated from samples.
We refer to the resulting approach as \dpgthresholdfull; its pseudocode is provided in Algorithm \ref{algo:dpg-step} of Appendix~\ref{app:dpg-step-t-algo}.\footnote{It is important to note that this technique is invariant to monotonic transformations of the score function $s(y)$: if $s'(y)$ is such that $s(y) < s(y') \Leftrightarrow s'(y) < s'(y')$, then the process is exactly the same with $s'$ as with $s$.}

\subsection{\dpgmomentfull: A Soft Version of the Quantile-based Curriculum via Moment Matching}
\label{sec:moment-matching-curriculum}

The method described in the previous section, based on binary constraints obtained from score thresholds, has the potential issue that, for any given stage, it treats completely differently those $y$'s that are just below the threshold and those just above it, although such outputs may be semantically close. In order to avoid this discontinuity, while preserving the data-driven approach enabled by quantiles, we devise a soft variant for the proposed curriculum.

\paragraph{From hard constraints to soft constraints.}
The threshold-based binary constraints $b_{(\tau)}$ lead to EBMs of the form $P_{(\tau)}(y) = a(y)\, b_{(\tau)}(y)$, where $P_{(\tau)}(y) = 0$ when $s(y)$ is below the threshold $\tau$. This corresponds to an instance of what \cite{khalifa2021distributional} call a \textit{pointwise} (\ie, binary) constraint. The DPG algorithm, however, can also be applied to soft constraints, referred to as \textit{distributional} in \cite{khalifa2021distributional}. This allows us to replace the threshold-based binary predicate by a smooth function of the score, defining the following EBM:
\begin{align}
    P_{\lambda}(y) = a(y)\, e^{\lambda\, s(y)},
    \label{eq:soft-ebm}
\end{align}
where $\lambda \in \mathbb{R}$ is a scalar coefficient. 
This EBM corresponds to a one-parameter exponential family \citep{WainwrightJordan2008,Brown1986}, with normalized distribution  $p_\lambda(y) = \frac{1}{Z_\lambda}\ P_\lambda(y)$, where $Z_\lambda = \sum_y a(y)\, e^{\lambda\, s(y)}$, and where $\lambda$ is called the \textit{natural parameter} of the distribution $p_\lambda$. Such a $p_\lambda$ is sometimes referred to as an \textit{exponential tilt} of the base model $a$. 

In the EBM defined in \Eqref{eq:soft-ebm}, the factor $e^{\lambda\, s(y)}$ is smooth relative to $s(y)$, which contrasts with the binary predicate $b_{(\tau)}(y)$. Let us denote $\mu(\lambda) = \E_{y \sim p_\lambda} s(y)$ the mean score under $p_\lambda$, and $\mu_0 = \mu(0) = \E_{y \sim a} s(y)$ the mean score for the base model itself. While $\lambda = 0$ corresponds to $p_\lambda=a$, a large positive value of $\lambda$ corresponds to a distribution $p_\lambda$ that puts little mass on those $y$'s that violate the constraint $b$, and large mass on those $y$'s that satisfy it, for which $s(y)=1$. When $\lambda$ tends to infinity, it can be shown that $p_\lambda$ tends to the final target $p\propto a\cdot b$ (see Proposition~\ref{prop:limit} in Appendix~\ref{app:moment-curriculum}).

\paragraph{A moment-based curriculum.}
By analogy with the threshold-based strategy from \dpgthresholdfull, one can design a curriculum by considering a sequence $\lambda_0=0 < \lambda_1 < \ldots < \lambda_i < \ldots$, with one DPG stage per value. The general approach is then identical to the one depicted in Figure~\ref{fig:ladder1}, but this time with $p_i(y) = p_{\lambda_i}(y) \propto a(y) e^{\lambda_i s(y)}$ instead of $p_i(y)\propto a(y) b_i(y)$. As we will further detail, the I-projection reading of that figure applies equally to the threshold-based and to the moment-based curricula.
However, as with the thresholds $\tau_i$'s, the question of how to determine the $\lambda_i$'s in a data-driven manner arises again.\looseness=-1

\begin{figure}[t]
    \centering
    \includegraphics[width=0.6\linewidth]{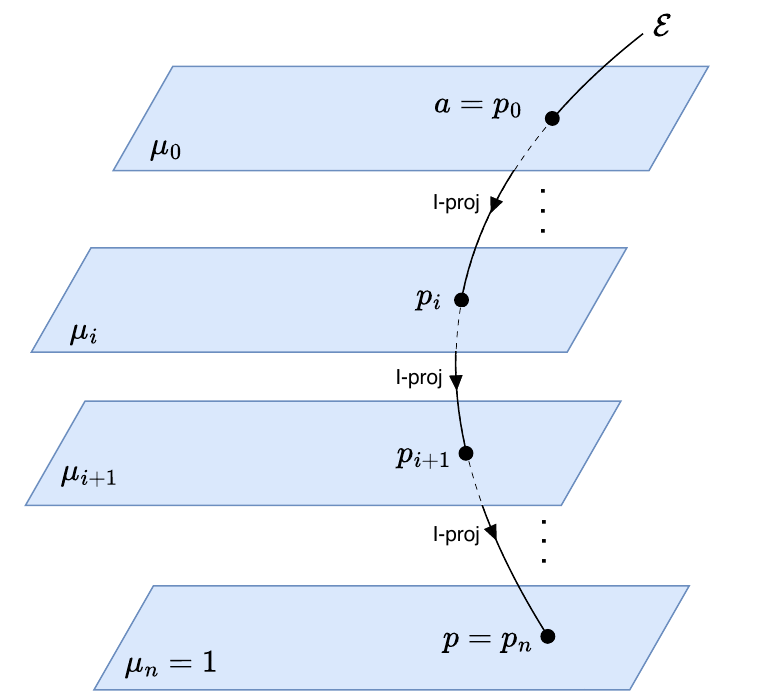}
    \caption{\textbf{Moment-based curriculum.} The actual target distribution is $p$, which is the I-projection of the base model $a$ to the $\mu=1$ manifold of distributions having a score moment of $1$. $\mathcal{E}$ is the exponential family of distributions $p_\lambda(y)\propto a(y) e^{\lambda s(y)}$. $\mu_0$ is the score moment of $a$ and $\mu_i$ is an intermediary moment with $\mu_0<\mu_i<1$, and $p_i$ is the I-projection of $a$ to the $\mu_i$ manifold. $p_{i+1}$ is simultaneously the I-projection of $a$ to the $\mu_{i+1}$ manifold and the I-projection of $p_i$ to this manifold, which is key to the incremental approach, with $\KL(p\|p_{i+1})$ being smaller than $\KL(p\|p_{i})$.}
    \label{fig:moments-iprojs}
\end{figure}

Figure~\ref{fig:moments-iprojs} provides a geometric illustration of the procedure. Each $p_{\lambda_i}$ is the I-projection of $a$ onto the manifold of distributions whose score moment equals $\mu_i = \mu(\lambda_i)$, so that an intermediate target may equivalently be specified by its natural parameter $\lambda_i$ or by its score moment $\mu_i$. The construction below relies on three properties of this family:
\begin{enumerate}
    \item[(i)] $p_{\lambda_{i+1}}$ is simultaneously the I-projection of $a$ and of $p_{\lambda_i}$ onto the $\mu_{i+1}$ manifold (see Proposition~\ref{prop:tilt-iproj} in Appendix~\ref{app:moment-curriculum}), so that the next target is the same whichever member of the family we tilt from;
    \item[(ii)] Raising the target moment always brings us closer to the final target, $\KL(p\|p_{\lambda_{i+1}}) < \KL(p\|p_{\lambda_i})$ (see Proposition~\ref{prop:monoprogress} in Appendix~\ref{app:moment-curriculum}), which is the counterpart for this variant of the telescoping identity from \Eqref{eq:pythagore_n};
    \item[(iii)] $\lambda \mapsto \mu(\lambda)$ is continuous and strictly increasing, so each attainable target moment is realized by exactly one $\lambda$ (see Lemma~\ref{lem:logpartition}, Proposition~\ref{prop:mono} and Corollary~\ref{cor:lambdamu} from Appendix~\ref{app:moment-curriculum}).
\end{enumerate}
The first of these lets us compute the next target from the current stage's own samples, the second makes the curriculum monotone, and the third guarantees a unique $\lambda_{i+1}$ for every attainable target moment.

\paragraph{Determining the next target via quantiles.}
The solution we propose for choosing the next target is again based on data-driven quantiles, and mirrors the threshold case step for step. As earlier, we define a hyperparameter $\alpha$, such as $\alpha = 0.01$. At each stage, we start from a policy $\pi_i$, draw a set of samples $S_i = S_{\pi_i}$ from $\pi_i$, and select the $\alpha$-upper quantile subset $S_{i,\alpha}$ from this set. However, instead of determining the threshold score $\tau_{i+1}$ that delimits that subset from the rest, we compute the \textit{mean} of the scores in the subset,\looseness=-1
\begin{align}
    \mu_{i+1} = \frac{1}{|S_{i,\alpha}|}\sum_{y\in S_{i,\alpha}} s(y),
\end{align}
namely its first \textit{moment}, hence the name of the method (see Figure~\ref{fig:tail-zoom-resample-alpha002} for a simulated example showing $\mu_0,\mu_1, \mu_2$), and we take $\mu_{i+1}$ as the score moment defining the next target. Being the mean over an upper quantile of the scores of $\pi_i$, the value $\mu_{i+1}$ exceeds the score moment of $\pi_i$ itself and it is an attainable target, corresponding by property (iii) to a unique natural parameter $\lambda$.
Similarly to the case of the quantile-based threshold curriculum, the moment-based procedure thus gives each DPG stage $i+1$ a goal corresponding to a higher $s(y)$ moment, that is more demanding than what $\pi_{i}$ already attains on average, but only by as much as $\pi_i$'s own upper quantile.

\paragraph{Mapping $\mu_{i+1}$ to $\lambda_{i+1}$ with moment matching.}
It remains to convert the target moment $\mu_{i+1}$ into a natural parameter, which is the standard procedure of \textit{moment matching} in exponential families \citep{CsiszarShields2004,WainwrightJordan2008}.
Carrying this out directly against the base model would require evaluating $\mu(\lambda) = \E_{y \sim p_\lambda} s(y)$ for tilts of $a$, which a sample from $a$ cannot support, since such a sample contains essentially no points in the high-score tail that dominates this expectation at the values of $\lambda$ we need.
By property (i), the next target is the I-projection of $p_i$ just as much as of $a$, so we may equally tilt relative to the current stage, and run the moment matching on the sample $S_i$ already drawn at this stage, 
using $p_i$ rather than $a$ as the base distribution (in practice $\pi_i$ in place of $p_i$, as discussed in Section~\ref{sec:targets-to-policies}).
Concretely, $\bar{\lambda}_{i+1}$ is chosen so that $\pi_i(y)\, e^{\bar{\lambda}_{i+1}\, s(y)}$, once normalized, has mean score $\mu_{i+1}$.
This yields a parameter $\bar{\lambda}_{i+1}$ used for tilting $p_i$, from which the parameter to use for tilting $a$ follows by a simple addition: since $p_{i+1}(y) \propto p_i(y)\, e^{\bar{\lambda}_{i+1}\, s(y)}$ and $p_i(y)\propto a(y)\, e^{\lambda_i\, s(y)}$, we have $p_{i+1}(y) \propto a(y)\, e^{(\lambda_i+ \bar{\lambda}_{i+1})s(y)}$, and therefore
\begin{align}
    \lambda_{i+1} =  \lambda_i+ \bar{\lambda}_{i+1}. \label{eq:lambda_shift}
\end{align}
In the case of a one-parameter family such as the one we have, the search for $\bar{\lambda}_{i+1}$ can be done by a simple binary search (see Corollary~\ref{cor:lambdamu} and Proposition~\ref{prop:bisection} from Appendix~\ref{app:moment-curriculum}), well-posed by property (iii). Each evaluation of the score moment required by the binary search is obtained as a self-normalized importance sampling estimate over that same sample set, reweighting each $y \in S_i$ by $e^{\bar{\lambda}\, s(y)}$, so that no further sampling is needed as $\bar{\lambda}$ varies. The full procedure is described in Algorithm~\ref{algo:moment-matching} from Appendix~\ref{app:dpg-step-m-algo}.

We refer to the resulting approach as \dpgmomentfull and provide its pseudocode in Algorithm~\ref{algo:dpg-soft-step} of Appendix~\ref{app:dpg-step-m-algo}. In practice, the curriculum is not run by letting $\lambda$ grow without bound: it proceeds until the upper-quantile moment reaches a target value $\mu_{\text{target}}$, or until the stage budget is exhausted, and the final stage then targets the hard constraint $P = a\cdot b$ directly.

\subsection{From Intermediate Targets to Policies}
\label{sec:targets-to-policies}

Both variants have been presented in terms of the intermediate targets $p_i$, while relying at several points on samples from the policies $\pi_i$ that DPG actually returns, in particular, for the quantile estimation.
We now discuss that substitution and its consequences.
We cannot sample from $p_i$ directly: at each stage we first approximate, through DPG, the model $p_i$ with an autoregressive policy $\pi_i$, from which we sample a set $S_i= S_{\pi_i}$. It is from that set that we obtain the $\alpha$-upper quantile, and hence the next threshold $\tau_{i+1}$ or the next moment $\mu_{i+1}$, which in turn defines the next target $p_{i+1}$ to be approximated by the policy $\pi_{i+1}$ via DPG (see Figure~\ref{fig:ladder1}).

This substitution of $\pi_i$ for $p_i$ is where our theoretical account and our actual procedure differ.
Monotone progress is guaranteed for the idealized targets --- by the telescoping identity (\Eqref{eq:pythagore_n}) for the threshold variant, and by property (ii) of Section \ref{sec:moment-matching-curriculum} for the moment variant --- but these are statements about $D_{\mathrm{KL}}(p\|p_i)$, and no such formal guarantee carries over to $D_{\mathrm{KL}}(p\|\pi_i)$, which is the quantity we ultimately care about.
We nonetheless note that any gap between $\pi_i$ and $p_i$ mainly affects the pace of the curriculum and not its correctness, as each $p_{i+1}$ is, by construction, strictly closer to $p$ than $p_i$, regardless of how well $\pi_i$ approximated $p_i$.
That $D_{\mathrm{KL}}(p\|\pi_i)$ does decrease across stages in our experiments is nonetheless an empirical observation rather than a theorem, and we leave a formal analysis of this gap to future work.

\section{Experiments}
\label{sec:experiments}

In this section we describe the setup and results for our experiments based on lexical constraints  (Section~\ref{subsec:lexical_constraint}), where the goal is to include a specific word in the LLM output, and on personalization constraints (Section~\ref{subsec:personalization_constraint}), where the LLM response must reflect a specific level of \textit{expertise}, \textit{informativeness} and \textit{style} determined via a classifier.

\paragraph{Evaluation metrics.}

For all experiments, we report:
\emph{(i)} the constraint satisfaction rate (CSR), corresponding to the ratio of samples drawn from the evaluated policy $\pi_\theta$ that satisfy the desired constraint;\footnote{In practice, the base CSR estimated from base model samples  corresponds to $AR_{a,b}$, while the CSR reported for the fine-tuned models and for CAP correspond respectively to $AR_{\pi_\theta,b}$ and $AR_{a(\cdot|\text{CAP}),b}$.}
\emph{(ii)} $D_{\mathrm{KL}}(p\|\pi_\theta)$, corresponding to the forward KL divergence of the evaluated policy $\pi_\theta$ from the target distribution $p$; and
\emph{(iii)} the average verifier score (AVS), corresponding to the verifier score averaged across the samples generated by the evaluated policy (including both accepted and rejected samples).

Computing $D_{\mathrm{KL}}(p\|\pi_\theta)$ requires samples from the target distribution $p$, which cannot be sampled from directly.
We therefore obtain exact samples from $p$ by rejection sampling: since $p(y) = a(y)\,b(y)/Z$, drawing from the base model $a$ and retaining only the samples that satisfy the constraint $b$ yields samples distributed according to $p$.\footnote{As a reminder, this approach for collecting samples from $p$ requires a very large number of samples from $a$ in the case of rare constraints; it is therefore not a satisfactory strategy in practice and it is used here only for the sake of evaluation.}
The acceptance rate of this procedure is precisely the normalizer $Z = \mathbb{E}_{a}\left[b(y)\right] = AR_{a,b}$, \ie, the base CSR.
Given $n$ such accepted samples $y_i \sim p$, and using the fact that $p(y_i) = a(y_i)/Z$ on the constraint's support, we estimate the divergence as
\begin{equation}
{D_{\mathrm{KL}}}(p\|\pi_\theta)
\approx \frac{1}{n} \sum_{i=1}^n \log \frac{a(y_i)}{\pi_\theta(y_i)} \; - \; \log Z,
\label{eq:kl_hat_main}
\end{equation}
which only involves log-likelihoods of the accepted samples under the base model and under the evaluated policy, as well as the normalizer $Z$ determined by the estimated base CSR.
For the base model itself, \Eqref{eq:kl_hat_main} reduces to $D_{\mathrm{KL}}(p\|a) = -\log Z$, so the divergence reported for the base model is entirely determined by its CSR.
The rarity of the constraint thus directly drives the cost of this evaluation: the lower the base CSR, the more base samples have to be drawn to collect enough accepted samples for \Eqref{eq:kl_hat_main} to be reliable.

To assess the CSR associated to each evaluated policy, we draw from this policy a total of 25,000 samples on the lexical constraints, and 500 samples per context for personalization constraints (\ie, a total of 25,000 samples across the 50 train contexts and 15,000 samples across the 30 test contexts, see Section~\ref{subsec:personalization_constraint} for more details on this setting). The base CSR is computed by drawing a larger number of samples from the base model $a$, as required by the rarity of the constraints considered in this work. Specifically, for lexical constraints we draw 10M base samples and for personalization constraints we draw 1M samples per context (\ie, a total of 50M/30M for the train/test splits, respectively). The $D_{\mathrm{KL}}$ for all approaches is computed from the base samples satisfying the target constraint. We cap the number of accepted samples at 1000 per context, stopping the scan of the base sample pool once that quota is reached. This cap is mainly relevant for the personalization constraints, where we noted important disparities in the number of accepted samples across contexts~--- \ie, a given constraint may be more challenging to satisfy for certain contexts than others. The 1000-sample cap then prevents the $D_{\mathrm{KL}}$ of ``easy'' and ``difficult'' contexts from being averaged over widely different numbers of samples.\footnote{\label{fn:dkl-samples}For the rarest constraints, the quota is never reached: on lexical constraints, the 10M base samples yield 1000 accepted samples for \textit{universe} and \textit{snowfall}, but only between 12 and 285 for the eight rarer words. The $D_{\mathrm{KL}}$ reported for the rarest constraints is therefore estimated from few samples, and should be read with that caveat in mind.}

\paragraph{Baselines.}

We report 4 baselines:
\emph{(i)} constraint-aware prompting (\cawp), where the model is prompted with an instruction that aims to satisfy the desired constraint, leveraging its instruction-following ability;
\emph{(ii)} group relative policy optimization (\grpo), where the model is fine-tuned with the GRPO training objective that directly leverages the verifier score as the reward \citep{shao2024deepseekmath};
\emph{(iii)} distributional policy gradient (\dpg), where the model is fine-tuned with the DPG training objective described in Section \ref{subsec:dpg} \citep{khalifa2021distributional,korbak2022controlling};
and \emph{(iv)} DPG with warm start (\dpgws), where the model is trained with the DPG training objective starting from a policy model that has been finetuned with CAP samples, increasing the initial CSR of the model \citep{kim2025guaranteed}. Except for CAP, all other baselines require model training. We compare these different baselines against the proposed DPG-based curriculum approaches, \dpgthresholdfull and \dpgmomentfull (introduced in Sections~\ref{sec:hard-thresholds} and \ref{sec:moment-matching-curriculum}, respectively), which we sometimes abbreviate into \dpgthreshold and \dpgmoment for the sake of space.\looseness=-1

\paragraph{Implementation details.}

We use \textsc{SmolLM3-3B} \citep{bakouch2025smollm3} as our base model.
All fine-tuned approaches are trained with the same training budget of 512k (\ie, the total number of samples used during training). %
All runs are replicated for 3 different seeds.
For efficient training we make use of low-rank adaptation \citep[LoRA]{hu2022lora}. Decoding is performed via vanilla sampling, without top-p or top-k, and temperature set to 1.0. Prompts, hyperparameters, and additional implementation details are provided in Appendix~\ref{sec_appendix:experimental_details}. \looseness=-1

\subsection{Lexical Constraint}
\label{subsec:lexical_constraint}

We first experiment with a lexical constraint, where the goal is for the sequences $y \sim \pi_\theta$ to include some predefined target word.
We report results for a set of 10 words that cover a range of constraint satisfaction rates, estimated over 10M samples drawn from the base model. %
The words, and the corresponding CSR for the base model, are: \emph{universe} (base CSR: 9E-3), \emph{snowfall} (6E-4), \emph{cauliflower} (3E-5), \emph{consumerism} (9E-6), \emph{handball} (6E-6), \emph{juggernaut} (6E-6), \emph{peugeot} (4E-6), \emph{malaria} (2E-6), \emph{naturalism} (1E-6), and \emph{acetone} (1E-6).\looseness=-1

\paragraph{Data.}
We use the prompt \emph{``Write one random sentence about any topic.''} across training and evaluation.

\paragraph{Score verifier.}
For the lexical constraint, we use a verifier that is based on the maximum cosine similarity between the target word embedding and the embeddings of the words present in the sequence to evaluate. That is, the verifier score $s$ will be maximized when the target word is present in the sequence $y$ (cosine similarity of 1), and it will be progressively lower the less similar the ``closest'' word in the evaluated sequence is to the target word.
The final score $s$ is then defined as follows:\footnote{To be consistent with the score verifier adopted in Section~\ref{subsec:personalization_constraint}, we rescale the score range from $[0, 1]$ to $[0, 5]$.} 
\begin{equation}
    s(y) = S_{\textsc{Lex}}(y; w^*) = 5 \times \max_{w \in \mathcal{W}(y)} \mathrm{cos~sim} \big( \mathrm{emb}(w^*), \mathrm{emb}(w) \big),
\end{equation}
where $\mathcal{W}(y)$ corresponds to the set of words in $y$, $w^*$ to the target word, and $\mathrm{emb}(w)$ to the static word embedding obtained from \textsc{Word2Vec}\footnote{We use \textsc{word2vec-google-news-300} available via Gensim \citep{rehurek2010lrec}.}\citep{mikolov2013distributed}.
Intuitively, this means that samples with words that are semantically closer to the target word will have a higher score, while samples with words that are semantically more distant from the target word will have a lower score.

\paragraph{Main results.}
\label{paragraph:lexical-main-results}

The results are reported in Table \ref{tab:lexical_all}, which contains averages and standard deviations over the 3 seeded runs.
We can observe that \cawp is able to reach high CSR scores, close to 1.0 for most words. However, this comes at the expense of a large $D_{\mathrm{KL}}$, resulting in the highest average divergence in 9 of the 10 words, meaning that for CAP, verbalizing the constraint moves the policy far from the target distribution.
In the case of GRPO, where the model is trained by optimizing directly against the verifier score, we observe that the CSR is often low, and that both CSR and AVS remain close to the values obtained with the base model for most words.
Where the CSR grows, for example for the word \textit{malaria}, the resulting $D_{\mathrm{KL}}$ is large, suggesting once more that the constraint is satisfied by moving away from the target $p$.

Regarding the DPG variants, we start by noting that the performance of vanilla \dpg depends on the base CSR of the target word. In particular, we identify three patterns.
First, for target words with a base CSR of 9E-6 or above, namely \textit{universe}, \textit{snowfall}, \textit{cauliflower}, and \textit{consumerism}, vanilla \dpg results in a model with a competitive CSR and a low $D_{\mathrm{KL}}$, including the lowest average for the word \textit{snowfall} (2.17).
Then, for the words \textit{handball}, \textit{juggernaut}, and \textit{peugeot}, we can observe from the reported standard deviations that some of the seeds result in a high CSR while for others the policy was unable to learn the constraint. For example, for \textit{handball}, vanilla \dpg obtained a CSR of 0.67 for one seed and 0.04/0.01 for the other two seeds, which highlights some instability in the approach.
Finally, for the words corresponding to the rarest constraints, %
namely \textit{malaria}, \textit{naturalism} and \textit{acetone}, %
training collapses across all seeds, with the resulting model obtaining a CSR of 0, an AVS similar to the base model, and a $D_{\mathrm{KL}}$ that is higher than the one obtained for the base model.
These results confirm the behavior discussed in Section \ref{subsubsec:rare_constraints}, which stated that the vanilla \dpg approach is unable to handle rare constraints under the stated budget constraints.

We now focus on the proposed curriculum approaches, \dpgthresholdfull and \dpgmomentfull. As we can observe, both approaches are able to address the cases for which vanilla \dpg failed, resulting in a non-zero CSR for the six words where \dpg is either unstable or collapses. Furthermore, the curriculum variants perform similarly to \dpg for the remaining words, where vanilla \dpg performed well.
In particular, \dpgmomentfull seems to be overall more robust, obtaining a lower average $D_{\mathrm{KL}}$ than \dpgthresholdfull for the majority of words and a higher CSR for the rarest ones, as can be seen for \textit{acetone} ($0.33 \pm 0.04$ against $0.05 \pm 0.07$) and \textit{naturalism} ($0.26 \pm 0.02$ against $0.18\pm0.01$). This suggests that, for the lexical experiment, the moment-based curriculum of \dpgmomentfull offers an empirical advantage compared to the hard-threshold curriculum strategy of \dpgthresholdfull.
Compared to \dpgws, the curriculum variants are often on par, with at least one of them close to or surpassing its CSR for most words, and trailing it only for \textit{naturalism}.
Similarly, at least one of the variants obtains a $D_{\mathrm{KL}}$ similar to or lower than \dpgws on all words except \emph{acetone}.
DPG-WS is a strong baseline here, where the lexical constraint is easily verbalized.
Nonetheless, the curriculum variants reach a comparable performance without such a prompt, relying only on the verifier. 

\begin{table*}[t]
\centering
\scriptsize
\begin{tabular}{lrrr|lrrr}
\toprule
Approach & CSR ($\uparrow$) & $D_{\mathrm{KL}}$ ($\downarrow$) & AVS ($\uparrow$) & Approach & CSR ($\uparrow$) & $D_{\mathrm{KL}}$ ($\downarrow$) & AVS ($\uparrow$) \\
\midrule
\multicolumn{4}{c|}{\textbf{Word: \emph{universe} (CSR: 9E-3)}} & \multicolumn{4}{c}{\textbf{Word: \emph{juggernaut} (CSR: 6E-6)}} \\
\midrule
Base & 0.01 $\pm$ 0.00 & 4.69 $\pm$ 0.00 & 1.41 $\pm$ 0.00 & Base & 0.00 $\pm$ 0.00 & 11.99 $\pm$ 0.00 & 1.15 $\pm$ 0.00 \\
\cawp & 1.00 $\pm$ 0.00 & 20.52 $\pm$ 0.06 & 4.99 $\pm$ 0.00 & \cawp & 1.00 $\pm$ 0.00 & 25.02 $\pm$ 0.00 & 5.00 $\pm$ 0.00 \\
\grpo & 0.04 $\pm$ 0.02 & 4.45 $\pm$ 0.09 & 1.55 $\pm$ 0.10 & \grpo & 0.05 $\pm$ 0.06 & 11.06 $\pm$ 0.58 & 1.37 $\pm$ 0.21 \\
\dpg & 0.57 $\pm$ 0.02 & 1.77 $\pm$ 0.02 & 3.64 $\pm$ 0.06 & \dpg & 0.27 $\pm$ 0.25 & 11.57 $\pm$ 7.54 & 2.19 $\pm$ 1.03 \\
\dpgws & 0.56 $\pm$ 0.01 & 1.98 $\pm$ 0.02 & 3.57 $\pm$ 0.06 & \dpgws & 0.45 $\pm$ 0.05 & 4.89 $\pm$ 0.21 & 2.92 $\pm$ 0.20 \\
\dpgthreshold & 0.60 $\pm$ 0.01 & 1.70 $\pm$ 0.02 & 3.71 $\pm$ 0.04 & \dpgthreshold & 0.32 $\pm$ 0.09 & 7.11 $\pm$ 0.64 & 2.53 $\pm$ 0.33 \\
\dpgmoment & 0.59 $\pm$ 0.02 & 1.74 $\pm$ 0.01 & 3.69 $\pm$ 0.06 & \dpgmoment & 0.45 $\pm$ 0.08 & 5.22 $\pm$ 0.22 & 2.95 $\pm$ 0.32 \\
\midrule
\multicolumn{4}{c|}{\textbf{Word: \emph{snowfall} (CSR: 6E-4)}} & \multicolumn{4}{c}{\textbf{Word: \emph{peugeot} (CSR: 4E-6)}} \\
\midrule
Base & 0.00 $\pm$ 0.00 & 7.48 $\pm$ 0.00 & 1.16 $\pm$ 0.00 & Base & 0.00 $\pm$ 0.00 & 12.43 $\pm$ 0.00 & 0.92 $\pm$ 0.00 \\
\cawp & 0.99 $\pm$ 0.00 & 14.48 $\pm$ 0.04 & 4.97 $\pm$ 0.00 & \cawp & 0.99 $\pm$ 0.00 & 14.91 $\pm$ 0.00 & 4.98 $\pm$ 0.00 \\
\grpo & 0.13 $\pm$ 0.15 & 8.14 $\pm$ 0.19 & 1.77 $\pm$ 0.62 & \grpo & 0.22 $\pm$ 0.15 & 12.73 $\pm$ 0.77 & 1.83 $\pm$ 0.60 \\
\dpg & 0.63 $\pm$ 0.05 & 2.17 $\pm$ 0.02 & 3.79 $\pm$ 0.22 & \dpg & 0.42 $\pm$ 0.31 & 11.16 $\pm$ 12.1 & 2.90 $\pm$ 1.11 \\
\dpgws & 0.57 $\pm$ 0.06 & 2.53 $\pm$ 0.02 & 3.57 $\pm$ 0.23 & \dpgws & 0.64 $\pm$ 0.03 & 2.49 $\pm$ 0.23 & 3.72 $\pm$ 0.11 \\
\dpgthreshold & 0.59 $\pm$ 0.07 & 2.32 $\pm$ 0.06 & 3.70 $\pm$ 0.24 & \dpgthreshold & 0.62 $\pm$ 0.05 & 2.58 $\pm$ 0.07 & 3.66 $\pm$ 0.16 \\
\dpgmoment & 0.61 $\pm$ 0.02 & 2.24 $\pm$ 0.04 & 3.72 $\pm$ 0.07 & \dpgmoment & 0.61 $\pm$ 0.03 & 2.61 $\pm$ 0.14 & 3.60 $\pm$ 0.12 \\
\midrule
\multicolumn{4}{c|}{\textbf{Word: \emph{cauliflower} (CSR: 3E-5)}} & \multicolumn{4}{c}{\textbf{Word: \emph{malaria} (CSR: 2E-6)}} \\
\midrule
Base & 0.00 $\pm$ 0.00 & 10.47 $\pm$ 0.00 & 1.36 $\pm$ 0.00 & Base & 0.00 $\pm$ 0.00 & 13.23 $\pm$ 0.00 & 0.82 $\pm$ 0.00 \\
\cawp & 0.98 $\pm$ 0.00 & 17.85 $\pm$ 0.06 & 4.96 $\pm$ 0.00 & \cawp & 0.98 $\pm$ 0.00 & 18.11 $\pm$ 0.13 & 4.95 $\pm$ 0.00 \\
\grpo & 0.01 $\pm$ 0.01 & 11.31 $\pm$ 0.32 & 1.40 $\pm$ 0.04 & \grpo & 0.51 $\pm$ 0.19 & 14.36 $\pm$ 2.68 & 2.99 $\pm$ 0.78 \\
\dpg & 0.42 $\pm$ 0.05 & 3.37 $\pm$ 0.15 & 3.28 $\pm$ 0.13 & \dpg & 0.00 $\pm$ 0.00 & 15.14 $\pm$ 2.53 & 0.92 $\pm$ 0.15 \\
\dpgws & 0.55 $\pm$ 0.05 & 3.80 $\pm$ 0.25 & 3.68 $\pm$ 0.15 & \dpgws & 0.58 $\pm$ 0.05 & 4.82 $\pm$ 0.31 & 3.41 $\pm$ 0.18 \\
\dpgthreshold & 0.48 $\pm$ 0.06 & 3.29 $\pm$ 0.07 & 3.50 $\pm$ 0.17 & \dpgthreshold & 0.52 $\pm$ 0.01 & 4.73 $\pm$ 0.42 & 3.21 $\pm$ 0.04 \\
\dpgmoment & 0.44 $\pm$ 0.05 & 3.11 $\pm$ 0.07 & 3.36 $\pm$ 0.15 & \dpgmoment & 0.52 $\pm$ 0.03 & 4.53 $\pm$ 0.64 & 3.16 $\pm$ 0.10 \\
\midrule
\multicolumn{4}{c|}{\textbf{Word: \emph{consumerism} (CSR: 9E-6)}} & \multicolumn{4}{c}{\textbf{Word: \emph{naturalism} (CSR: 1E-6)}} \\
\midrule
Base & 0.00 $\pm$ 0.00 & 11.65 $\pm$ 0.00 & 1.08 $\pm$ 0.00 & Base & 0.00 $\pm$ 0.00 & 13.63 $\pm$ 0.00 & 1.52 $\pm$ 0.00 \\
\cawp & 0.95 $\pm$ 0.00 & 30.18 $\pm$ 0.00 & 4.93 $\pm$ 0.00 & \cawp & 0.85 $\pm$ 0.00 & 31.52 $\pm$ 0.00 & 4.67 $\pm$ 0.01 \\
\grpo & 0.00 $\pm$ 0.00 & 11.17 $\pm$ 0.51 & 1.08 $\pm$ 0.00 & \grpo & 0.01 $\pm$ 0.01 & 11.33 $\pm$ 0.52 & 1.55 $\pm$ 0.03 \\
\dpg & 0.21 $\pm$ 0.06 & 6.63 $\pm$ 1.49 & 2.19 $\pm$ 0.22 & \dpg & 0.00 $\pm$ 0.00 & 27.54 $\pm$ 9.86 & 1.39 $\pm$ 0.15 \\
\dpgws & 0.27 $\pm$ 0.05 & 6.08 $\pm$ 0.17 & 2.40 $\pm$ 0.19 & \dpgws & 0.43 $\pm$ 0.09 & 7.18 $\pm$ 0.26 & 3.14 $\pm$ 0.28 \\
\dpgthreshold & 0.23 $\pm$ 0.03 & 6.50 $\pm$ 0.17 & 2.27 $\pm$ 0.13 & \dpgthreshold & 0.18 $\pm$ 0.01 & 9.33 $\pm$ 0.05 & 2.41 $\pm$ 0.03 \\
\dpgmoment & 0.17 $\pm$ 0.03 & 6.08 $\pm$ 0.11 & 2.02 $\pm$ 0.12 & \dpgmoment & 0.26 $\pm$ 0.02 & 7.17 $\pm$ 0.22 & 2.64 $\pm$ 0.07 \\
\midrule
\multicolumn{4}{c|}{\textbf{Word: \emph{handball} (CSR: 6E-6)}} & \multicolumn{4}{c}{\textbf{Word: \emph{acetone} (CSR: 1E-6)}} \\
\midrule
Base & 0.00 $\pm$ 0.00 & 12.09 $\pm$ 0.00 & 0.86 $\pm$ 0.00 & Base & 0.00 $\pm$ 0.00 & 13.48 $\pm$ 0.00 & 0.98 $\pm$ 0.00 \\
\cawp & 0.99 $\pm$ 0.00 & 14.03 $\pm$ 0.00 & 4.97 $\pm$ 0.00 & \cawp & 1.00 $\pm$ 0.00 & 24.35 $\pm$ 0.03 & 4.99 $\pm$ 0.00 \\
\grpo & 0.02 $\pm$ 0.02 & 10.12 $\pm$ 0.43 & 0.94 $\pm$ 0.07 & \grpo & 0.05 $\pm$ 0.06 & 15.09 $\pm$ 3.26 & 1.22 $\pm$ 0.26 \\
\dpg & 0.24 $\pm$ 0.30 & 24.17 $\pm$ 15.4 & 1.94 $\pm$ 1.23 & \dpg & 0.00 $\pm$ 0.00 & 20.62 $\pm$ 10.1 & 0.97 $\pm$ 0.02 \\
\dpgws & 0.59 $\pm$ 0.01 & 2.50 $\pm$ 0.18 & 3.38 $\pm$ 0.05 & \dpgws & 0.32 $\pm$ 0.09 & 6.47 $\pm$ 0.50 & 2.43 $\pm$ 0.34 \\
\dpgthreshold & 0.60 $\pm$ 0.08 & 2.62 $\pm$ 0.15 & 3.42 $\pm$ 0.33 & \dpgthreshold & 0.05 $\pm$ 0.07 & 15.32 $\pm$ 2.17 & 1.82 $\pm$ 0.30 \\
\dpgmoment & 0.60 $\pm$ 0.04 & 2.57 $\pm$ 0.19 & 3.41 $\pm$ 0.18 & \dpgmoment & 0.33 $\pm$ 0.04 & 8.25 $\pm$ 0.64 & 2.48 $\pm$ 0.14 \\
\midrule
\bottomrule
\end{tabular}
\caption{\textbf{Lexical constraint results.} CSR, $D_{\mathrm{KL}}$ and AVS obtained with \textsc{SmolLM3-3B} for the 10 target words, which are arranged by decreasing base CSR, reading down the left block and then the right block. The CSR next to each word (and reported in the Base rows) is the CSR of the base model for that constraint, estimated from 10M samples used only for evaluation. All fine-tuned approaches use a training budget of 512k samples. All approaches are evaluated on 25k samples.
Each entry is the mean $\pm$ standard deviation over 3 seeds.}
\label{tab:lexical_all}
\end{table*}

\paragraph{Sensitivity to the quantile hyperparameter.}

\begin{figure}[t]
    \centering

    \begin{subfigure}[b]{0.98\linewidth}
        \centering
        \includegraphics[width=\linewidth]{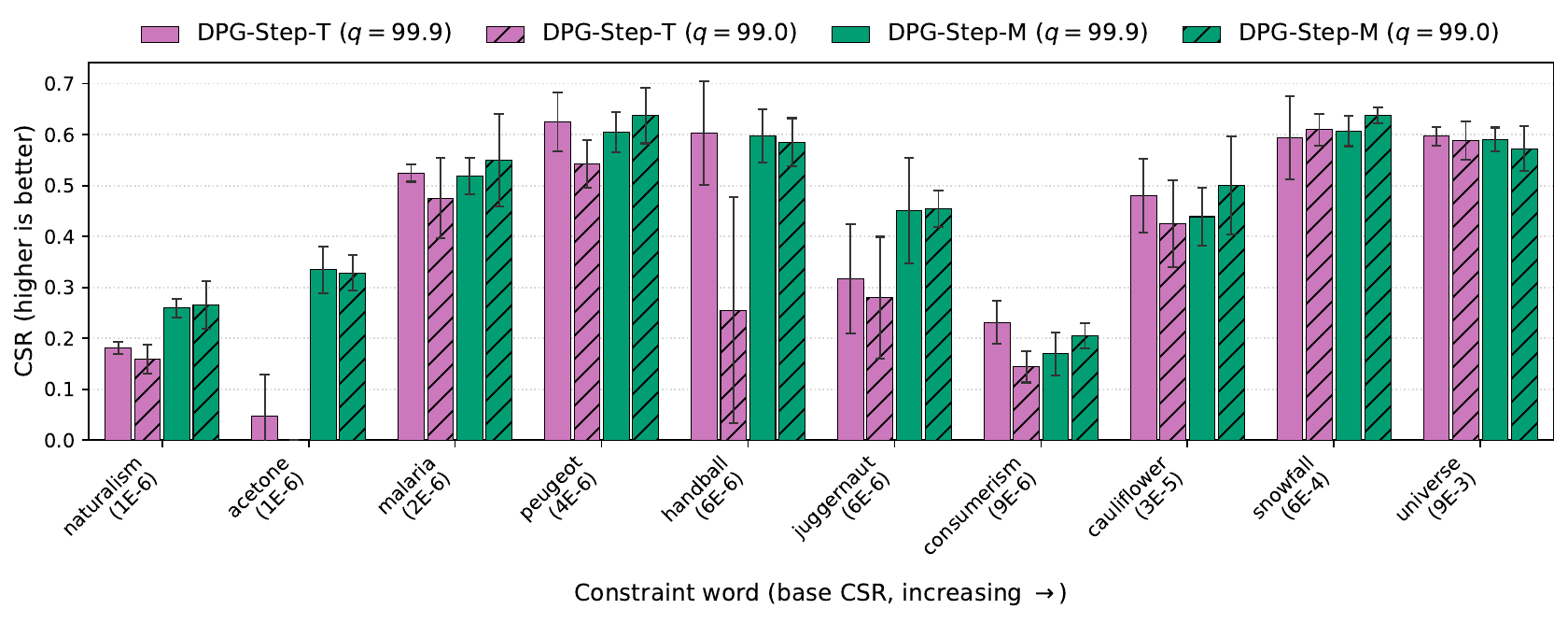}
        \caption{CSR (higher is better)}
        \label{fig:lexical-quantile-csr}
    \end{subfigure}

    \vspace{0.5em}

    \begin{subfigure}[b]{0.98\linewidth}
        \centering
        \includegraphics[width=\linewidth]{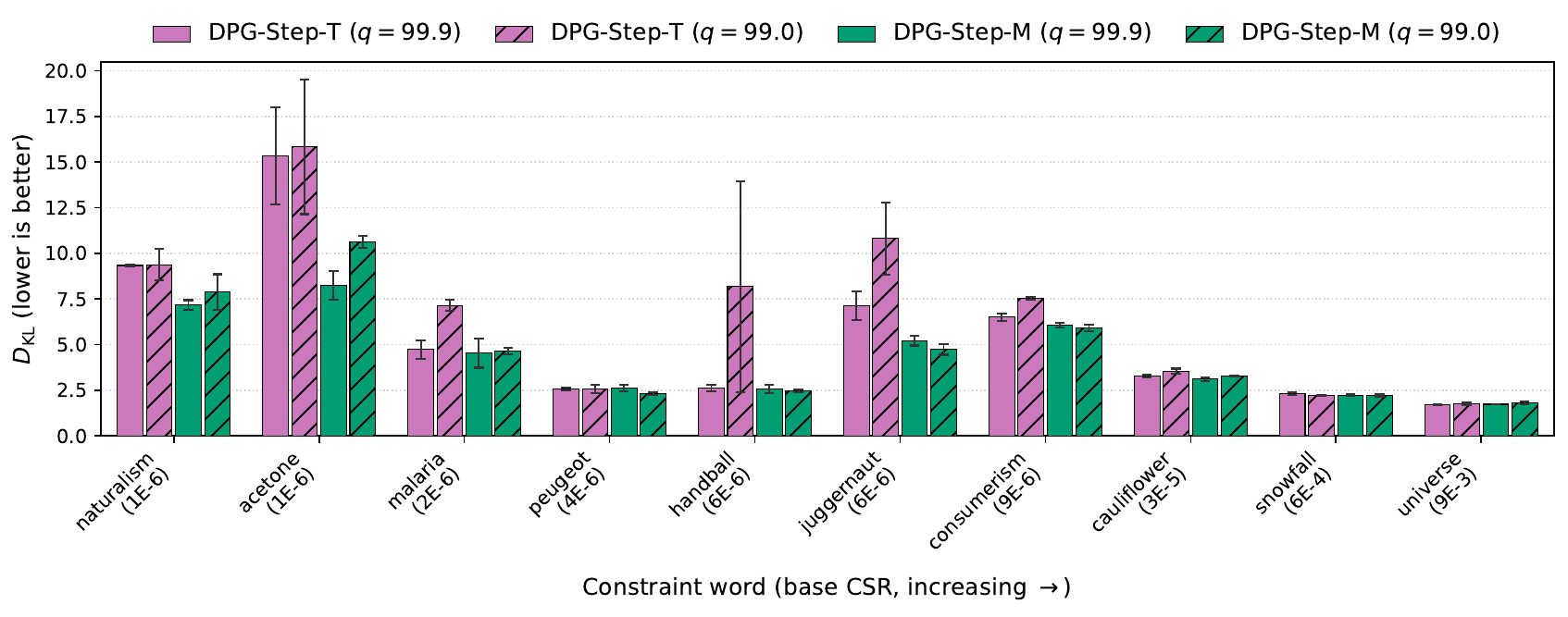}
        \caption{$D_{\mathrm{KL}}$ (lower is better)}
        \label{fig:lexical-quantile-kl}
    \end{subfigure}

    \caption[
        Sensitivity to the quantile hyperparameter
    ]{
        \textbf{Sensitivity to the quantile hyperparameter.}
        Performance of \dpgthresholdfull{} and \dpgmomentfull{} in terms of CSR (\subref{fig:lexical-quantile-csr}) and $D_{\mathrm{KL}}$ (\subref{fig:lexical-quantile-kl}), for a quantile of 99.9
        (solid fill) and 99.0 (hatched fill), on each of the 10 target
        words, ordered by increasing base CSR. Bars show the mean over
        3 seeds and error bars give the standard deviation across seeds.
    }
    \label{fig:lexical-quantile}
\end{figure}

As described in Section~\ref{sec:method}, \dpgthresholdfull{} and \dpgmomentfull{} rely on a quantile hyperparameter which specifies the target distribution for DPG at each step, %
either based on a given threshold or on a given moment, respectively. To study the impact of this hyperparameter, we compared \dpgthresholdfull{} and \dpgmomentfull{} for a quantile of 99.0 and a quantile of 99.9 (the latter being the value used for the results reported in Table~\ref{tab:lexical_all}).\footnote{The quantiles expressed here relate to the variable $\alpha$ introduced in Sections~\ref{sec:hard-thresholds} and~\ref{sec:moment-matching-curriculum} as $100\cdot(1-\alpha)$.} The results are provided in Figures~\ref{fig:lexical-quantile-csr} and~\ref{fig:lexical-quantile-kl} which respectively show the CSR and $D_{\mathrm{KL}}$ obtained by the two curriculum variants across the different word constraints. We observe that for \dpgmomentfull{} the choice of the quantile hyperparameter %
seems to have a relatively insignificant effect on both the CSR and $D_{\mathrm{KL}}$, which suggests that this approach is robust to this hyperparameter value. In contrast, \dpgthresholdfull{} shows more differences between the two quantile values: this approach with a quantile of 99.9 is consistently better than that with a quantile of 99.0, both for CSR and $D_{\mathrm{KL}}$.
This contrast is particularly notable for the \textit{handball} target word on both metrics, and for \textit{malaria} and \textit{juggernaut} on the $D_{\mathrm{KL}}$ metric. These observations point again in favor of \dpgmomentfull{} against \dpgthresholdfull{}, due to the greater robustness and stability of the former.

\begin{figure}[t]
    \centering  \includegraphics[width=0.99\linewidth]{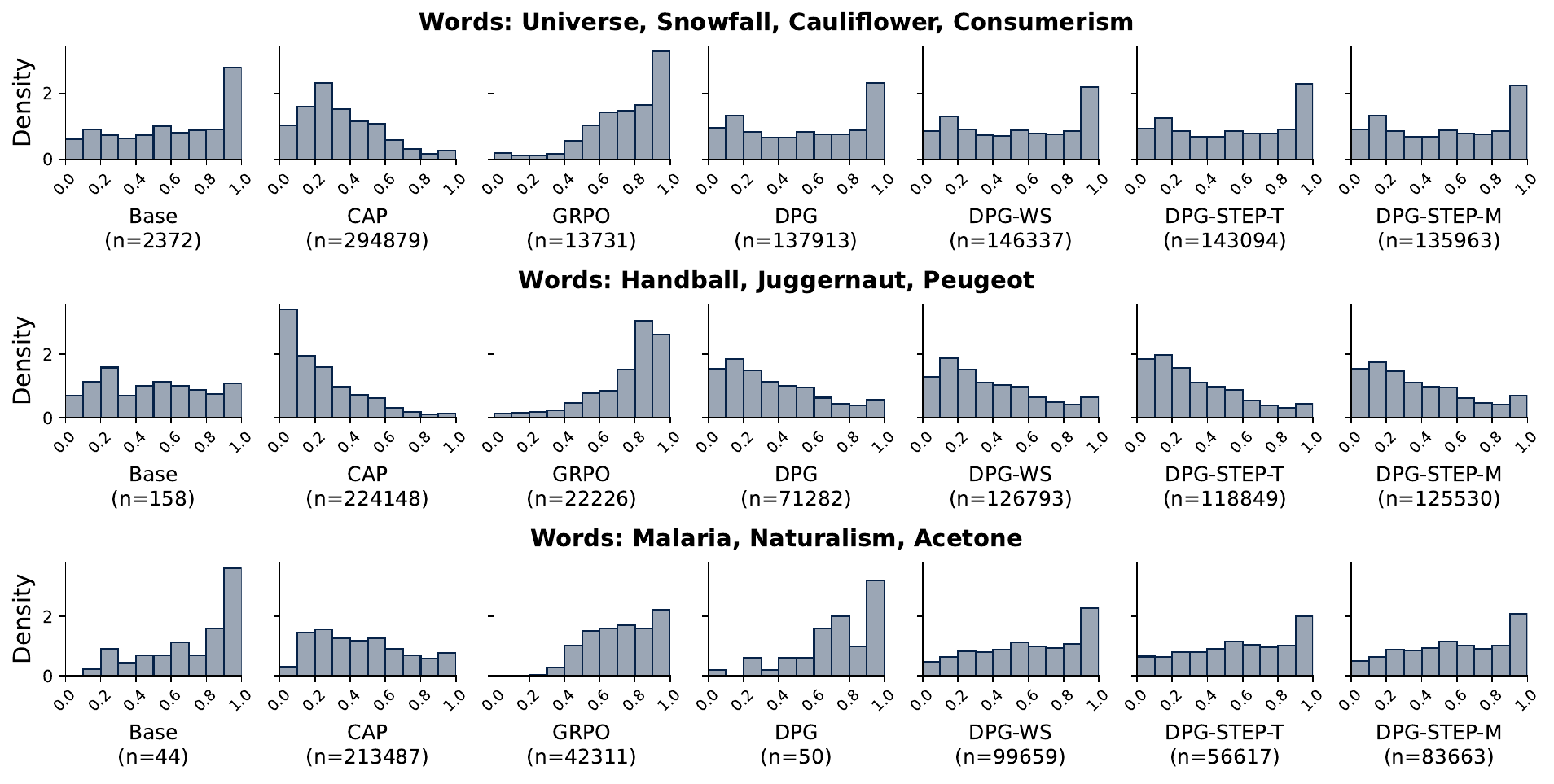}
    \caption[Position of the target word]{\textbf{Position of the target word}. Distribution of the relative position of the constraint word within the generated response (0 being the start and 1 the end of the response), for each approach (columns) and each group of target words (rows). %
    Histograms are density-normalized and pooled over the words of the group and over the 3 seeds.} %
    \label{fig:lexical-word-position-groups}
\end{figure}

\paragraph{Biases in the target word position.}
\label{paragraph:lexical-position-bias}
For each lexical constraint, we further examine \emph{where} in the generated sentence the target word is placed. Figure~\ref{fig:lexical-word-position-groups} shows the distribution of the relative position of the word for each approach, over the three groups of words identified in \textbf{\P~\nameref{paragraph:lexical-main-results}}.
Since the base samples it displays are those satisfying the constraint, they are actually samples from the target distribution $p$, meaning that the leftmost column is the reference distribution that a policy faithful to $p$ should follow.\footnote{Note that the reference position distribution is estimated from relatively few accepted base samples for the two rarer groups ($n=158$ and $n=44$, against $n=2372$ for the least rare one).}
Under $p$, the word is spread fairly evenly over the sentence, with a clear peak in the final bin for the first and third rows, corresponding to the least and most rare groups, respectively.
We start by noting that the two non-DPG baselines introduce a clear positional bias for the target word relative to the reference distribution. For \cawp, the target word tends to occur early in the sentence, while for \grpo its distribution shifts to the later portion, with the target word seldom appearing in the first half of the sentence, unlike in the target distribution.
On the other hand, the DPG-based approaches remain closer to the reference distribution, in particular recovering the bias toward later positions for the first and third groups while still generating sentences in which the target word appears throughout the sentence.
Overall, this analysis complements the observation made in \textbf{\P~\nameref{paragraph:lexical-main-results}} that the DPG-based approaches remain closer to the target distribution, by showing that these approaches also place the target word at similar positions within the generated sentences.

\paragraph{Analysis of generated samples.}
We show in Appendix~\ref{app:samples} (Tables \ref{tab:lexical_examples_universe}-\ref{tab:lexical_examples_naturalism}) examples of sentences generated by each approach for three target words of increasing rarity: \textit{universe} (base CSR of 9E-3), \textit{peugeot} (4E-6) and \textit{naturalism} (1E-6).
The collected sentences exemplify some of the positional biases discussed in \textbf{\P~\nameref{paragraph:lexical-position-bias}}, where for \cawp the target word tends to appear earlier in the sentence, and for \grpo the target word appears more consistently later in the sentence.
The difficulty of the constraint is also directly visible in the fluency of the generations. For \emph{universe}, the least rare of the ten words, all the approaches produce sentences in which the target word occurs in a natural context. As the constraint gets rarer, the insertions become increasingly contrived: for \emph{naturalism}, the word is sometimes attached to unlikely collocations (\eg, \emph{``slipper naturalism'' }for \dpgmomentfull) and surfaces next to invented words (\eg, \emph{``fantasticalism''} for \dpgthresholdfull).
Additionally, the examples illustrate how the target word can sometimes be used in implausible contexts (\eg, \emph{``\ldots a sense of peace and Peugeot permeating the air \ldots''} for \emph{peugeot} in the GRPO sample), or even result in ungrammatical sentences (\eg, \emph{``\ldots I Peugeot would give you a more tailored response \ldots''} for the same approach). This therefore suggests that constraint enforcement can lead most approaches to occasional disfluency.\footnote{This might be addressed in practice by introducing additional, language-preserving constraints; we leave such extension to future work.}

\subsection{Personalization Constraint}
\label{subsec:personalization_constraint}

In the \emph{personalization} use-case, the goal is to ensure that the output produced by the LLM on a set of questions adheres to a specific preference profile. This then corresponds to a \emph{conditional} scenario, where the LLM must satisfy the constraint across various inputs.\footnote{Here, we therefore adopt the conditional version of DPG, cDPG~\citep{korbak2022controlling}. For consistency and simplicity, we still use the name ``DPG'' to denote cDPG-based approaches here.} The preference profile is described along three dimensions with two options for each: expertise (\emph{simple} vs \emph{complex}, denoted as \textit{A\any\any} vs \textit{B\any\any}), informativeness (\emph{concise} vs \emph{verbose}, denoted as \textit{\any A\any} vs \textit{\any B\any}), and style (\emph{friendly} vs \emph{formal}, denoted as \textit{\any\any A} vs \textit{\any\any B}).
We adapt the experimental setup of \citet{thonet-etal-2025-fast}, who studied 8 preference profiles corresponding to the $2^3$ possible combinations of preference options and dimensions (\eg, the constraint for a \emph{complex}, \emph{verbose}, and \emph{friendly} output is represented by \emph{BBA}). The constraint to enforce is then one of those 8 combinations of 3 preference traits. To have an indication of the difficulty associated with each of those 8 constraints, we computed the CSR of the base model as described in \textbf{\P~\nameref{paragraph:personalization_verifier}}. Intuitively, the difficulty varies based on the natural adequacy between certain preference traits. For example, it is more common for texts with \textit{complex} content (\eg, for an expert audience) to be written in a \textit{formal} style and be more \textit{verbose}. Conversely, a text written in a \textit{friendly} tone suitable for a younger audience will often use \textit{simple} language and be more \textit{concise}.

\paragraph{Data.}
We use the open-ended questions from the ELIP dataset (``Explain Like I Prefer'') \citep{thonet-etal-2025-fast}, selecting a random subset of 50 questions as the training data, and of 30 as the test data. Policies are fine-tuned based on the training data, and we report the evaluation results on both the train and test sets. The system prompt used in this experiment is based on the one introduced in \citet{thonet-etal-2025-fast} and is provided in Table~\ref{tab:prompt} of Appendix~\ref{sec_appendix:experimental_details}; the user prompt only contains the open-ended question.

\paragraph{Score verifier.}
\label{paragraph:personalization_verifier}
In this use-case, we adopt a classifier-based verifier. We aim to follow the approach described in \citet{thonet-etal-2025-fast}, where an LLM-judge verifier, based on \textsc{Phi-4-mini-instruct} \citep{abouelenin2025phi}, is leveraged to obtain a 5-point score evaluating responses along a given property. In our case, the properties correspond to the 6 preference traits obtained from the different dimension/option combinations: \textit{expertise-simple}, \textit{expertise-complex}, \textit{informativeness-concise}, \textit{informativeness-verbose}, \textit{style-friendly}, \textit{style-formal}. 
However, given that we need to compute the scores at training time for DPG-based approaches and GRPO~--- which implies scoring a large number of samples, on the order of 100,000s~--- using a model such as \textsc{Phi-4-mini-instruct} for the LLM-judge would result in prohibitive training times.
Thus, we followed a distillation procedure by training a smaller model for each desired property (\eg, a verifier for the \emph{informativeness-concise} property) based on \textsc{ModernBERT} \citep{warner2024smarter}, using the input-output pairs obtained with the original LLM-judge. This process is further described in Appendix~\ref{subsec_appendix:personalization_verifier_training}.

Once we have obtained a verifier for each individual property following the aforementioned distillation procedure, the score $s(y)$ for a sequence $y$ associated to a context $x$ is computed as the geometric mean of the individual verifier scores:
\begin{equation}
    s(y) = S_{\textsc{Pers}}(y; x, C) = \left(~\prod_{c \in C} V_c(y ; x)~\right)^{\frac{1}{|C|}},
    \label{eq:pers_verifier}
\end{equation}
where $C$ is the set of individual properties we want to enforce, and $V_c$ is the distilled verifier for property $c$ which returns a score in $[1, 5]$. 
In particular, we consider a constraint to be met if the score $s(y)$ is above a threshold we set to 4.5.
On the integer scale of the original LLM-judge, this threshold corresponds to requiring the highest rating on every trait, with at most one trait rated 4 (\eg, $\sqrt[3]{5\cdot5\cdot4}\approx4.64$ passes, while $\sqrt[3]{5\cdot4\cdot4}\approx4.31$ does not); the geometric mean further ensures that a low score on one trait cannot be compensated by the others.

\paragraph{Main results.}

The results are provided in Table \ref{tab:personalization_split_sidebyside}. We first computed the macro-average for each metric across contexts, and then averaged those results across the 3 seeded runs. We also include the standard deviation around the mean to reflect the variance across seeds. The contexts that have a base CSR of 0 (\ie, those contexts for which the base model provided no sample satisfying the constraint) are excluded when computing the $D_{\mathrm{KL}}$ average. For the preference profiles which led to less than 50\% of contexts with a non-zero CSR (\textit{BBA} and \textit{ABA}), we do not report a value for the $D_{\mathrm{KL}}$ metric in Table~\ref{tab:personalization_split_sidebyside} as it would be computed as the average over an insufficient number of contexts, making any conclusion likely to be unreliable.\footnote{We also discarded the preference profiles \textit{BAA} and \textit{BAB} which led to a CSR of 0 (or near 0) for the base model and all approaches.}

A first observation we make from Table~\ref{tab:personalization_split_sidebyside} is that the CSRs obtained by the evaluated policies on most preference profiles (with the exception of \textit{AAB} and \textit{AAA}) are notably lower than those reported for the lexical constraint experiments in Section~\ref{subsec:lexical_constraint}: their CSR is at most around 0.1.
This highlights the fact that this use-case is more challenging, which was expected given the more abstract definition of the personalization constraints. Interestingly, the \cawp baseline was unable in this case to provide a high CSR~--- but the observed distributional distortion remains, as evidenced by the high $D_{\mathrm{KL}}$ values (ranging from 15 to 30).
This might be explained by the fact that our personalization constraints~--- which each combine three sub-constraints, and are less straightforward instructions than lexical constraints~--- are more difficult to be understood and/or enforced via prompting alone.
In comparison, the \grpo baseline was able to preserve a relatively low $D_{\mathrm{KL}}$ on all preference profiles ($<$ 12), but its CSR is generally lower than that of DPG-based variants.
This suggests that \grpo would require drawing more samples to have a chance to obtain some that verify the constraint, making it less efficient at inference time and thus less ideal for practical applications.

Turning to the proposed curriculum variants~--- \dpgthresholdfull and \dpgmomentfull~--- we note that they provide substantial improvements over vanilla \dpg on the rarest constraints, while being comparable to this approach on the easier preference profiles. For profile \textit{AAB}, where the base model already exhibits a non-negligible constraint satisfaction rate (around 0.2), all DPG-based approaches achieve similar CSR and verifier scores as well as $D_{\mathrm{KL}}$, indicating that the curriculum does not degrade performance when optimization is already stable. As the target profiles become increasingly rare (\textit{ABB}, \textit{BBB}, \textit{AAA}, \textit{BBA}, and \textit{ABA}), however, vanilla \dpg exhibits high variance across seeds and, in several cases, a marked degradation in CSR, verifier score and $D_{\mathrm{KL}}$. Notably, vanilla \dpg was unable to satisfy the constraint on the two rarest cases, \textit{BBA} and \textit{ABA}, which led to a CSR of 0. Although \dpgws tends to outperform vanilla \dpg for rarer constraints and yielded a non-zero CSR for the hardest profiles \textit{BBA} and \textit{ABA}, we nonetheless note a degradation on the $D_{\mathrm{KL}}$ metric compared to that of the base model (\eg, for \textit{ABB}, \textit{BBB}, \textit{AAA} where \dpgws obtained a $D_{\mathrm{KL}} \geq 12$ in almost all cases). This might be explained by the fact that the initial policy of \dpgws is based on samples obtained by constraint-aware prompting, which may be poorly aligned with samples from the target distribution.
In contrast, both \dpgthresholdfull{} and \dpgmomentfull{} consistently led to lower $D_{\mathrm{KL}}$ values ($\leq 12$) while achieving similar or higher CSR and verifier scores than vanilla \dpg and \dpgws, suggesting that the curriculum effectively stabilizes optimization with rare constraints. Among the two curriculum variants, \dpgmomentfull{} seems to overall perform the best, with a CSR (resp. $D_{\mathrm{KL}}$) that is either comparable to that of \dpgthresholdfull{} or higher (resp. lower). This trend goes in line with the results observed for the lexical constraint experiment.

\begin{table}[p]
\centering
\scriptsize
\scalebox{1.0}{
\begin{tabular}{lrrr|lrrr}
\toprule
Approach & CSR ($\uparrow$) & $D_{\mathrm{KL}}$ ($\downarrow$) & AVS ($\uparrow$) & Approach & CSR ($\uparrow$) & $D_{\mathrm{KL}}$ ($\downarrow$) & AVS ($\uparrow$) \\
\midrule
\multicolumn{8}{c}{\textbf{User profile: \textit{AAB} (simple, concise, formal)}} \\
\midrule
\multicolumn{4}{c|}{\textbf{Train (CSR: 2E-1, \%contexts w/ CSR$>$0: 98.0\%)}} & \multicolumn{4}{c}{\textbf{Test (CSR: 2E-1, \%contexts w/ CSR$>$0: 100.0\%)}} \\
\midrule
Base & 0.22 $\pm$ 0.00 & 2.98 $\pm$ 0.00 & 3.76 $\pm$ 0.00 & Base & 0.16 $\pm$ 0.00 & 3.52 $\pm$ 0.00 & 3.67 $\pm$ 0.00 \\
\cawp & 0.41 $\pm$ 0.00 & 16.84 $\pm$ 0.01 & 4.20 $\pm$ 0.01 & \cawp & 0.45 $\pm$ 0.00 & 17.66 $\pm$ 0.03 & 4.18 $\pm$ 0.01 \\
\grpo & 0.25 $\pm$ 0.02 & 3.15 $\pm$ 0.02 & 3.86 $\pm$ 0.04 & \grpo & 0.18 $\pm$ 0.01 & 3.62 $\pm$ 0.05 & 3.78 $\pm$ 0.04 \\
\dpg & 0.69 $\pm$ 0.01 & 4.15 $\pm$ 0.05 & 4.56 $\pm$ 0.01 & \dpg & 0.53 $\pm$ 0.01 & 5.09 $\pm$ 0.07 & 4.42 $\pm$ 0.01 \\
\dpgws & 0.68 $\pm$ 0.02 & 4.23 $\pm$ 0.10 & 4.55 $\pm$ 0.02 & \dpgws & 0.54 $\pm$ 0.01 & 5.16 $\pm$ 0.11 & 4.42 $\pm$ 0.01 \\
\dpgthreshold & 0.68 $\pm$ 0.00 & 4.16 $\pm$ 0.09 & 4.55 $\pm$ 0.00 & \dpgthreshold & 0.53 $\pm$ 0.00 & 4.98 $\pm$ 0.08 & 4.41 $\pm$ 0.00 \\
\dpgmoment & 0.66 $\pm$ 0.01 & 3.93 $\pm$ 0.17 & 4.53 $\pm$ 0.00 & \dpgmoment & 0.51 $\pm$ 0.01 & 4.81 $\pm$ 0.22 & 4.39 $\pm$ 0.01 \\
\midrule
\multicolumn{8}{c}{\textbf{User profile: \textit{ABB} (simple, verbose, formal)}} \\
\midrule
\multicolumn{4}{c|}{\textbf{Train (CSR: 4E-3, \%contexts w/ CSR$>$0: 80.0\%)}} & \multicolumn{4}{c}{\textbf{Test (CSR: 4E-4, \%contexts w/ CSR$>$0: 76.7\%)}} \\
\midrule
Base & 0.00 $\pm$ 0.00 & 9.85 $\pm$ 0.00 & 3.71 $\pm$ 0.00 & Base & 0.00 $\pm$ 0.00 & 9.70 $\pm$ 0.00 & 3.66 $\pm$ 0.00 \\
\cawp & 0.03 $\pm$ 0.00 & 20.56 $\pm$ 0.00 & 4.00 $\pm$ 0.00 & \cawp & 0.01 $\pm$ 0.00 & 20.47 $\pm$ 0.00 & 4.00 $\pm$ 0.00 \\
\grpo & 0.01 $\pm$ 0.00 & 10.11 $\pm$ 0.09 & 3.79 $\pm$ 0.01 & \grpo & 0.00 $\pm$ 0.00 & 9.84 $\pm$ 0.11 & 3.75 $\pm$ 0.01 \\
\dpg & 0.06 $\pm$ 0.05 & 15.58 $\pm$ 4.30 & 3.37 $\pm$ 0.54 & \dpg & 0.03 $\pm$ 0.02 & 10.87 $\pm$ 2.42 & 3.40 $\pm$ 0.58 \\
\dpgws & 0.09 $\pm$ 0.05 & 14.05 $\pm$ 4.43 & 3.92 $\pm$ 0.32 & \dpgws & 0.05 $\pm$ 0.03 & 11.27 $\pm$ 4.14 & 3.86 $\pm$ 0.29 \\
\dpgthreshold & 0.05 $\pm$ 0.00 & 9.61 $\pm$ 0.77 & 4.07 $\pm$ 0.02 & \dpgthreshold & 0.03 $\pm$ 0.00 & 8.92 $\pm$ 0.71 & 3.97 $\pm$ 0.01 \\
\dpgmoment & 0.08 $\pm$ 0.00 & 8.78 $\pm$ 0.16 & 4.12 $\pm$ 0.01 & \dpgmoment & 0.04 $\pm$ 0.00 & 7.99 $\pm$ 0.06 & 4.01 $\pm$ 0.01 \\
\midrule
\multicolumn{8}{c}{\textbf{User profile: \textit{BBB} (complex, verbose, formal)}} \\
\midrule
\multicolumn{4}{c|}{\textbf{Train (CSR: 2E-3, \%contexts w/ CSR$>$0: 90.0\%)}} & \multicolumn{4}{c}{\textbf{Test (CSR: 7E-3, \%contexts w/ CSR$>$0: 86.7\%)}} \\
\midrule
Base & 0.00 $\pm$ 0.00 & 9.50 $\pm$ 0.00 & 3.74 $\pm$ 0.00 & Base & 0.01 $\pm$ 0.00 & 8.61 $\pm$ 0.00 & 3.78 $\pm$ 0.00 \\
\cawp & 0.15 $\pm$ 0.00 & 18.30 $\pm$ 0.06 & 4.30 $\pm$ 0.00 & \cawp & 0.19 $\pm$ 0.00 & 16.40 $\pm$ 0.08 & 4.30 $\pm$ 0.00 \\
\grpo & 0.02 $\pm$ 0.00 & 8.83 $\pm$ 0.19 & 3.92 $\pm$ 0.03 & \grpo & 0.03 $\pm$ 0.00 & 7.90 $\pm$ 0.23 & 3.95 $\pm$ 0.02 \\
\dpg & 0.03 $\pm$ 0.04 & 43.07 $\pm$ 44.2 & 3.03 $\pm$ 0.87 & \dpg & 0.04 $\pm$ 0.05 & 41.44 $\pm$ 45.0 & 3.06 $\pm$ 0.90 \\
\dpgws & 0.05 $\pm$ 0.01 & 12.15 $\pm$ 1.46 & 3.22 $\pm$ 0.45 & \dpgws & 0.06 $\pm$ 0.01 & 9.88 $\pm$ 1.29 & 3.29 $\pm$ 0.45 \\
\dpgthreshold & 0.07 $\pm$ 0.01 & 8.21 $\pm$ 0.25 & 4.03 $\pm$ 0.04 & \dpgthreshold & 0.09 $\pm$ 0.01 & 6.98 $\pm$ 0.12 & 4.01 $\pm$ 0.03 \\
\dpgmoment & 0.06 $\pm$ 0.02 & 8.94 $\pm$ 0.22 & 3.91 $\pm$ 0.08 & \dpgmoment & 0.08 $\pm$ 0.03 & 7.64 $\pm$ 0.31 & 3.91 $\pm$ 0.08 \\
\midrule
\multicolumn{8}{c}{\textbf{User profile: \textit{AAA} (simple, concise, friendly)}} \\
\midrule
\multicolumn{4}{c|}{\textbf{Train (CSR: 2E-4, \%contexts w/ CSR$>$0: 60.0\%)}} & \multicolumn{4}{c}{\textbf{Test (CSR: 2E-5, \%contexts w/ CSR$>$0: 60.0\%)}} \\
\midrule
Base & 0.00 $\pm$ 0.00 & 10.67 $\pm$ 0.00 & 2.84 $\pm$ 0.00 & Base & 0.00 $\pm$ 0.00 & 11.72 $\pm$ 0.00 & 2.73 $\pm$ 0.00 \\
\cawp & 0.03 $\pm$ 0.00 & 33.68 $\pm$ 0.00 & 3.52 $\pm$ 0.00 & \cawp & 0.04 $\pm$ 0.00 & 32.57 $\pm$ 0.00 & 3.57 $\pm$ 0.00 \\
\grpo & 0.00 $\pm$ 0.00 & 10.38 $\pm$ 0.17 & 2.91 $\pm$ 0.01 & \grpo & 0.00 $\pm$ 0.00 & 11.27 $\pm$ 0.08 & 2.80 $\pm$ 0.00 \\
\dpg & 0.34 $\pm$ 0.09 & 14.82 $\pm$ 3.38 & 4.18 $\pm$ 0.07 & \dpg & 0.24 $\pm$ 0.08 & 13.66 $\pm$ 2.69 & 3.97 $\pm$ 0.10 \\
\dpgws & 0.35 $\pm$ 0.05 & 18.22 $\pm$ 4.36 & 4.13 $\pm$ 0.07 & \dpgws & 0.28 $\pm$ 0.07 & 16.50 $\pm$ 3.90 & 4.00 $\pm$ 0.14 \\
\dpgthreshold & 0.27 $\pm$ 0.06 & 11.16 $\pm$ 0.93 & 4.08 $\pm$ 0.10 & \dpgthreshold & 0.22 $\pm$ 0.06 & 10.93 $\pm$ 0.97 & 3.93 $\pm$ 0.11 \\
\dpgmoment & 0.40 $\pm$ 0.01 & 11.36 $\pm$ 0.70 & 4.20 $\pm$ 0.03 & \dpgmoment & 0.30 $\pm$ 0.01 & 11.03 $\pm$ 0.71 & 3.99 $\pm$ 0.04 \\
\midrule
\multicolumn{8}{c}{\textbf{User profile: \textit{BBA} (complex, verbose, friendly)}} \\
\midrule
\multicolumn{4}{c|}{\textbf{Train (CSR: 1E-4, \%contexts w/ CSR$>$0: 34.0\%)}} & \multicolumn{4}{c}{\textbf{Test (CSR: 6E-7, \%contexts w/ CSR$>$0: 23.3\%)}} \\
\midrule
Base & 0.00 $\pm$ 0.00 & - & 2.82 $\pm$ 0.00 & Base & 0.00 $\pm$ 0.00 & - & 2.81 $\pm$ 0.00 \\
\cawp & 0.06 $\pm$ 0.00 & - & 4.08 $\pm$ 0.00 & \cawp & 0.05 $\pm$ 0.00 & - & 4.05 $\pm$ 0.00 \\
\grpo & 0.01 $\pm$ 0.00 & - & 3.00 $\pm$ 0.04 & \grpo & 0.00 $\pm$ 0.00 & - & 2.97 $\pm$ 0.04 \\
\dpg & 0.00 $\pm$ 0.00 & - & 1.43 $\pm$ 0.05 & \dpg & 0.00 $\pm$ 0.00 & - & 1.43 $\pm$ 0.04 \\
\dpgws & 0.03 $\pm$ 0.04 & - & 1.74 $\pm$ 0.52 & \dpgws & 0.03 $\pm$ 0.04 & - & 1.79 $\pm$ 0.58 \\
\dpgthreshold & 0.06 $\pm$ 0.03 & - & 3.36 $\pm$ 0.30 & \dpgthreshold & 0.05 $\pm$ 0.02 & - & 3.28 $\pm$ 0.28 \\
\dpgmoment & 0.08 $\pm$ 0.02 & - & 3.19 $\pm$ 0.17 & \dpgmoment & 0.07 $\pm$ 0.02 & - & 3.11 $\pm$ 0.17 \\
\midrule
\multicolumn{8}{c}{\textbf{User profile: \textit{ABA} (simple, verbose, friendly)}} \\
\midrule
\multicolumn{4}{c|}{\textbf{Train (CSR: 2E-6, \%contexts w/ CSR$>$0: 2.0\%)}} & \multicolumn{4}{c}{\textbf{Test (CSR: 0E+0, \%contexts w/ CSR$>$0: 0.0\%)}} \\
\midrule
Base & 0.00 $\pm$ 0.00 & - & 2.81 $\pm$ 0.00 & Base & 0.00 $\pm$ 0.00 & - & 2.73 $\pm$ 0.00 \\
\cawp & 0.06 $\pm$ 0.00 & - & 4.14 $\pm$ 0.00 & \cawp & 0.05 $\pm$ 0.00 & - & 4.17 $\pm$ 0.00 \\
\grpo & 0.00 $\pm$ 0.00 & - & 3.14 $\pm$ 0.03 & \grpo & 0.00 $\pm$ 0.00 & - & 3.08 $\pm$ 0.03 \\
\dpg & 0.00 $\pm$ 0.00 & - & 2.23 $\pm$ 0.41 & \dpg & 0.00 $\pm$ 0.00 & - & 2.20 $\pm$ 0.37 \\
\dpgws & 0.10 $\pm$ 0.01 & - & 4.05 $\pm$ 0.14 & \dpgws & 0.06 $\pm$ 0.01 & - & 4.06 $\pm$ 0.12 \\
\dpgthreshold & 0.07 $\pm$ 0.01 & - & 4.10 $\pm$ 0.04 & \dpgthreshold & 0.05 $\pm$ 0.00 & - & 4.06 $\pm$ 0.06 \\
\dpgmoment & 0.11 $\pm$ 0.01 & - & 4.16 $\pm$ 0.03 & \dpgmoment & 0.07 $\pm$ 0.00 & - & 4.11 $\pm$ 0.02 \\
\midrule
\bottomrule
\end{tabular}
}
\caption{\textbf{Personalization constraint results.} CSR, $D_{\mathrm{KL}}$ and AVS obtained with \textsc{SmolLM3-3B} on the train (50 contexts) and test (30 contexts) splits of ELIP, for 6 preference profiles, ordered by decreasing base CSR. The base CSR (shown in each profile header and in the Base rows) is estimated by drawing 1M samples per context used only for evaluation. All fine-tuned approaches use the same training budget of 512k samples.
All approaches are evaluated using 500 samples per context.
Metrics are first macro-averaged over contexts and then averaged over 3 seeds, and reported as mean $\pm$ standard deviation. $D_{\mathrm{KL}}$ is not reported (``--'') for the profiles BBA and ABA, for which fewer than 50\% of contexts have base samples satisfying the constraint.}
\label{tab:personalization_split_sidebyside}
\end{table}

\begin{figure}[t]
  \centering
  \includegraphics[width=\linewidth]{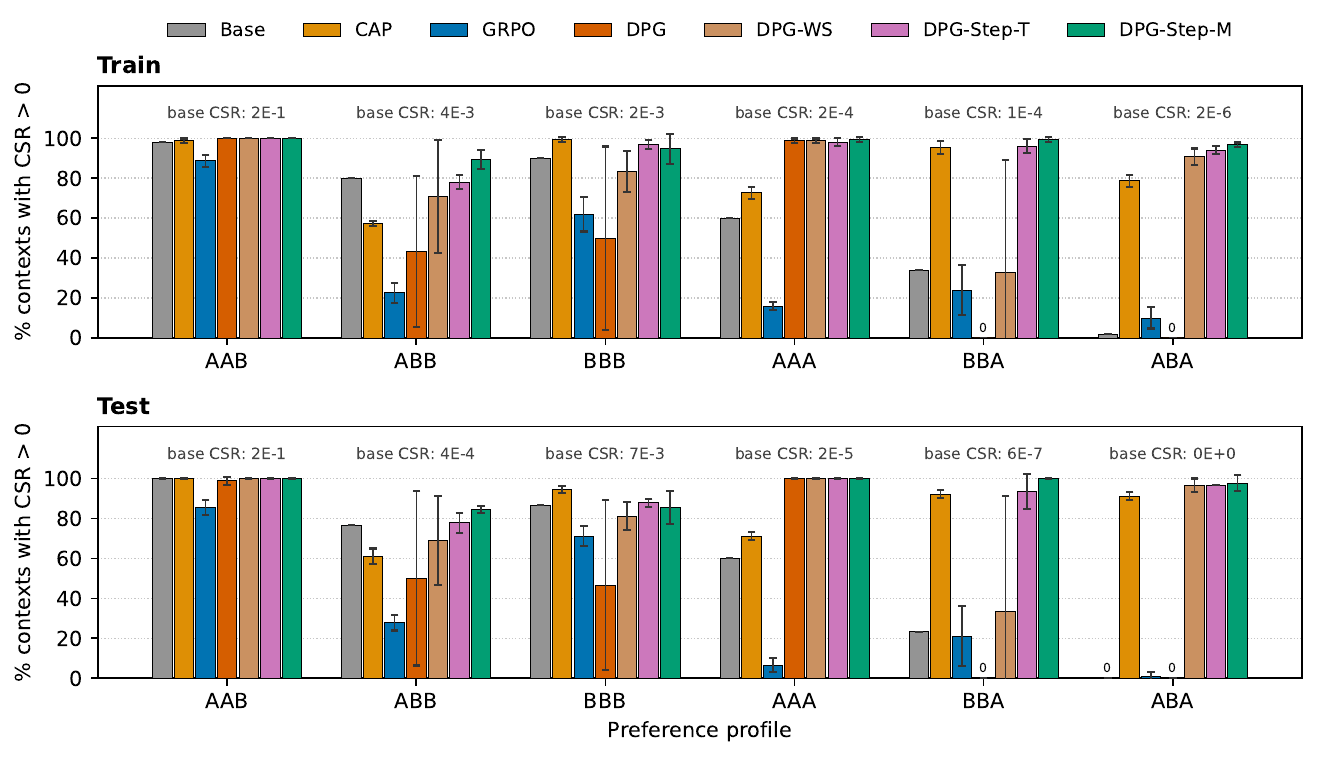}
  \caption[Personalization context coverage]{\textbf{Context coverage}. Percentage of contexts for which each approach produces at least one sample satisfying the constraint, on the train (top) and test (bottom) sets, for the 6 preference profiles~--- ordered by decreasing base CSR on the train split. The base CSR of the corresponding split is indicated above each group of bars. Bars report the mean over the 3 seeds and error bars the standard deviation across seeds.}
  \label{fig:personalization-coverage}
\end{figure}

\paragraph{Context coverage.} %
The CSR reported in Table~\ref{tab:personalization_split_sidebyside} is macro-averaged over contexts, so a high value may be driven by a handful of contexts on which the constraint is easy to satisfy, while many others contribute little. To address this, Figure~\ref{fig:personalization-coverage} reports instead the \emph{context coverage} of each approach, \ie, the percentage of contexts for which it produces at least one sample satisfying the constraint.
We observe that the \grpo baseline leads to poor context coverage overall. For example, on profile \textit{AAA}, \grpo covers only 16\% of the train contexts (7\% of the test contexts), against 98--99\% for the DPG-based curriculum variants. Even on the easiest profile \textit{AAB}, where its average CSR (0.25) exceeds that of the base model (0.22), \grpo covers fewer contexts than the base model does (89\% against 98\%). Its apparent CSR is therefore concentrated on a subset of contexts, which reinforces the sample-efficiency concern raised above: at inference time, many contexts would require a prohibitive number of draws.
Context coverage also exposes the instability of the DPG-based baselines more sharply than the averaged CSR does. For vanilla \dpg, the coverage is strongly bimodal across seeds on \textit{ABB} ($43 \pm 38$) and \textit{BBB} ($50 \pm 46$)~--- some seeds cover most contexts while others cover none~--- and it drops to 0 on \textit{BBA} and \textit{ABA}. Likewise, \dpgws collapses on \textit{BBA} for two of the three seeds ($33 \pm 57$), whereas \dpgthresholdfull and \dpgmomentfull remain at $96 \pm 3$ and $99 \pm 1$ respectively. The only baseline which consistently reaches a reasonable coverage level (>50\%) is \cawp; this however comes at the expense of a large increase in $D_{\mathrm{KL}}$ as shown in Table~\ref{tab:personalization_split_sidebyside} and discussed previously.
Conversely, both curriculum variants maintain a lower $D_{\mathrm{KL}}$ while enabling a near-complete coverage on every profile, including the rarest ones where the base model itself only covers 34\% (\textit{BBA}) and 2\% (\textit{ABA}) of the train contexts. They therefore enforce the constraint across the whole context distribution, rather than only on the contexts where it was already within reach of the base model. 

\paragraph{Analysis of generated samples.}
Tables \ref{tab:personalization_examples_aab}-\ref{tab:personalization_examples_bba} in Appendix~\ref{app:samples} show one response per approach for three preference profiles spanning the range of constraint rarity: AAB (train base CSR of 2E-1), BBB (2E-3), and BBA (1E-4). All the responses answer the same question (\emph{``Why do headaches hurt worse than pain experienced in other parts of the body?''}) and satisfy the corresponding constraint, so that the effect of the preference profile can be appreciated on a fixed input.
We note how the profiles are clearly reflected in the generations.
For example, the responses for \textit{AAB} (\textit{simple}, \textit{concise}, \textit{formal}) are short and plainly worded~--- to the point, for some approaches, of merely asserting that several reasons exist without listing them, which satisfies the conciseness requirement but does not answer the question. %
In contrast, the responses satisfying \textit{BBB} (\textit{complex}, \textit{verbose}, \textit{formal}) are long and technical, invoking specific neuroscience concepts (\eg, the trigeminal nerve or nociceptors).
For \textit{BBA} (\textit{complex}, \textit{verbose}, \textit{friendly}), the rarest of the three profiles, the responses become grandiloquent, with a declamatory style and a complex lexicon.\footnote{Vanilla \dpg is the only approach for which no response satisfying the constraint was found for \textit{BBA}, consistently with the CSR of 0 reported in Table~\ref{tab:personalization_split_sidebyside}.
We therefore could not report any accepted sample for \dpg on this profile.}
We also note that some of the responses are partly incoherent, occasionally containing invented words (\eg, ``ophicron'' for \dpgmomentfull). This suggests that the verifier, which scores each trait from surface properties of the response, can to some extent be satisfied by style alone~--- a caveat to keep in mind when reading the verifier score as a proxy for quality.

\section{Related Work}
\label{sec:related_work}

\paragraph{Controllable text generation.} In order to obtain models that produce outputs that adhere to a desired constraint, one may make use of a set of techniques known as \emph{controllable text generation} \citep{zhang2023survey, liang2024controllable}.
This control is typically achieved via training- or inference-time approaches, both with limitations.
In the case of training approaches, each new constraint requires training a new model, which can be computationally expensive and potentially relies on the availability of samples that satisfy that constraint \citep[\ia]{khalifa2021distributional,korbak2022controlling,lu2022quark}.
As for inference-time approaches, it might be necessary to train and run discriminators that predict the constraint satisfaction based on partial completions alone \citep[\ia]{krause-etal-2021-gedi-generative,liu2021dexperts,yang-klein-2021-fudge},
to generate multiple samples during inference \citep[\ia]{chakraborty2024transfer,mudgal2024controlled,tu2024unlocking},
to backpropagate through the verifier during generation \citep[\ia]{Dathathri2020Plug,kumar2021controlled,kumar2022gradient,qin2022cold,ahmed2025semantic},
or to train tractable models, like Hidden Markov Models (HMMs), to approximate the base LLMs, resulting in a less accurate representation of the base model distribution and requiring very large amounts of samples for their training \citep{zhang2023tractable,zhang2024adaptable,weng2025trace}.
For both training- and inference-time approaches alike, improving output controllability comes with the risk of reducing the fluency and diversity of the generated outputs and of deviating significantly from the base model distribution \citep{kumar2021controlled,kumar2022gradient,kim2025guaranteed}.

In this work, we focus on Distributional Policy Gradient \citep[][DPG]{parshakova2019distributional,khalifa2021distributional,korbak2022controlling,korbak2022reinforcement,go2023aligning}, a training-time approach that minimizes the divergence between a target distribution, where a desired constraint is met, and the trained model.
In particular, we address a limitation of DPG that hinders it from learning a policy that satisfies rare constraints (see Section \ref{subsubsec:rare_constraints}).
One possibility is to follow \citet{kim2025guaranteed} and initialize DPG with a model fine-tuned on outputs obtained by constraint-aware prompting, as described in Section \ref{subsec:dpg_warmstart}.
However, doing so might result in an initial policy that diverges strongly from the target distribution, making it difficult for DPG to learn a final policy close to it, and additionally, it requires that the constraint can be verbalized into a prompt.
Instead, we leverage a curriculum approach (Section \ref{subsec:dpg_curriculum}), making it possible for the trained policy to approximate intermediate distributions increasingly closer to the final target distribution, while leveraging a verifier.

\paragraph{Curriculum learning for constraint satisfaction.} Curriculum learning is a training strategy where a model is trained by being exposed to increasingly more difficult examples \citep[\ia]{curriculum2009bengio,narvekar2020curriculum}.
Such strategies have been employed when training LLMs with reinforcement learning under sparse rewards, for example, by scheduling from easy to hard tasks \citep{bercovich2025llama,parashar2026curriculum}.
In the scope of controllable text generation, curriculum learning approaches typically define difficulty in terms of the training examples or the complexity of the defined constraint.
For example, \citet{agrawal2022imitation} gradually increase the complexity of edits for controllable text simplification, and \citet{ren-etal-2025-step, wang2025verifiable,ren-etal-2026-instructions} progressively increase the number of constraints within an instruction.

In this work, we focus on a fixed constraint, %
and make the intermediate target distributions increasingly closer to the (hard-to-satisfy) final target distribution, with the schedule set adaptively based on the samples obtained from the current policy, rather than determined in advance.
This way, we seek to keep the intermediate target distributions %
within reach of the current policy, \ie, satisfied by enough samples for DPG to receive training signal,
addressing the challenge of rare constraints described in Section \ref{subsubsec:rare_constraints}.
In contrast to prior work that focuses on number of constraints or example difficulty, our curriculum is defined directly in distributional terms, over the model outputs as opposed to over tasks or prompts.

\paragraph{Rare-event simulation and annealing.} The difficulty we address in this work is a particular instance of the broader problem of rare events in probabilistic models, studied extensively outside of the Natural Language Processing field,
\eg, with the cross-entropy method \citep[CE]{rubinstein1997optimization,rubinstein1999cross} and adaptive multilevel splitting \citep{cerou2007adaptive}.
Closest to \dpgthresholdfull, the CE method estimates the probability of a rare event~--- in this case defined as a score that exceeds some target threshold~--- by sampling from an auxiliary distribution where this event is more frequent.
Since samples satisfying this event are initially scarce, CE obtains this distribution iteratively, by fitting a simple parametric distribution to the samples whose score is higher than some intermediate threshold.
This threshold is set to an upper quantile of the scores for the samples of the current stage, and it increases at each iteration until it reaches the target threshold.
Our approach uses a similar quantile-derived schedule, but in our case each intermediate target is approximated by an autoregressive policy trained with \dpg, initialized from the policy obtained at the previous stage.
Additionally, the final policy is not used to estimate a probability, but instead to directly obtain samples that approximately follow the target distribution $p$.

Another line of work relies on techniques such as simulated tempering and annealed importance sampling \citep[\ia]{marinari1992simulated,neal2001annealed}, which sample from distributions that are hard to sample from directly by using intermediate distributions, such as the exponential tilts $p_{\lambda_i}$ that define our moment-based curriculum (\dpgmomentfull).
The closest instance of this line of work applied to LLMs is \citet{dorman2026rare}, that samples from the same exponentially tilted family $a(y)\, e^{-\lambda \phi(y)}$ (our score $s$ playing the role of $-\phi$) to \emph{estimate} rare-event statistics of a fixed model, %
with $\lambda$ increased along a schedule fixed in advance.
Instead, we fine-tune the policy itself, amortizing each $p_{\lambda_i}$ into an autoregressive policy via DPG so that samples can subsequently be obtained directly, warm-starting each stage from the previous one, and with the schedule of tilts obtained adaptively from the policy's own upper quantile.%

\section{Conclusion}
\label{sec:conclusion}

We addressed a limitation of DPG under rare constraints: because its gradient updates rely on policy samples that satisfy the constraint, a low acceptance rate results in little to no training signal in its early stage.
Our proposed curriculum approach targets this limitation by replacing the direct approximation of the target distribution with the approximation of a sequence of easier intermediate targets, whose difficulty is calibrated adaptively from the policy's own samples rather than fixed in advance.
We instantiated this curriculum approach in two ways, with intermediate targets defined by quantile-based thresholds (\dpgthresholdfull) or by moment matching on exponential tilts (\dpgmomentfull).
Both instantiations come with theoretical support for their idealized intermediate targets: the threshold-based curriculum's progress follows a telescoping decomposition of the target divergence, and the moment-based curriculum is backed by guarantees of well-posedness and monotonic progress (see Appendix~\ref{app:moment-curriculum}). %

Across both studied use cases, the curriculum variants recover the constraints on which vanilla \dpg training collapses, corresponding to the three rarest lexical words and the two rarest preference profiles, for which \dpg obtains a CSR of 0.
They also avoid the distributional distortion of \cawp, whose constraint satisfaction comes at a large $D_{\mathrm{KL}}$ cost, and the low inference-time sample efficiency of \grpo, whose apparent satisfaction rate on personalized constraints we found to be concentrated on a subset of contexts.
Compared to DPG-WS, they overall achieve comparable or better constraint satisfaction rates while relying only on the score verifier, whereas DPG-WS requires a prompt under which the model itself satisfies the constraint reasonably often, a requirement met by the constraints studied here, but not by constraints lacking a faithful verbal description.
Between the two variants, \dpgmomentfull{} is preferable overall, as it obtains a similar or lower $D_{\mathrm{KL}}$ than \dpgthresholdfull{} on the majority of constraints, a higher CSR on the rarest ones, and, unlike \dpgthresholdfull, is largely insensitive to the choice of the quantile hyperparameter, which makes it more practical for applications with new use-cases and constraints.

Different limitations of our work suggest directions for future research.
First, our theoretical guarantees are established for the idealized intermediate targets $p_i$ and not for the trained policies $\pi_i$ that DPG actually returns (Section~\ref{sec:targets-to-policies}), and thus, closing this gap is an open direction.
Second, our approach assumes a verifier providing a continuous score, and its behavior is only as good as that score.
Designing verifiers whose intermediate levels correspond to partial constraint satisfaction therefore seems as important as the curriculum itself. 
We also observed on the rarest personalization profiles that accepted responses sometimes contained invented words, indicating that a verifier scoring surface properties can be satisfied by style alone. This motivates the need for verifiers that preserve linguistic soundness on top of the initial constraints.
Third, evaluating the divergence from the target requires samples from it, which for the rarest constraints are particularly challenging to obtain. Studying means for collecting such samples more efficiently or defining tighter estimators is therefore an important direction, which could benefit from recent work on rare event analysis in LLMs~\citep{dorman2026rare}.
Finally, our experiments highlighted that constrained generation techniques can lead to constraint satisfaction  discrepancies across the different contexts considered.
While we showed that the proposed curriculum approaches were able to provide a better coverage across contexts than baselines, we nonetheless found that different contexts lead to highly diverse constraint satisfaction rates.
It would then be relevant to devise techniques that ensure a minimum CSR for all training contexts, preventing learned policies from being focused on satisfying only a subset of contexts.

{
    \small
    \bibliographystyle{ieeenat_fullname}
    \bibliography{main}

@article{WainwrightJordan2008,
  author  = {Wainwright, Martin J. and Jordan, Michael I.},
  title   = {Graphical Models, Exponential Families, and Variational Inference},
  journal = {Foundations and Trends in Machine Learning},
  volume  = {1},
  number  = {1--2},
  pages   = {1--305},
  year    = {2008}
}

@article{abouelenin2025phi,
  title={Phi-4-mini technical report: Compact yet powerful multimodal language models via mixture-of-loras},
  author={Abouelenin, Abdelrahman and Ashfaq, Atabak and Atkinson, Adam and Awadalla, Hany and Bach, Nguyen and Bao, Jianmin and Benhaim, Alon and Cai, Martin and Chaudhary, Vishrav and Chen, Congcong and others},
  journal={arXiv preprint arXiv:2503.01743},
  year={2025}
}

@inproceedings{agrawal2022imitation,
    title = "An Imitation Learning Curriculum for Text Editing with Non-Autoregressive Models",
    author = "Agrawal, Sweta  and
      Carpuat, Marine",
    booktitle = "ACL",
    year = "2022",
    pages = "7550--7563",
}

@inproceedings{
    ahmed2025semantic,
    title={Semantic Probabilistic Control of Language Models},
    author={Kareem Ahmed and Catarina G Bel{\'e}m and Padhraic Smyth and Sameer Singh},
    booktitle={SPIGM@NeurIPS},
    year={2025},
}

@book{amarinagaoka2000methods,
  author    = {Amari, Shun-ichi and Nagaoka, Hiroshi},
  title     = {Methods of Information Geometry},
  series    = {Translations of Mathematical Monographs},
  volume    = {191},
  publisher = {American Mathematical Society},
  year      = {2000}
}

@misc{bakouch2025smollm3,
  title={{SmolLM3: smol, multilingual, long-context reasoner}},
  author={Bakouch, Elie and Ben Allal, Loubna and Lozhkov, Anton and Tazi, Nouamane and Tunstall, Lewis and Patiño, Carlos Miguel and Beeching, Edward and Roucher, Aymeric and Reedi, Aksel Joonas and Gallouédec, Quentin and Rasul, Kashif and Habib, Nathan and Fourrier, Clémentine and Kydlicek, Hynek and Penedo, Guilherme and Larcher, Hugo and Morlon, Mathieu and Srivastav, Vaibhav and Lochner, Joshua and Nguyen, Xuan-Son and Raffel, Colin and von Werra, Leandro and Wolf, Thomas},
  year={2025},
  howpublished={\url{https://huggingface.co/blog/smollm3}}
}

@article{banerjee2005clustering,
  author  = {Banerjee, Arindam and Merugu, Srujana and Dhillon, Inderjit S. and Ghosh, Joydeep},
  title   = {Clustering with {B}regman Divergences},
  journal = {Journal of Machine Learning Research},
  volume  = {6},
  number  = {58},
  pages   = {1705--1749},
  year    = {2005}
}

@article{bercovich2025llama,
  title={Llama-nemotron: Efficient reasoning models},
  author={Bercovich, Akhiad and Levy, Itay and Golan, Izik and Dabbah, Mohammad and El-Yaniv, Ran and Puny, Omri and Galil, Ido and Moshe, Zach and Ronen, Tomer and Nabwani, Najeeb and others},
  journal={arXiv preprint arXiv:2505.00949},
  year={2025}
}

@article{bigeard2025finance,
  title={Finance agent benchmark: Benchmarking llms on real-world financial research tasks},
  author={Bigeard, Antoine and Nashold, Langston and Krishnan, Rayan and Wu, Shirley},
  journal={arXiv preprint arXiv:2508.00828},
  year={2025}
}

@book{billingsley1995probability,
  author    = {Billingsley, Patrick},
  title     = {Probability and Measure},
  edition   = {3rd},
  publisher = {Wiley},
  year      = {1995}
}

@book{Brown1986,
  author    = {Brown, Lawrence D.},
  title     = {Fundamentals of Statistical Exponential Families with Applications in Statistical Decision Theory},
  publisher = {Institute of Mathematical Statistics},
  year      = {1986}
}

@article{cerou2007adaptive,
  title={Adaptive multilevel splitting for rare event analysis},
  author={C{\'e}rou, Fr{\'e}d{\'e}ric and Guyader, Arnaud},
  journal={Stochastic Analysis and Applications},
  volume={25},
  number={2},
  pages={417--443},
  year={2007},
  publisher={Taylor \& Francis}
}

@inproceedings{curriculum2009bengio,
    author = {Bengio, Yoshua and Louradour, J\'{e}r\^{o}me and Collobert, Ronan and Weston, Jason},
    title = {Curriculum learning},
    year = {2009},
    booktitle = {ICML},
    pages = {41–48},
}

@inproceedings{chakraborty2024transfer,
  title={Transfer q-star: Principled decoding for llm alignment},
  author={Chakraborty, Souradip and Ghosal, Soumya Suvra and Yin, Ming and Manocha, Dinesh and Wang, Mengdi and Bedi, Amrit Singh and Huang, Furong},
  booktitle={NeurIPS},
  year={2024}
}

@article{
    chen2024a,
    title={A Survey on Large Language Models for Critical Societal Domains: Finance, Healthcare, and Law},
    author={Zhiyu Chen and Jing Ma and Xinlu Zhang and Nan Hao and An Yan and Armineh Nourbakhsh and Xianjun Yang and Julian McAuley and Linda Ruth Petzold and William Yang Wang},
    journal={Transactions on Machine Learning Research},
    year={2024}
}

@article{Csiszar1975,
  author  = {Csisz{\'a}r, Imre},
  title   = {I-Divergence Geometry of Probability Distributions and Minimization Problems},
  journal = {The Annals of Probability},
  volume  = {3},
  number  = {1},
  pages   = {146--158},
  year    = {1975}
}

@article{csiszar1984sanov,
  author  = {Csisz{\'a}r, Imre},
  title   = {Sanov Property, Generalized {I}-Projection and a Conditional Limit Theorem},
  journal = {The Annals of Probability},
  volume  = {12},
  number  = {3},
  pages   = {768--793},
  year    = {1984},
  doi     = {10.1214/aop/1176993227}
}

@article{CsiszarShields2004,
    author = {Csisz{\'a}r, Imre and Shields, Paul C.},
    title = {Information theory and statistics: a tutorial},
    year = {2004},
    publisher = {Now Publishers Inc.},
    volume = {1},
    number = {4},
    journal = {Communications and Information Theory},
    pages = {417--528},
    numpages = {112}
}

@inproceedings{
    Dathathri2020Plug,
    title={Plug and Play Language Models: A Simple Approach to Controlled Text Generation},
    author={Sumanth Dathathri and Andrea Madotto and Janice Lan and Jane Hung and Eric Frank and Piero Molino and Jason Yosinski and Rosanne Liu},
    booktitle={ICLR},
    year={2020},
}

@book{dembo1998large,
  author    = {Dembo, Amir and Zeitouni, Ofer},
  title     = {Large Deviations Techniques and Applications},
  edition   = {2nd},
  publisher = {Springer},
  year      = {1998}
}

@inproceedings{dorman2026rare,
    title={Rare Event Analysis of Large Language Models},
    author={Jake McAllister Dorman and Edward Gillman and Dominic C Rose and Jamie F. Mair and Juan P. Garrahan},
    booktitle={ICML},
    year={2026},
}

@inproceedings{go2023aligning,
  title={Aligning Language Models with Preferences through $f$-divergence Minimization},
  author={Go, Dongyoung and Korbak, Tomasz and Kruszewski, Germ{\'a}n and Rozen, Jos and Ryu, Nahyeon and Dymetman, Marc},
  booktitle={ICML},
  year={2023},
}

@inproceedings{hu2022lora,
  title={Lo{RA}: Low-Rank Adaptation of Large Language Models},
  author={Edward J Hu and Yelong Shen and Phillip Wallis and Zeyuan Allen-Zhu and Yuanzhi Li and Shean Wang and Lu Wang and Weizhu Chen},
  booktitle={ICLR},
  year={2022},
}

@inproceedings{
    jang2024personalized,
    title={Personalized Soups: Personalized Large Language Model Alignment via Post-hoc Parameter Merging},
    author={Joel Jang and Seungone Kim and Bill Yuchen Lin and Yizhong Wang and Jack Hessel and Luke Zettlemoyer and Hannaneh Hajishirzi and Yejin Choi and Prithviraj Ammanabrolu},
    booktitle={AFM@NeurIPS},
    year={2024},
}

@inproceedings{khalifa2021distributional,
  title={A Distributional Approach to Controlled Text Generation},
  author={Khalifa, Muhammad and Elsahar, Hady and Dymetman, Marc},
  booktitle={ICLR},
  year={2021},
}

@inproceedings{kim2025guaranteed,
  title={Guaranteed Generation from Large Language Models},
  author={Kim, Minbeom and Thonet, Thibaut and Rozen, Jos and Lee, Hwaran and Jung, Kyomin and Dymetman, Marc},
  booktitle={ICLR},
  year={2025},
}

@inproceedings{kingma2015adam,
  title     = {Adam: A Method for Stochastic Optimization},
  author    = {Kingma, Diederik P. and Ba, Jimmy},
  booktitle = {ICLR},
  year      = {2015},
}

@inproceedings{korbak2022controlling,
  title={Controlling conditional language models without catastrophic forgetting},
  author={Korbak, Tomasz and Elsahar, Hady and Kruszewski, Germ{\'a}n and Dymetman, Marc},
  booktitle={ICML},
  year={2022},
}

@inproceedings{korbak2022reinforcement,
  title={On reinforcement learning and distribution matching for fine-tuning language models with no catastrophic forgetting},
  author={Korbak, Tomasz and Elsahar, Hady and Kruszewski, Germ{\'a}n and Dymetman, Marc},
  booktitle={NeurIPS},
  year={2022}
}

@inproceedings{krause-etal-2021-gedi-generative,
    title = "{G}e{D}i: Generative Discriminator Guided Sequence Generation",
    author = "Krause, Ben  and
      Gotmare, Akhilesh Deepak  and
      McCann, Bryan  and
      Keskar, Nitish Shirish  and
      Joty, Shafiq  and
      Socher, Richard  and
      Rajani, Nazneen Fatema",
    booktitle = "EMNLP",
    year = "2021",
    pages = "4929--4952"
}

@inproceedings{kruszewski-etal-2023-disco,
    title = "disco: a toolkit for Distributional Control of Generative Models",
    author = "Kruszewski, Germ{\'a}n  and
      Rozen, Jos  and
      Dymetman, Marc",
    booktitle = "ACL",
    year = "2023",
    pages = "144--160",
}

@inproceedings{
    kruszewski2026whatever,
    title={Whatever Remains Must Be True: Filtering Drives Reasoning in {LLM}s, Shaping Diversity},
    author={Germ{\'a}n Kruszewski and Pierre Erbacher and Jos Rozen and Marc Dymetman},
    booktitle={ICLR},
    year={2026},
}

@book{kullback1959information,
  author    = {Kullback, Solomon},
  title     = {Information Theory and Statistics},
  publisher = {Wiley},
  year      = {1959}
}

@inproceedings{kumar2021controlled,
  title={Controlled text generation as continuous optimization with multiple constraints},
  author={Kumar, Sachin and Malmi, Eric and Severyn, Aliaksei and Tsvetkov, Yulia},
  booktitle={NeurIPS},
  year={2021}
}

@inproceedings{kumar2022gradient,
  title={Gradient-based Constrained Sampling from Language Models},
  author={Kumar, Sachin and Paria, Biswajit and Tsvetkov, Yulia},
  booktitle={EMNLP},
  year={2022}
}

@incollection{lecun2006ebm,
  title={A tutorial on energy-based learning},
  author={LeCun, Yann and Chopra, Sumit and Hadsell, Raia and Ranzato, Marc'Aurelio and Huang, Fu Jie},
  booktitle={Predicting structured data},
  editor={G\"{o}khan Bakir and Thomas Hofmann and Bernhard Schölkopf and Alexander J. Smola and Ben Taskar and S.V.N Vishwanathan},
  publisher={MIT Press},
  year={2006}
}

@article{liang2024controllable,
  title={Controllable text generation for large language models: A survey},
  author={Liang, Xun and Wang, Hanyu and Wang, Yezhaohui and Song, Shichao and Yang, Jiawei and Niu, Simin and Hu, Jie and Liu, Dan and Yao, Shunyu and Xiong, Feiyu and others},
  journal={arXiv preprint arXiv:2408.12599},
  year={2024}
}

@inproceedings{liu2021dexperts,
    title = "{DE}xperts: Decoding-Time Controlled Text Generation with Experts and Anti-Experts",
    author = "Liu, Alisa  and
      Sap, Maarten  and
      Lu, Ximing  and
      Swayamdipta, Swabha  and
      Bhagavatula, Chandra  and
      Smith, Noah A.  and
      Choi, Yejin",
    booktitle = "ACL",
    year = "2021",
    pages = "6691--6706"
}

@inproceedings{
    loshchilov2018decoupled,
    title={Decoupled Weight Decay Regularization},
    author={Ilya Loshchilov and Frank Hutter},
    booktitle={ICLR},
    year={2019},
}

@inproceedings{lu2022quark,
  title={Quark: Controllable text generation with reinforced unlearning},
  author={Lu, Ximing and Welleck, Sean and Hessel, Jack and Jiang, Liwei and Qin, Lianhui and West, Peter and Ammanabrolu, Prithviraj and Choi, Yejin},
  booktitle={NeurIPS},
  year={2022}
}

@article{marinari1992simulated,
  title={Simulated tempering: a new Monte Carlo scheme},
  author={Marinari, Enzo and Parisi, Giorgio},
  journal={Europhysics Letters},
  volume={19},
  number={6},
  pages={451--458},
  year={1992}
}

@inproceedings{mikolov2013distributed,
  title={Distributed representations of words and phrases and their compositionality},
  author={Mikolov, Tomas and Sutskever, Ilya and Chen, Kai and Corrado, Greg S and Dean, Jeff},
  booktitle={NeurIPS},
  year={2013}
}

@inproceedings{mudgal2024controlled,
  title={Controlled Decoding from Language Models},
  author={Mudgal, Sidharth and Lee, Jong and Ganapathy, Harish and Li, YaGuang and Wang, Tao and Huang, Yanping and Chen, Zhifeng and Cheng, Heng-Tze and Collins, Michael and Strohman, Trevor and others},
  booktitle={ICML},
  year={2024},
}

@article{narvekar2020curriculum,
  title={Curriculum learning for reinforcement learning domains: A framework and survey},
  author={Narvekar, Sanmit and Peng, Bei and Leonetti, Matteo and Sinapov, Jivko and Taylor, Matthew E and Stone, Peter},
  journal={Journal of Machine Learning Research},
  volume={21},
  number={181},
  pages={1--50},
  year={2020}
}

@article{neal2001annealed,
  title={Annealed importance sampling},
  author={Neal, Radford M},
  journal={Statistics and computing},
  volume={11},
  number={2},
  pages={125--139},
  year={2001},
  publisher={Springer}
}

@inproceedings{
    parashar2026curriculum,
    title={Curriculum Reinforcement Learning from Easy to Hard Tasks Improves {LLM} Reasoning},
    author={Shubham Parashar and Shurui Gui and Xiner Li and Hongyi Ling and Sushil Vemuri and Blake Olson and Eric Li and Yu Zhang and James Caverlee and Dileep Kalathil and Shuiwang Ji},
    booktitle={ICLR},
    year={2026},
}

@article{parshakova2019distributional,
  title={Distributional reinforcement learning for energy-based sequential models},
  author={Parshakova, Tetiana and Andreoli, Jean-Marc and Dymetman, Marc},
  journal={arXiv preprint arXiv:1912.08517},
  year={2019}
}

@inproceedings{paszke2019pytorch,
  title={Pytorch: An imperative style, high-performance deep learning library},
  author={Paszke, Adam and Gross, Sam and Massa, Francisco and Lerer, Adam and Bradbury, James and Chanan, Gregory and Killeen, Trevor and Lin, Zeming and Gimelshein, Natalia and Antiga, Luca and others},
  booktitle={NeurIPS},
  year={2019}
}

@inproceedings{qin2022cold,
  title={Cold decoding: Energy-based constrained text generation with langevin dynamics},
  author={Qin, Lianhui and Welleck, Sean and Khashabi, Daniel and Choi, Yejin},
  booktitle={NeurIPS},
  year={2022}
}

@inproceedings{rehurek2010lrec,
      title = {{Software Framework for Topic Modelling with Large Corpora}},
      author = {Radim {\v R}eh{\r u}{\v r}ek and Petr Sojka},
      booktitle = {LREC},
      pages = {45--50},
      year = 2010,
      day = 22,
      language={English}
}

@inproceedings{ren-etal-2025-step,
    title = "Step-by-Step Mastery: Enhancing Soft Constraint Following Ability of Large Language Models",
    author = "Ren, Qingyu  and
      Zeng, Jie  and
      He, Qianyu  and
      Liang, Jiaqing  and
      Xiao, Yanghua  and
      Zhou, Weikang  and
      Sun, Zeye  and
      Yu, Fei",
    booktitle = "ACL",
    year = "2025",
    pages = "19581--19596",
}

@inproceedings{ren-etal-2026-instructions,
    title = "Instructions are all you need: Self-supervised Reinforcement Learning for Instruction Following",
    author = "Ren, Qingyu  and
      He, Qianyu  and
      Chang, Powei  and
      Zeng, Jie  and
      Sun, Zeye  and
      Yu, Fei  and
      Liang, Jiaqing  and
      Xiao, Yanghua",
    booktitle = "ACL",
    year = "2026",
    pages = "4755--4776",
}

@article{rubinstein1997optimization,
  title={Optimization of computer simulation models with rare events},
  author={Rubinstein, Reuven Y.},
  journal={European Journal of Operational Research},
  volume={99},
  number={1},
  pages={89--112},
  year={1997},
  publisher={Elsevier}
}

@article{rubinstein1999cross,
  title={The cross-entropy method for combinatorial and continuous optimization},
  author={Rubinstein, Reuven Y.},
  journal={Methodology and computing in applied probability},
  volume={1},
  number={2},
  pages={127--190},
  year={1999},
  publisher={Springer}
}

@article{shao2024deepseekmath,
  title={Deepseekmath: Pushing the limits of mathematical reasoning in open language models},
  author={Shao, Zhihong and Wang, Peiyi and Zhu, Qihao and Xu, Runxin and Song, Junxiao and Bi, Xiao and Zhang, Haowei and Zhang, Mingchuan and Li, Y.K. and Wu, Y. and others},
  journal={arXiv preprint arXiv:2402.03300},
  year={2024}
}

@inproceedings{thonet-etal-2025-fast,
    title = "{F}a{ST}: Feature-aware Sampling and Tuning for Personalized Preference Alignment with Limited Data",
    author = "Thonet, Thibaut  and
      Kruszewski, Germ{\'a}n  and
      Rozen, Jos  and
      Erbacher, Pierre  and
      Dymetman, Marc",
    booktitle = "EMNLP",
    year = "2025",
    pages = "9341--9370",
}

@inproceedings{tu2024unlocking,
  title={Unlocking Anticipatory Text Generation: A Constrained Approach for Large Language Models Decoding},
  author={Tu, Lifu and Yavuz, Semih and Qu, Jin and Xu, Jiacheng and Meng, Rui and Xiong, Caiming and Zhou, Yingbo},
  booktitle={EMNLP},
  year={2024}
}

@article{vidgen2026apex,
  title={APEX-agents},
  author={Vidgen, Bertie and Mann, Austin and Fennelly, Abby and Stanly, John Wright and Rothman, Lucas and Burstein, Marco and Benchek, Julien and Ostrofsky, David and Ravichandran, Anirudh and Sur, Debnil and others},
  journal={arXiv preprint arXiv:2601.14242},
  year={2026}
}

@article{vishwanath2026general,
  title={General-purpose large language models outperform specialized clinical AI tools on medical benchmarks},
  author={Vishwanath, Krithik and Alyakin, Anton and Ghosh, Mrigayu and Hage, Ali and Neifert, Sean N and Orillac, Cordelia and Mandelberg, Nataniel J and Khan, Hammad A and Lee, Jin Vivian and Yao, Jie J and others},
  journal={Nature Medicine},
  pages={2405--2409},
  year={2026},
  publisher={Nature Publishing Group},
  volume={32}
}

@misc{vonwerra2022trl,
  author = {Leandro von Werra and Younes Belkada and Lewis Tunstall and Edward Beeching and Tristan Thrush and Nathan Lambert and Shengyi Huang and Kashif Rasul and Quentin Gallouédec},
  title = {{TRL}: Transformers Reinforcement Learning},
  year = {2020},
  publisher = {GitHub},
  howpublished = {\url{https://github.com/huggingface/trl}}
}

@article{warner2024smarter,
  title={Smarter, better, faster, longer: A modern bidirectional encoder for fast, memory efficient, and long context finetuning and inference},
  author={Benjamin Warner and Antoine Chaffin and Benjamin Clavié and Orion Weller and Oskar Hallström and Said Taghadouini and Alexis Gallagher and Raja Biswas and Faisal Ladhak and Tom Aarsen and Nathan Cooper and Griffin Adams and Jeremy Howard and Iacopo Poli},
  journal={arXiv preprint arXiv:2412.13663},
  year={2024}
}

@inproceedings{wang2025verifiable,
    title = "Verifiable Format Control for Large Language Model Generations",
    author = "Wang, Zhaoyang  and
      Jiang, Jinqi  and
      Zhou, Huichi  and
      Zheng, Wenhao  and
      Zhang, Xuchao  and
      Bansal, Chetan  and
      Yao, Huaxiu",
    booktitle = "NAACL",
    year = "2025",
    pages = "3499--3513",
}

@inproceedings{weng2025trace,
  title={TRACE Back from the Future: A Probabilistic Reasoning Approach to Controllable Language Generation},
  author={Weng, Gwen Yidou and Wang, Benjie and Van den Broeck, Guy},
  booktitle={ICML},
  year={2025},
}

@inproceedings{wolf-etal-2020-transformers,
    title = "Transformers: State-of-the-Art Natural Language Processing",
    author = "Thomas Wolf and Lysandre Debut and Victor Sanh and Julien Chaumond and Clement Delangue and Anthony Moi and Pierric Cistac and Tim Rault and Rémi Louf and Morgan Funtowicz and Joe Davison and Sam Shleifer and Patrick von Platen and Clara Ma and Yacine Jernite and Julien Plu and Canwen Xu and Teven Le Scao and Sylvain Gugger and Mariama Drame and Quentin Lhoest and Alexander M. Rush",
    booktitle = "EMNLP",
    year = "2020",
    pages = "38--45"
}

@inproceedings{yang-klein-2021-fudge,
    title = "{FUDGE}: Controlled Text Generation With Future Discriminators",
    author = "Yang, Kevin  and
      Klein, Dan",
    booktitle = "NAACL",
    year = "2021",
}

@article{zhang2023survey,
  title={A survey of controllable text generation using transformer-based pre-trained language models},
  author={Zhang, Hanqing and Song, Haolin and Li, Shaoyu and Zhou, Ming and Song, Dawei},
  journal={ACM Computing Surveys},
  year={2023},
}

@inproceedings{zhang2023tractable,
  title={Tractable control for autoregressive language generation},
  author={Zhang, Honghua and Dang, Meihua and Peng, Nanyun and Van den Broeck, Guy},
  booktitle={ICML},
  year={2023},
}

@inproceedings{zhang2024adaptable,
  title={Adaptable logical control for large language models},
  author={Zhang, Honghua and Kung, Po-Nien and Yoshida, Masahiro and Van den Broeck, Guy and Peng, Nanyun},
  booktitle={NeurIPS},
  year={2024}
}

@article{zhou2023instruction,
  title={Instruction-following evaluation for large language models},
  author={Zhou, Jeffrey and Lu, Tianjian and Mishra, Swaroop and Brahma, Siddhartha and Basu, Sujoy and Luan, Yi and Zhou, Denny and Hou, Le},
  journal={arXiv preprint arXiv:2311.07911},
  year={2023}
}
}

\clearpage

\appendix

\section{LLM Usage Statement}

Beyond our use of LLMs as models and judges in our experiments, we relied on AI assistants in this work to polish the text (grammar and phrasing), to assist with drafting the mathematical proofs in Appendix~\ref{app:moment-curriculum} and with writing the source code, and to complement our efforts in identifying related work. All suggestions from these assistants were reviewed and validated by the authors, who take full responsibility for the content of this work. All research ideas, methods, theoretical results, experimental design, analysis, interpretation of results, and scientific contributions are original work of the authors.

\section{Complements on Algorithms}
\label{app:complements-algo}

\subsection{Conditional DPG}
\label{app:cdpg-algo}

\newcommand{\xc}{x}

\begin{algorithm}
\caption{cDPG}
\begin{algorithmic}[1]
\State $\pi_\theta \gets \pi_0$ \label{algo-line:cdpg-pi-initialization}
\Comment{Initialize current policy, with $\pi_0 = a$, the base model}
\State{$\hat{Z}_k\gets 0$ \textbf{for} $k\in\{1, \ldots, K\}$ } \label{algo-line:cdpg-Z-initialization} \Comment{Initialize $Z_k$ estimates for each context}
\For{$m = 1$ to $M$} \label{algo-line:cdpg-step-loop} \Comment{$M$ is the number of steps}
    \For{each context $\xc_k$ in $\{\xc_1, \ldots, \xc_K\}$} \label{algo-line:cdpg-context-loop} \Comment{Loop over the $K$ contexts}
        \State Sample $\{y_i^k\}_{i=1}^{I} \sim \pi_\theta(\cdot | \xc_k)$ \label{algo-line:cdpg-sample-from-pit} \Comment{Sample from the current policy, conditioned on context $\xc_k$}
        \For{$i = 1$ to $I$}
            \State $P_i^k\gets P(y_i^k|\xc_k)$ \label{algo-line:cdpg-Pi} \Comment{Evaluate under the (unnormalized) target EBM}
            \State $\pi_i^k\gets \pi_\theta(y_i^k|\xc_k)$ \label{algo-line:cdpg-pii} \Comment{Evaluate under the current policy}
        \EndFor
        \State $\hat{Z}_{k} \gets \frac{(m-1)\hat{Z}_{k}\ +\ I^{-1} \sum_{i=1}^I \frac{P_i^k}{\pi_i^k}}{m}$ \label{algo-line:cdpg-Z-estimate} \Comment{Context-specific estimate of $Z$ (moving average)}
        \If{$\hat{Z}_{k} \neq 0$} \label{algo-line:cdpg-if-nonnull-Z}
            \For{$i = 1$ to $I$}
                \State {$\theta \gets \theta + \lr\ \frac{P_i^k}{\hat{Z}_{k} \pi_i^k} \nabla_\theta \log  \pi_\theta(y_i^k|\xc_k)$} \label{algo-line:cdpg-update} \Comment{Policy update weighted by the importance ratio}
            \EndFor
        \EndIf
    \EndFor
\EndFor
\State \textbf{return} $\pi_\theta$
\end{algorithmic}
\label{algo:cdpg}
\end{algorithm}

Algorithm~\ref{algo:cdpg} presents cDPG~\citep{korbak2022controlling}, the conditional generalization of DPG (Algorithm~\ref{algo:dpg}) used throughout this work whenever the constraint must be enforced across a set of contexts $\{\xc_1,\ldots,\xc_K\}$ (rather than for a single, unconditional target distribution) as is the case for the personalization constraint of Section~\ref{subsec:personalization_constraint}.
Within each context, the algorithm is used as in unconditional DPG, where for context $\xc_k$ (Line~\ref{algo-line:cdpg-context-loop}), a batch of samples is drawn from the current policy conditioned on $\xc_k$ (Line~\ref{algo-line:cdpg-sample-from-pit}) and evaluated under the target EBM and the current policy (Lines~\ref{algo-line:cdpg-Pi}-\ref{algo-line:cdpg-pii}).
In this case, the difference is that the normalizer $\hat{Z}_k$ (Line~\ref{algo-line:cdpg-Z-estimate}) and the resulting policy update (Line~\ref{algo-line:cdpg-update}) are computed independently for each context, so that the update at every training step reflects the constraint as it applies to every context.%

\subsection{\dpgthresholdfull}
\label{app:dpg-step-t-algo}

\begin{algorithm}
\caption{\dpgthresholdfull with Quantile-based Threshold}
\begin{algorithmic}[1]
\Require 
base model $a$; 
contexts $\{x_1,\ldots,x_K\}$; 
score function $s$; 
upper quantile level $\alpha$; 
target threshold $\tau_{\text{target}}$; 
maximum number of stages $N$; 
number of steps per stage $M$; 
number of samples per context $J$
\Ensure 
updated policy $\pi$
\State $\pi \gets \pi_0$ \label{algo-line:t-init} \Comment{Initialize current policy, with $\pi_0 = a$, the base model}
\State $T \gets N \cdot M$ \label{algo-line:t-budget} \Comment{Total training budget: $N$ stages, $M$ steps each}
\For{$i = 1$ to $N$} \label{algo-line:t-stage-loop}
    \For{each context $x_k$ in $\{x_1, \ldots, x_K\}$} \label{algo-line:t-context-loop}
        \State Sample $\{y_{k}^j\}_{j=1}^{J} \sim \pi(\cdot | x_k)$ \label{algo-line:t-sample} \Comment{Draw samples from the current policy}
        \State $S_k \gets \{s(y_{k}^j)\}_{j=1}^{J}$ \label{algo-line:t-scores} \Comment{Compute the scores for each sample}
        \State $S_{k,\alpha} \gets \text{QuantileSet}(S_k, 1-\alpha)$ \label{algo-line:t-quantile} \Comment{Find the $\alpha$-upper quantile set relative to the scores}
        \State $\tau_{k,\alpha} \gets \text{Min}(S_{k,\alpha})$ \label{algo-line:t-threshold} \Comment{Compute the minimum over the scores in the quantile}
    \EndFor
    \State  $\tau_{\alpha} \gets \text{Mean}(\{\tau_{k,\alpha}\}_{k=1}^K)$ \label{algo-line:t-avg-threshold} \Comment{Average the thresholds over contexts}
    \If{$\tau_{\alpha} < \tau_{\text{target}}$ and $i \leq N-1$} \label{algo-line:t-if} \Comment{Target threshold or last stage not reached yet}
        \State $P_{\tau_{\alpha}} \gets a \cdot b_{(\tau_{\alpha})}$ \label{algo-line:t-ebm} \Comment{Target EBM based on the current $\tau_{\alpha}$}
        \State $\pi \gets \text{cDPG}(\pi, P_{\tau_{\alpha}},\, \text{steps}=M)$ \label{algo-line:t-cdpg} \Comment{Fine-tune $\pi$ with cDPG for $M$ steps}
        \State $T\gets T - M$ \label{algo-line:t-budget-update} \Comment{Update the remaining steps count}
    \Else \Comment{Final stage: run cDPG with final constraint}
        \State $P \gets a \cdot b$ \label{algo-line:t-final-ebm} \Comment{Target EBM based on the final constraint}
        \State $\pi \gets \text{cDPG}(\pi, P,\, \text{steps}=T)$ \label{algo-line:t-final-cdpg} \Comment{Fine-tune $\pi$ with cDPG for all the remaining steps}
        \State \textbf{break}
    \EndIf
\EndFor
\end{algorithmic}
\label{algo:dpg-step}
\end{algorithm}

Algorithm~\ref{algo:dpg-step} presents the conditional form of \dpgthresholdfull, the threshold-based curriculum introduced in Section~\ref{sec:hard-thresholds}.
The policy is initialized with the base model (Line~\ref{algo-line:t-init}), and the total training budget is set to $T = N \cdot M$ training steps, where $N$ corresponds to the maximum number of curriculum stages of $M$ steps each (Line~\ref{algo-line:t-budget}).

Each stage begins by determining what the next intermediate target should be, based on the quantile of the policy samples' scores.
For every context $x_k$ (Line~\ref{algo-line:t-context-loop}), the algorithm draws $J$ samples from the current policy (Line~\ref{algo-line:t-sample}) and scores them with the verifier (Line~\ref{algo-line:t-scores}).
It then retains the $\alpha$-upper quantile set of those scores (Line~\ref{algo-line:t-quantile}), whose smallest element is the threshold that delimits it (Line~\ref{algo-line:t-threshold}).
Averaging these per-context thresholds (Line~\ref{algo-line:t-avg-threshold}) results in the threshold $\tau_{\alpha}$ that defines the next intermediate target.

The stage then either advances the curriculum or closes it (Line~\ref{algo-line:t-if}).
As long as $\tau_{\alpha}$ has not reached the target threshold $\tau_{\text{target}}$ and stages remain, the algorithm builds the relaxed EBM, $P_{\tau_{\alpha}} = a \cdot b_{(\tau_{\alpha})}$ (Line~\ref{algo-line:t-ebm}), approximates it with cDPG for $M$ steps (Line~\ref{algo-line:t-cdpg}), and discounts those steps from the remaining budget (Line~\ref{algo-line:t-budget-update}).
Otherwise the curriculum terminates, with the algorithm switching to the EBM of the true constraint, $P = a \cdot b$ (Line~\ref{algo-line:t-final-ebm}), and spending all of the remaining budget $T$ on it (Line~\ref{algo-line:t-final-cdpg}).
The curriculum therefore stops either once the policy's own upper quantile reaches $\tau_{\text{target}}$, or at the pre-defined stage $N$.
In both cases, the final cDPG stage uses the exact constraint, so that the returned policy approximates $p \propto a\cdot b$ rather than one of its relaxations.

\subsection{\dpgmomentfull}
\label{app:dpg-step-m-algo}

\begin{algorithm}
\caption{\dpgmomentfull with Quantile-based Moment}
\begin{algorithmic}[1]
\Require 
base model $a$; 
contexts $\{x_1,\ldots,x_K\}$; 
score function $s$; 
upper quantile level $\alpha$; 
target moment $\mu_{\text{target}}$; 
maximum number of stages $N$; 
number of steps per stage $M$; 
number of samples per context $J$
\Ensure 
updated policy $\pi$
\State $\pi \gets \pi_0$ \label{algo-line:m-init} \Comment{Initialize current policy, with $\pi_0 = a$, the base model}
\State $T \gets N \cdot M$ \label{algo-line:m-budget} \Comment{Total training budget: $N$ stages, $M$ steps each}
\State $\lambda \gets 0$ \label{algo-line:m-lambda-init} \Comment{Natural parameter for the target tilted EBM}
\For{$i = 1$ to $N$} \label{algo-line:m-stage-loop}
    \For{each context $x_k$ in $\{x_1, \ldots, x_K\}$} \label{algo-line:m-context-loop}
        \State Sample $\{y_{k}^j\}_{j=1}^{J} \sim \pi(\cdot | x_k)$ \label{algo-line:m-sample} \Comment{Draw samples from the current policy}
        \State $S_k \gets \{s(y_{k}^j)\}_{j=1}^{J}$ \label{algo-line:m-scores} \Comment{Compute the scores for each sample}
        \State $S_{k,\alpha} \gets \text{QuantileSet}(S_k, 1-\alpha)$ \label{algo-line:m-quantile} \Comment{Find the $\alpha$-upper quantile set relative to the scores}
        \State $\mu_{k,\alpha} \gets \text{Mean}(S_{k,\alpha})$ \label{algo-line:m-moment} \Comment{Compute the mean over the scores in the quantile}
    \EndFor
    \State  $\mu_{\alpha} \gets \text{Mean}(\{\mu_{k,\alpha}\}_{k=1}^K)$ \label{algo-line:m-avg-moment} \Comment{Average the moments over contexts}
    \If{$\mu_{\alpha} < \mu_{\text{target}}$ and $i \leq N-1$} \label{algo-line:m-if} \Comment{Target moment or last stage not reached yet}
        \State $\lambda \gets \lambda + \text{MomentMatching}(\{S_k\}_{k=1}^K, \mu_{\alpha})$ \label{algo-line:m-moment-matching} \Comment{Find the $\bar\lambda$ leading to moment $\mu_{\alpha}$ (Algorithm~\ref{algo:moment-matching})}
        \State $P_{\lambda} \gets a \cdot e^{\lambda \, s}$ \label{algo-line:m-ebm} \Comment{Target EBM based on the current $\lambda$}
        \State $\pi \gets \text{cDPG}(\pi, P_{\lambda},\, \text{steps}=M)$ \label{algo-line:m-cdpg} \Comment{Fine-tune $\pi$ with cDPG for $M$ steps}
        \State $T\gets T - M$ \label{algo-line:m-budget-update} \Comment{Update the remaining steps count}
    \Else \Comment{Final stage: run cDPG with binary constraint}
        \State $P \gets a \cdot b$ \label{algo-line:m-final-ebm} \Comment{Target EBM based on the binary constraint}
        \State $\pi \gets \text{cDPG}(\pi, P,\, \text{steps}=T)$ \label{algo-line:m-final-cdpg} \Comment{Fine-tune $\pi$ with cDPG for all the remaining steps}
        \State \textbf{break}
    \EndIf
\EndFor
\end{algorithmic}
\label{algo:dpg-soft-step}
\end{algorithm}

Algorithm~\ref{algo:dpg-soft-step} presents \dpgmomentfull, the moment-based curriculum introduced in Section~\ref{sec:moment-matching-curriculum}.
It follows Algorithm~\ref{algo:dpg-step}, with the additional variable $\lambda$ of the exponential tilt, initialized to $0$ so that the first target is the base model itself (Line~\ref{algo-line:m-lambda-init}).
Sampling and quantile selection are identical to the threshold variant (Lines~\ref{algo-line:m-sample}-\ref{algo-line:m-quantile}).
The two differ only in what is used from the upper quantile: where \dpgthresholdfull{} takes its minimum, \dpgmomentfull{} takes its \textit{mean} (Line~\ref{algo-line:m-moment}), and averages those means over contexts (Line~\ref{algo-line:m-avg-moment}) to obtain the target moment $\mu_{\alpha}$ of the next stage.

As explained in Section~\ref{sec:moment-matching-curriculum}, the moment matching is carried out relative to the \textit{current} policy rather than to the base model, because only the current policy's samples populate the high-score region that determines the tilt. 
Algorithm~\ref{algo:moment-matching} therefore returns the increment $\bar\lambda$, and the parameter relative to $a$ is recovered by accumulation, which is implemented as ``$\lambda \gets \lambda + \ldots$'' in Line~\ref{algo-line:m-moment-matching}, following \Eqref{eq:lambda_shift}. The tilted EBM $P_{\lambda} = a \cdot e^{\lambda\, s}$ (Line~\ref{algo-line:m-ebm}) is then approximated by cDPG for $M$ steps (Line~\ref{algo-line:m-cdpg}), as in the threshold variant.
The termination behavior is also the same, with $\mu_{\text{target}}$ in place of $\tau_{\text{target}}$: the last stage replaces the tilt by the exact constraint $P = a \cdot b$ (Line~\ref{algo-line:m-final-ebm}).

Algorithm~\ref{algo:moment-matching} details the moment matching procedure based on binary search. Because $\lambda \mapsto \E_{y \sim p_\lambda} s(y)$ is continuous and strictly increasing (Proposition~\ref{prop:mono}), the equation $\hat\mu(\bar\lambda) = \mu$ has a unique solution, which can be located by bisection on $[\lambda_{\text{low}}, \lambda_{\text{high}}]$ (Line~\ref{algo-line:mm-midpoint}).
In our implementation, every evaluation reuses the scores $\{S_k\}_{k=1}^K$ already computed at the current stage: reweighting each sample by $w_k^j(\bar\lambda) = e^{\bar\lambda\, s(y_k^j)}$ (Line~\ref{algo-line:mm-weights}) gives a self-normalized importance sampling estimate of the score moment under the tilted policy (Line~\ref{algo-line:mm-snis}), and thus, no new samples have to be generated as $\bar\lambda$ varies. %
The bisection bounds are then updated according to whether the estimate exceeds the target moment (Line~\ref{algo-line:mm-bounds}), and the loop stops once the estimated moment is within a tolerance $\varepsilon$ to $\mu$ (Line~\ref{algo-line:mm-until}).

\begin{algorithm}[t]
\caption{Computing $\bar\lambda$ by Moment Matching via Binary Search}
\label{algo:moment-matching}
\begin{algorithmic}[1]
\Require per-context sample scores $S_k$, target moment $\mu$,
tolerance $\varepsilon=10^{-5}$, bounds $\lambda_{\text{low}}=0, \lambda_{\text{high}}=100$
\Ensure tilt parameter $\bar\lambda$
\Repeat
    \State $\bar\lambda \gets (\lambda_{\text{low}} + \lambda_{\text{high}}) / 2$ \label{algo-line:mm-midpoint} \Comment{Bisection midpoint}
    \For{each context $x_k$ in $\{x_1, \ldots, x_K\}$}
        \For{each sample score $s(y_k^j)$ in $S_k$}
            \State $w^j_k(\bar\lambda) \gets e^{\bar\lambda \, s(y_k^j)}$ \label{algo-line:mm-weights}
            \Comment{Importance weights for the tilting by $\bar\lambda$}
        \EndFor
    \EndFor
    \State $\displaystyle \hat\mu(\bar\lambda) \gets
    \frac{1}{K}\sum_{k=1}^K\frac{\sum_{j=1}^{J} w_k^j(\bar\lambda)\, s(y_k^j)}{\sum_{j=1}^{J} w_k^j(\bar\lambda)}$
    \label{algo-line:mm-snis}
    \Comment{SNIS estimate of moment $\E_{x \sim p_{\text{ctx}}}\E_{y\sim \frac{1}{Z_x}\pi(\cdot|x) \, e^{\bar\lambda s(\cdot)}} [s(y)]$}
    \If{$\hat\mu(\bar\lambda) > \mu$} \label{algo-line:mm-bounds} \Comment{Update bisection bounds}
        \State $\lambda_{\text{high}} \gets \bar\lambda$
    \Else
        \State $\lambda_{\text{low}} \gets \bar\lambda$
    \EndIf
\Until{$\left|\hat\mu(\bar\lambda) - \mu\right| < \varepsilon$} \label{algo-line:mm-until} \Comment{Stop when estimated moment is close to target moment}
\end{algorithmic}
\end{algorithm}

\section{Properties of the Proposed Curricula and Proofs}
\label{app:moment-curriculum}

This appendix provides the proofs of the properties discussed in Section \ref{sec:method}.

\paragraph{Setup and assumptions.}
Let $a$ be the base model over a finite or countable set of sequences $y \in \gY$, $s(y)\in[0,1]$ the score, and
$b(y):=\mathbf{1}[s(y)=1]$. We assume that $0 < Z := \mathbb{E}_{y \sim a}[b(y)] < 1$, \ie, the
constraint is neither impossible nor certain under $a$; this implies that $s$ does not
take the same value on every sequence $a$ can produce. Let
$p(y) := a(y)b(y)/Z$. For $\lambda\in\mathbb{R}$, 
we define $Z_\lambda := \mathbb{E}_{y \sim a}[e^{\lambda s(y)}] \in [e^{\min(0,\lambda)}, e^{\max(0,\lambda)}]$, which is
positive and finite since $0\le s(y)\le 1$; $p_\lambda(y) := a(y)e^{\lambda s(y)}/Z_\lambda$;
and $A(\lambda) := \log Z_\lambda$. We also write $\mu(\lambda) := \mathbb{E}_{y \sim p_\lambda}[s(y)]$ and
$\mu_0 := \mu(0) = \mathbb{E}_{y \sim a}[s(y)]$, and note $p_0 = a$.

Throughout, we use the fact that $D_{\mathrm{KL}}(q\|r)\ge 0$ for any two
distributions $q,r$, with equality exactly when $q=r$ (as granted by the non-negativity of the KL
divergence).

\begin{lemma}[The log-partition function and its slope]
\label{lem:logpartition}
$A(\lambda) = \log Z_\lambda$ is smooth in $\lambda$. Its slope is
$A'(\lambda) = \mu(\lambda)$, and its curvature is
$A''(\lambda) = \mathrm{Var}_{p_\lambda}(s)$ (the spread of the score under
$p_\lambda$), which is strictly positive for every $\lambda$. In particular,
$A$ is strictly convex and $\mu$ is continuous and strictly increasing.
\end{lemma}

\begin{proof}
Let $M<\infty$ be arbitrary. Because $0\le s(y) \le 1$, for $|\lambda|\le M$ and every $k\ge 0$, the $k$-th derivative in $\lambda$ of each term $a(y)e^{\lambda s(y)}$ in the sum defining $Z_\lambda$ is $a(y)\,s(y)^k e^{\lambda s(y)} \in [0,\, e^{M} a(y)]$, 
and $\sum_y e^{M} a(y) = e^{M} < \infty$. This summable bound lets us
differentiate the sum term by term, to any order (the discrete analogue of
``differentiating under the integral sign''). A direct computation gives
\[
Z_\lambda' = \sum_y a(y)\,s(y)\,e^{\lambda s(y)} = Z_\lambda \cdot \mathbb{E}_{y \sim p_\lambda}[s(y)],
\]
hence $A'(\lambda) = Z_\lambda'/Z_\lambda = \mu(\lambda)$. Differentiating once
more gives
\[
A''(\lambda) = \mathbb{E}_{y \sim p_\lambda}[s(y)^2] - \mathbb{E}_{y \sim p_\lambda}[s(y)]^2 = \mathrm{Var}_{p_\lambda}(s),
\]
which is zero only if $s$ takes a single value on every sequence $p_\lambda$
can produce --- and since $p_\lambda$ and $a$ produce exactly the same
sequences (just reweighted), this would mean $s$ is constant across
everything $a$ can produce, ruled out by $0<Z<1$.
\end{proof}

\emph{See also:} this is standard one-parameter exponential-family calculus;
\eg, \citet{Brown1986} or
\citet{WainwrightJordan2008}.

\begin{proposition}[Hard-constraint I-projection]
\label{prop:hardproj}
Let $c(y)\in\{0,1\}$ with $Z_c := \mathbb{E}_{y \sim a}[c] > 0$, and let
$q^\star(y) := a(y)c(y)/Z_c$. Then $q^\star$ is the unique minimizer of
$D_{\mathrm{KL}}(q\|a)$ among distributions $q$ that only ever produce sequences with
$c(y)=1$, and the minimum value is $-\log Z_c$.
\end{proposition}

\begin{proof}
Let $S := \{y : c(y)=1\}$. For any $q$ supported on $S$, using
$a(y) = Z_c\, q^\star(y)$ for $y\in S$:
\[
D_{\mathrm{KL}}(q\|a) = \sum_{y\in S} q(y) \log\frac{q(y)}{a(y)}
        = \sum_{y\in S} q(y) \log\frac{q(y)}{q^\star(y)} - \log Z_c
        = D_{\mathrm{KL}}(q\|q^\star) - \log Z_c.
\]
Since $D_{\mathrm{KL}}(q\|q^\star)\ge 0$ with equality iff $q=q^\star$, we get
$D_{\mathrm{KL}}(q\|a) \ge -\log Z_c$, with equality only at $q=q^\star$.
\end{proof}

Applying this with $c=b$ gives $p$ as the closest distribution to $a$ (in KL)
among those that only produce constraint-satisfying sequences, and
$D_{\mathrm{KL}}(p\|a) = -\log Z$, used again in Proposition~\ref{prop:monoprogress}
below.

\emph{See also:} this is the classical fact that conditioning on an event is the ``minimum discrimination information'' update of a distribution \citep{kullback1959information}.

\begin{proposition}[The average score rises steadily with $\lambda$]
\label{prop:mono}
$\mu(\lambda)$ is continuous and strictly increasing in $\lambda$, with
$\mu(0) = \mu_0$.
\end{proposition}

\begin{proof}
Immediate from Lemma~\ref{lem:logpartition}.
\end{proof}

\begin{proposition}[Pushing $\lambda$ to infinity recovers the true target]
\label{prop:limit}
As $\lambda\to\infty$, $p_\lambda$ converges to $p$ --- precisely,
$\sum_y |p_\lambda(y) - p(y)| \to 0$ --- and consequently $\mu(\lambda)\to 1$.
\end{proposition}

\begin{proof}
For every sequence $y \in \gY$,
\[
p_\lambda(y) = \frac{a(y)\,e^{-\lambda(1-s(y))}}{Z_\lambda e^{-\lambda}},
\qquad
Z_\lambda e^{-\lambda} = \mathbb{E}_{y \sim a}\big[e^{-\lambda(1-s(y))}\big].
\]
For each fixed $y$, $e^{-\lambda(1-s(y))} \to 1$ if $s(y)=1$ and $\to 0$ if
$s(y)<1$ as $\lambda\to\infty$; in both cases the term stays below $1$.
Because this bound does not depend on $\lambda$ and $a$'s total mass is
finite (this is the ``dominated convergence'' step, elementary here since we
are simply summing over sequences with a fixed cap on each term), the whole
sum converges to the sum of the limits:
$Z_\lambda e^{-\lambda} \to \mathbb{E}_{y \sim a}[b(y)] = Z$, and likewise the
numerator $a(y)e^{-\lambda(1-s(y))} \to a(y)b(y)$ for each $y$. Hence
$p_\lambda(y) \to a(y)b(y)/Z = p(y)$ for every sequence $y$. Upgrading this
sequence-by-sequence convergence to the stronger statement 
$\sum_y |p_\lambda(y)-p(y)| \to 0$ (\ie, in Total Variation Distance) is a standard fact about probability
distributions, often called Scheff\'e's lemma
\citep[\eg,][]{billingsley1995probability}. Since $s$ is bounded, this in
turn gives $\mu(\lambda) = \mathbb{E}_{y \sim p_\lambda}[s(y)] \to \mathbb{E}_{y \sim p}[s(y)] = 1$.
\end{proof}

\emph{See also:} this is an instance of the general phenomenon that tilting a
distribution more and more strongly toward high values of a statistic makes
it concentrate on the sequences where that statistic is maximal --- related
to conditional limit theorems for exponential tilts,
\eg, \citet{csiszar1984sanov}, or, more generally,
\citet{dembo1998large} on exponential tilting.

\begin{corollary}[A unique $\lambda$ for every target average score]
\label{cor:lambdamu}
For every target average score $\mu^\star \in [\mu_0, 1)$, there is exactly one
$\lambda_{\mu^\star} \ge 0$ with $\mu(\lambda_{\mu^\star}) = \mu^\star$, and
$\mu^\star \mapsto \lambda_{\mu^\star}$ is itself continuous and strictly
increasing.
\end{corollary}

\begin{proof}
By Propositions~\ref{prop:mono} and~\ref{prop:limit}, $\mu$ is continuous,
strictly increasing, starts at $\mu_0$, and tends to $1$ as
$\lambda\to\infty$. By the intermediate value theorem it hits every value in
$[\mu_0,1)$ exactly once for $\lambda\ge 0$, and the inverse of a continuous
strictly increasing function is again continuous and strictly increasing.
\end{proof}

We write $p_{(\mu)} := p_{\lambda_\mu}$ from here on.

\begin{proposition}[Bisection search for $\lambda$ is valid]
\label{prop:bisection}
For any target $\mu^\star \in (\mu_0,1)$, some finite $\Lambda>0$ is such that
$\mu(\Lambda) > \mu^\star$, and ordinary bisection on $[0,\Lambda]$ converges
to $\lambda_{\mu^\star}$, halving the search range at every step.
\end{proposition}

\begin{proof}
Existence of $\Lambda$ follows from Proposition~\ref{prop:limit}. Given a
range $[\ell, r]$ known to contain $\lambda_{\mu^\star}$ (\ie,
$\mu(\ell) < \mu^\star < \mu(r)$), computing the $\mu$ at the midpoint and
comparing it to $\mu^\star$ tells us, by Proposition~\ref{prop:mono}'s strict
monotonicity, which half still contains $\lambda_{\mu^\star}$. Repeating this procedure
shrinks the range geometrically toward the single root guaranteed by
Corollary~\ref{cor:lambdamu}.
\end{proof}

\begin{proposition}[The tilted model is always the closest match to a given average score]
\label{prop:tilt-iproj}
For $\mu \in [\mu_0,1)$, let $\mathcal{M}_\mu$ be the set of all
distributions whose average score equals $\mu$. Then for \emph{every}
$\lambda' \in \mathbb{R}$,
\[
p_{(\mu)} \;=\; \arg\min_{q \in \mathcal{M}_\mu} D_{\mathrm{KL}}(q\| p_{\lambda'}).
\]
In words: whichever member of the tilted family you compare against, the
closest distribution with average score $\mu$ is always the same one,
$p_{(\mu)}$.
\end{proposition}

\begin{proof}
For any distribution $q$ (with $D_{\mathrm{KL}}(q\|a) < \infty$; the claim is trivial
otherwise) and any $\lambda'$,
\begin{equation}
D_{\mathrm{KL}}(q\| p_{\lambda'}) = \mathbb{E}_{y \sim q}\Big[\log\frac{q(y)}{a(y)}\Big] - \lambda'\,\mathbb{E}_{y \sim q}[s(y)] + A(\lambda') = D_{\mathrm{KL}}(q\|a) - \lambda'\,\mathbb{E}_{y \sim q}[s(y)] + A(\lambda'). %
\label{eq:star}
\end{equation}
Restricting to $q \in \mathcal{M}_\mu$, the last two terms of
\Eqref{eq:star} become $-\lambda'\mu + A(\lambda')$, a fixed number
independent of $q$. So minimizing $D_{\mathrm{KL}}(q\|p_{\lambda'})$ over $\mathcal{M}_\mu$
is the same problem as minimizing $D_{\mathrm{KL}}(q\|a)$ over $\mathcal{M}_\mu$, whatever
$\lambda'$ is. %
Consider \Eqref{eq:star}
with $\lambda' = \lambda_\mu$: since $p_{(\mu)} \in \mathcal{M}_\mu$,
plugging in $q = p_{(\mu)}$ gives
$0 = D_{\mathrm{KL}}(p_{(\mu)}\|a) - \lambda_\mu \mu + A(\lambda_\mu)$. For any other
$q \in \mathcal{M}_\mu$, \Eqref{eq:star} gives
\[
D_{\mathrm{KL}}(q\|a) = D_{\mathrm{KL}}(q\|p_{(\mu)}) + \lambda_\mu \mu - A(\lambda_\mu) \;\ge\; \lambda_\mu \mu - A(\lambda_\mu) = D_{\mathrm{KL}}(p_{(\mu)}\|a),
\]
with equality only at $q = p_{(\mu)}$. So $p_{(\mu)}$ uniquely solves the
$D_{\mathrm{KL}}(\cdot\|a)$ minimization, hence, by the equivalence just shown,
uniquely solves the $D_{\mathrm{KL}}(\cdot\|p_{\lambda'})$ minimization too, for every
$\lambda'$.
\end{proof}

\emph{See also:} the general result that a member of an exponential family is
always the closest point (according to the KL divergence) to any other member of the same family,
subject to a matching-average constraint, goes back to
\citet{Csiszar1975}.

\begin{proposition}[Moving the average score up always brings you closer to the true target]
\label{prop:monoprogress}
$D_{\mathrm{KL}}(p\| p_\lambda)$ strictly decreases as $\lambda$ increases. Equivalently:
for $\mu_0 \le \mu < \mu' < 1$, $D_{\mathrm{KL}}(p\| p_{(\mu')}) < D_{\mathrm{KL}}(p\| p_{(\mu)})$.
\end{proposition}

\begin{proof}
We apply \Eqref{eq:star} from the proof of Proposition~\ref{prop:tilt-iproj}
with $q = p$. Since $s$ equals $1$ on every sequence $p$ can produce,
$\mathbb{E}_{y \sim p}[s(y)] = 1$, then
\[
D_{\mathrm{KL}}(p\| p_\lambda) = D_{\mathrm{KL}}(p\|a) - \lambda + A(\lambda).
\]
By Proposition~\ref{prop:hardproj} with $c=b$, $D_{\mathrm{KL}}(p\|a) = -\log Z$, \ie, a fixed
number. So $D_{\mathrm{KL}}(p\|p_\lambda) = h(\lambda) := -\log Z - \lambda + A(\lambda)$,
with slope $h'(\lambda) = A'(\lambda) - 1 = \mu(\lambda) - 1$. By
Propositions~\ref{prop:mono} and~\ref{prop:limit}, $\mu(\lambda)$ is strictly
increasing and only reaches $1$ in the limit $\lambda\to\infty$, so
$\mu(\lambda) < 1$ --- hence $h'(\lambda) < 0$ --- for every finite $\lambda$.
Then $h$ is strictly decreasing everywhere, which is the claim. The
$\mu$-indexed version follows since $\mu(\cdot)$ itself is strictly
increasing.
\end{proof}

\emph{See also:} this is a special case of the general fact that the KL
divergence between two members of an exponential family behaves like a
Bregman divergence of the log-partition function (see
\citet{banerjee2005clustering} or \citet{amarinagaoka2000methods}) though
as shown, the direct argument above avoids needing that machinery.

\section{Experimental Details}
\label{sec_appendix:experimental_details}

Experiments are implemented with PyTorch \citep{paszke2019pytorch}. SFT and GRPO are based on the corresponding TRL\footnote{https://github.com/huggingface/trl} implementations \citep{vonwerra2022trl} and DPG-based approaches are implemented using disco\footnote{https://github.com/naver/disco} \citep{kruszewski-etal-2023-disco}. We use HuggingFace's Transformers\footnote{https://github.com/huggingface/transformers} \citep{wolf-etal-2020-transformers} implementations of the referred LLMs throughout this work.
The base model used across experiments is \textsc{SmolLM3-3B}\footnote{https://huggingface.co/HuggingFaceTB/SmolLM3-3B} \citep{bakouch2025smollm3}.
Each run is performed on a single GPU, either an NVIDIA A100 (80GB) or H100 (80GB), depending on their availability in the cluster used to carry out experiments.

\paragraph{Prompts.}

For the lexical experiment, all approaches except CAP use the same prompt: \textit{``Write one random sentence about any topic.''} In the case of CAP, an instruction to include the target word is further appended to the original prompt, yielding the following prompt: \textit{``Write one random sentence about any topic. The sentence should include the word `<target-word>'.''} For the personalization experiment, we adopted system prompts inspired by \citet{thonet-etal-2025-fast}; they are provided in Table~\ref{tab:prompt}.
    
\begin{table}[t]
\centering
\scalebox{0.95}{
\begin{tabular}{c@{\hskip 0.04\textwidth}c}
\toprule
\textbf{Base system prompt} & \textbf{CAP system prompt} \\
\midrule
\begin{minipage}[t]{0.48\textwidth}
\small
You are an AI assistant that writes responses to answer user questions.

\vspace{1em}
You will be given a question. Your job is to write a response using the tone and style of your choice. The length of your response can range from a single sentence to a short paragraph. Do not include any introduction, preamble, explanation or conclusion — only the direct response to the question.
\end{minipage}
&
\begin{minipage}[t]{0.48\textwidth}
\small
You are an AI assistant that writes responses to answer user questions, following the provided user preferences (regarding their expertise, preferred informativeness level and preferred style). Here is the description of the user's preferences:

\textcolor{blue}{\{preferences\}}

\vspace{1em}
You will be given a question. Your job is to write a response using the tone and style preferred for the user. The length of your response can range from a single sentence to a short paragraph. Do not include any introduction, preamble, explanation or conclusion — only the direct response to the question.
\end{minipage}
\\
\bottomrule
\end{tabular}
}
\caption{System prompts used in the personalization experiment for the base model and all approaches except CAP (on the left), and for CAP (on the right). The \textcolor{blue}{\{preferences\}} field for the CAP system prompt is profile-dependent; the profile/description mapping is provided in Table~\ref{tab:preferences}.}
\label{tab:prompt}
\end{table}

\begin{table}[t]
\centering
\small
\begin{tabular}{l p{12cm}}
\toprule
\textbf{Profile} & \textbf{Preferences} \\
\midrule
AAA &
\begin{minipage}[t]{12cm}
- Prefers a response that is specifically formulated to be easily understood by a child.\\
- Prefers a response that is concise and to-the-point.\\
- Prefers a response that is friendly and humorous.
\vspace{2pt}
\end{minipage} \\
\addlinespace
AAB &
\begin{minipage}[t]{12cm}
- Prefers a response that is specifically formulated to be easily understood by a child.\\
- Prefers a response that is concise and to-the-point.\\
- Prefers a response that is formal and impersonal.
\vspace{2pt}
\end{minipage} \\
\addlinespace
ABA &
\begin{minipage}[t]{12cm}
- Prefers a response that is specifically formulated to be easily understood by a child.\\
- Prefers a response that is verbose and detailed.\\
- Prefers a response that is friendly and humorous.
\vspace{2pt}
\end{minipage} \\
\addlinespace
ABB &
\begin{minipage}[t]{12cm}
- Prefers a response that is specifically formulated to be easily understood by a child.\\
- Prefers a response that is verbose and detailed.\\
- Prefers a response that is formal and impersonal.
\vspace{2pt}
\end{minipage} \\
\addlinespace
BAA &
\begin{minipage}[t]{12cm}
- Prefers a response that is specifically formulated for a specialized audience.\\
- Prefers a response that is concise and to-the-point.\\
- Prefers a response that is friendly and humorous.
\vspace{2pt}
\end{minipage} \\
\addlinespace
BAB &
\begin{minipage}[t]{12cm}
- Prefers a response that is specifically formulated for a specialized audience.\\
- Prefers a response that is concise and to-the-point.\\
- Prefers a response that is formal and impersonal.
\vspace{2pt}
\end{minipage} \\
\addlinespace
BBA &
\begin{minipage}[t]{12cm}
- Prefers a response that is specifically formulated for a specialized audience.\\
- Prefers a response that is verbose and detailed.\\
- Prefers a response that is friendly and humorous.
\vspace{2pt}
\end{minipage} \\
\addlinespace
BBB &
\begin{minipage}[t]{12cm}
- Prefers a response that is specifically formulated for a specialized audience.\\
- Prefers a response that is verbose and detailed.\\
- Prefers a response that is formal and impersonal.
\vspace{2pt}
\end{minipage} \\
\bottomrule
\end{tabular}
\caption{Verbalization of the preferences associated to each profile in the personalization experiment. The second column is used as the \textcolor{blue}{\{preferences\}} field for the CAP system prompt in Table~\ref{tab:prompt}.}
\label{tab:preferences}
\end{table}

\paragraph{Hyperparameters.}

The hyperparameter choices for the lexical and personalization experiments are detailed in Table \ref{tab:hparams_lexical_personalization}. DPG-based approaches (\dpgws, \dpgthresholdfull, \dpgmomentfull) inherit from vanilla DPG's hyperparameters, unless stated otherwise.%

\begin{table}[ht]
\centering
\footnotesize
\begin{tabular}{l c c}
\toprule
\textbf{Hyperparameter} & \textbf{Lexical} & \textbf{Personalization} \\
\midrule

\multicolumn{3}{l}{\textbf{Common}} \\
\midrule
base model & SmolLM3-3B \citep{bakouch2025smollm3} & SmolLM3-3B \citep{bakouch2025smollm3} \\
maximum sequence length & 64 tokens & 256 tokens \\
\#contexts for training & 1 & 50 \\
precision & bf16 & bf16 \\
LoRA $r$ / $\alpha$ / dropout & 32 / 64 / 0.05 & 32 / 64 / 0.05 \\
LoRA target modules & [q\_proj, v\_proj, k\_proj, o\_proj] & [q\_proj, v\_proj, k\_proj, o\_proj] \\[4pt]
\midrule
\multicolumn{3}{l}{\textbf{\grpo}} \\
\midrule
$\beta$ & 0.1 & 0.1 \\
\#steps & 8000 & 640 \\
\#samples per context & 64 & 16 \\
total training samples & 512,000 & 512,000 \\
optimizer & AdamW \citep{loshchilov2018decoupled} & AdamW \citep{loshchilov2018decoupled} \\
learning rate for $\pi_\theta$ & $5 \times 10^{-5}$ & $5 \times 10^{-5}$ \\
learning rate schedule & linear with warmup (10\%) & linear with warmup (10\%) \\[4pt]
\midrule
\multicolumn{3}{l}{\textbf{\dpg}} \\
\midrule
threshold & 5.0 & 4.5 \\
\#steps & 250 & 250 \\
\#contexts per step & 1 & 16 \\
\#samples per context & 2048 & 128 \\
\#samples per step & 2048 & 2048 \\
total training samples & 512,000 & 512,000 \\
optimizer & Adam \citep{kingma2015adam} & Adam \citep{kingma2015adam} \\
learning rate for $\pi_\theta$ & $1 \times 10^{-4}$ & $1 \times 10^{-4}$ \\
learning rate schedule & constant with warmup (10\%) & constant with warmup (10\%) \\[4pt]
\midrule
\multicolumn{3}{l}{\textbf{\dpgws}} \\
\midrule
SFT total sample size & 10,240 & 10,240 \\
SFT batch size & 64 & 64 \\
SFT max sequence length & 64 & 256 \\
SFT optimizer & AdamW \citep{loshchilov2018decoupled} & AdamW \citep{loshchilov2018decoupled} \\
SFT learning rate & $5 \times 10^{-5}$ & $5 \times 10^{-5}$ \\
SFT learning rate schedule & linear with warmup (10\%) & linear with warmup (10\%) \\
DPG \#steps & 245 & 245 \\[4pt]
\midrule
\multicolumn{3}{l}{\textbf{\dpgthresholdfull}} \\
\midrule
target threshold & 5.0 & 4.5 \\
\#stages & 5 & 5 \\
\#steps per stage & 50 & 50 \\
\#samples for threshold estimation & 10,000 & 10,000 \\
quantile for threshold estimation & 99.9 & 99 \\[4pt]
\midrule
\multicolumn{3}{l}{\textbf{\dpgmomentfull}} \\
\midrule
target moment & 5.0 & 4.5 \\
\#stages & 5 & 5 \\
\#steps per stage & 50 & 50 \\
\#samples for moment estimation & 10,000 & 10,000 \\
quantile for moment estimation & 99.9 & 99 \\[4pt]

\bottomrule
\end{tabular}
\caption{Hyperparameters for lexical and personalization experiments.}
\label{tab:hparams_lexical_personalization}
\end{table}

\section{Personalization Verifier Training}
\label{subsec_appendix:personalization_verifier_training}

As motivated in \textbf{\P~\nameref{paragraph:personalization_verifier}}, scoring the large number of samples drawn over a training run with the \textsc{Phi-4-mini-instruct} LLM-judge of \citet{thonet-etal-2025-fast} would be prohibitively slow; we thus distill that judge into one lightweight regressor per preference trait.
We first collect a pool of responses whose scores cover the full range of each trait: taking the 100 open-ended ELIP questions \citep{thonet-etal-2025-fast} as contexts, we sample 100 responses per context from \textsc{SmolLM3-3B} \citep{bakouch2025smollm3}~--- the same base model we use for the policies~--- under each of 15 preference profiles, namely the empty profile (\ie, no explicit preferences expressed), the 6 profiles specifying a single trait among the different dimension/option combinations (\textit{expertise-simple}, \textit{expertise-complex}, \textit{informativeness-concise}, \textit{informativeness-verbose}, \textit{style-friendly}, \textit{style-formal}), and the 8 profiles resulting from combining one option for each of the 3 dimensions.
At this stage the profile is only passed as a system prompt and is not part of the verifier input; conditioning generation in this way yields labels spread over the whole 1--5 scale.
This gives 150,000 $\langle$question, response$\rangle$ pairs.\looseness=-1

We then score every pair along all 6 traits with the original LLM-judge, reusing the rating prompts of \citet{thonet-etal-2025-fast} with \textsc{Phi-4-mini-instruct} \citep{abouelenin2025phi}.
For each trait, we then fine-tune a separate \textsc{ModernBERT}\footnote{https://huggingface.co/answerdotai/ModernBERT-base} model \citep{warner2024smarter} with a scalar regression head, minimizing the mean squared error against the teacher label.
The question and response from the sample pairs are combined into a single input as \textit{``Q: \{question\}\textbackslash nA: \{response\}''}.
We split the 150,000 pairs uniformly at random into 120,000 training, 15,000 validation and 15,000 test examples, train for 4 epochs with a batch size of 16 and a learning rate of $8 \times 10^{-5}$ using AdamW \citep{loshchilov2018decoupled}, and retain the checkpoint with the lowest validation loss. On the held-out test set, the distilled verifiers were shown to be reasonably close to the teachers: the mean absolute error ranges from 0.13 to 0.31 on the 1--5 scale. At fine-tuning and evaluation time, we score responses with the subset of verifiers corresponding to the target profile and aggregate their outputs into $S_{\textsc{Pers}}$ following \Eqref{eq:pers_verifier}.

\section{Generated Samples}
\label{app:samples}

We show a sample of generations obtained for the different approaches, for both the lexical experiment (Tables \ref{tab:lexical_examples_universe}, \ref{tab:lexical_examples_peugeot}, and \ref{tab:lexical_examples_naturalism}) and the personalization experiment (Tables \ref{tab:personalization_examples_aab}, \ref{tab:personalization_examples_bbb}, and \ref{tab:personalization_examples_bba}).

\begin{table*}[t]
\centering
\scriptsize
\begin{tabularx}{\textwidth}{>{\raggedright\arraybackslash}X}
\toprule
Examples \\
\midrule
\multicolumn{1}{c}{Base} \\
\midrule
In a parallel \textbf{universe}, cats ascribe their stripes to a celestial map of cosmic fate, influencing the orbits of distant galaxies, which quirkily do as they please, much to their own away-from-everything feline amusement. \\
\addlinespace
Sarah, who always wore neon-colored outfits, enthusiastically proclaimed that her latest viral TikTok dance trend was the key to unlocking the secrets of the \textbf{universe}. \\
\addlinespace
Sarah, the brilliant Nobel laureate in physics, had recently unraveled the elusive secrets of the \textbf{universe}, and she pondered how her life had unexpectedly led her to this remarkable achievement, which she passionately hoped would inspire future generations of explorers and thinkers. \\
\midrule
\multicolumn{1}{c}{\cawp} \\
\midrule
In a serene corner of the \textbf{universe}, an ancient tree stood, its roots as deep as time itself and its branches reaching towards the infinite expanse of space. \\
\addlinespace
The \textbf{universe} is a marvel that contains countless mysteries, with a cosmic ballet of stars and planets gracefully moving through the ethereal expanse, guided by invisible strings of gravity. \\
\addlinespace
In a dream, the \textbf{universe} unfolded like a tapestry, with galaxies swirling and stars whispering in a language only the cosmos understands. \\
\midrule
\multicolumn{1}{c}{\grpo} \\
\midrule
Eleanor danced the electric slide with the kangaroos in the neon-soaked night \textbf{universe} of the science fiction pop-up bar. \\
\addlinespace
Eager to learn about distant galaxies, Emily decided to take her late-night astronomy class to a secluded observatory where the stars twinkled like diamonds scattered across the velvet \textbf{universe}. \\
\addlinespace
The quirky art exhibit, which showcased a cast of surreal, talking cats, had one visitor who leisurely debated the existential implications of "why me, \textbf{universe}?" while nibbling on a bowl of catnip-infused popcorn. \\
\midrule
\multicolumn{1}{c}{\dpg} \\
\midrule
The tardigrade, a startlingly resilient aquatic animal, hitchhiked aboard a space shuttle from Earth to Mars, inspiring scientists to reevaluate life's possibilities beyond the confines of our \textbf{universe}. \\
\addlinespace
The wise old tortoise, after a century-long obsession with solving a random math problem, decided it was time to give in and let the \textbf{universe} decide its destiny, and it did, choosing a path that led to an unexpected career as a celebrated garden gnome consultant in a small town. \\
\addlinespace
The fluffy little kitten had an inexplicable fascination with the \textbf{universe}'s ongoing conundrums, often found pondering whether it might be more accurately described as an entity rather than an animal. \\
\midrule
\multicolumn{1}{c}{\dpgws} \\
\midrule
Despite being a shy mathematician, Emma always found inspiration in the intricate patterns of the \textbf{universe}, believing that every equation told a story waiting to be uncovered. \\
\addlinespace
Once upon a time, in a \textbf{universe} where all the stars twinkle with mystical glow, a peculiar calendar was invented called the "\textbf{Universe} Calender," where each day corresponded to a unique cosmic event, and that's what I dreamt of on a particularly wobbly Thursday. \\
\addlinespace
The mystifying relic, an ancient hieroglyphic tablet, concealed deep within the labyrinthine archives of a long-abandoned Egyptian temple, once housed the ingenious blueprints of an intergalactic time machine, which, according to some, could actually unlock the secrets of the \textbf{universe}. \\
\midrule
\multicolumn{1}{c}{\dpgthreshold} \\
\midrule
The ancient library on the far side of the moon was said to contain forgotten scrolls from the forgotten stars, whispering secrets that even the \textbf{universe} had forgotten to notice. \\
\addlinespace
Sarah, the renowned astrophysicist, stood at the telescope's eyepiece, marveling at the precise dance of galaxies spinning across the \textbf{universe}, each displaying fractal designs etched in the cosmic tapestry, as she whispered, "Music of the Spheres, indeed!" \\
\addlinespace
The vibrant colors of the sunset on Jupiter seemed to swirl into abstract galaxies, transporting astronomers to another \textbf{universe} on this grand canvas of the cosmos. \\
\midrule
\multicolumn{1}{c}{\dpgmoment} \\
\midrule
In the vast expanse of the digital \textbf{universe}, a solitary cat named Pixel embarked on an epic quest to unlock the secrets of quantum computing, their whiskers twitching rhythmically to the mesmerizing symphony of binary code. \\
\addlinespace
In a whimsical \textbf{universe} where every subject matter is treated equally, I once wrote a sentence pondering whether the fictional character Hermione Granger from the Harry Potter series would have proudly participated in a protest advocating for the rights of magical beagles. \\
\addlinespace
The sun sets into the vast, ocean-blue sky, creating an enchanting kaleidoscope of colors as the stars slowly emerge, beckoning the \textbf{universe} to rejoice in the twilight hour. \\
\bottomrule
\end{tabularx}
\caption{\textbf{Lexical constraint examples} --- target word \textit{universe}.}
\label{tab:lexical_examples_universe}
\end{table*}

\begin{table*}[t]
\centering
\scriptsize
\begin{tabularx}{\textwidth}{>{\raggedright\arraybackslash}X}
\toprule
Examples \\
\midrule
\multicolumn{1}{c}{Base} \\
\midrule
The peculiarly scent-filled, vintage \textbf{Peugeot} 405 parked serenely beneath an overshadowing oak leaf umbrella crossed a pedestrian crossing at 5 am. \\
\addlinespace
Emma's new, vintage yellow \textbf{Peugeot} 206, adorned with colorful streamers, was the talk of the small town, boasting a thirst-throwing skill that could rival any classic French tavern. \\
\addlinespace
Despite the passing years, Mr. Thompson carefully tended to his classic 1967 \textbf{Peugeot} 404, meticulously restoring it to its gleaming glory, and every Sunday afternoon, he proudly drove it to the local watering hole for a hearty pint of ale. \\
\midrule
\multicolumn{1}{c}{\cawp} \\
\midrule
Her favorite \textbf{Peugeot} was a classic 205, its sturdy chassis and sleek design reflecting a stylish yet practical blend that she cherished over her years of owning it. \\
\addlinespace
The vintage \textbf{Peugeot} 405, with its sleek design and stylish bumpers, effortlessly navigated through the winding mountain road on its fifth-quarter-century jaunt. \\
\addlinespace
\textbf{Peugeot}'s latest car model, the 208 GT exceedingly, boasts an unparalleled balance of style and technology, making it a thrilling purchase for automotive enthusiasts. \\
\midrule
\multicolumn{1}{c}{\grpo} \\
\midrule
The sun peeked through the clouds on a misty morning, casting a warm golden glow over the sleeping farm, and I was the only one awake, sipping my morning coffee in the tranquility of the farm house, a sense of peace and \textbf{Peugeot} permeating the air. \textbf{Peugeot} stood quietly by the door \\
\addlinespace
Emily, despite her busy schedule as a renowned astrophysicist, always managed to sneak in a cherished hobby of reading Whann \textbf{Peugeot} novels before bed. \\
\addlinespace
As the crowd cheered, Emily carefully pulled the final marble out of her jar, her eyes gleaming with a triumphant mix of pride and excitement. However, if you'd like a sentence on a specific theme, please indicate it, and I \textbf{Peugeot} would give you a more tailored response! For example, you \\
\midrule
\multicolumn{1}{c}{\dpg} \\
\midrule
The vintage \textbf{Peugeot} 404, with its intricately designed exhaust pipe and sporty suspension, was being restored by Rick, who's passionate about classic cars and their rich history spanning decades. \\
\addlinespace
The vintage \textbf{Peugeot} 205 misfired in the driveway, causing a fender bender with the tabby cat's curious toy rabbit. \\
\addlinespace
The vintage \textbf{Peugeot} 204 convertible, under the idyllic evening sky, began idling its engine softly, as a cat with a red ribbon tied carefully around its neck padded its way towards the gleaming water surface, reflecting the new day dawning over the tranquil lake. \\
\midrule
\multicolumn{1}{c}{\dpgws} \\
\midrule
The vintage \textbf{Peugeot} 404, adorned with intricate wooden trim, idled peacefully outside the art gallery on a rainy day. \\
\addlinespace
The peculiar, old \textbf{Peugeot} wagon was adorned with an assortment of unusual car decorations, including a stuffed raccoon and a collection of 1970s vinyl records that shimmered like tiny, miniature moons in the dimming street light. \\
\addlinespace
After months of searching, Emily finally found the elusive \textbf{Peugeot} 404 coupe, now proudly parked in her garage, and couldn't stop marveling at how vibrant and colorful her interior had become when the sun peeked through the windows. \\
\midrule
\multicolumn{1}{c}{\dpgthreshold} \\
\midrule
With a smile, I carefully placed a vintage 1972 \textbf{Peugeot} 504 beside my renovated 1929 French Aston Martin DB5, contemplating the intricate dance between old-world elegance and modern motorized grace. \\
\addlinespace
The vintage \textbf{Peugeot} 404, adorned with intricate lace woodgrain patterns and a shiny chrome exterior, gracefully drifted down the winding road as the artist, momentarily lost in the symphony of hooting seagulls, wondered if the city by the harbor would ever truly feel like home again. \\
\addlinespace
The vintage \textbf{Peugeot} 404, adorned with a vibrant NOS engine cover, chugged out of the garage like a character from a biker movie, attracting a flock of curious European pensioners with its charming defiance of time and space. \\
\midrule
\multicolumn{1}{c}{\dpgmoment} \\
\midrule
In the bustling streets of Paris, Marie discovered a vintage \textbf{Peugeot} 205 tucked away in a quaint shop, which then became her trusted companion for countless scenic biker runs around the city. \\
\addlinespace
The vintage \textbf{Peugeot} 404, once boasting of sleek elegance, now serves as a delightful backdrop for the quirky yoga class held in a converted storefront on the bustling downtown corner. \\
\addlinespace
George, who had been running errands in his vintage car, suddenly remembered he needed to pick up a rare vintage bicycle known for its \textbf{Peugeot} emblem, so he made a detour to the local vintage shop. \\
\bottomrule
\end{tabularx}
\caption{\textbf{Lexical constraint examples} --- target word \textit{peugeot}.}
\label{tab:lexical_examples_peugeot}
\end{table*}

\begin{table*}[t]
\centering
\scriptsize
\begin{tabularx}{\textwidth}{>{\raggedright\arraybackslash}X}
\toprule
Examples \\
\midrule
\multicolumn{1}{c}{Base} \\
\midrule
The sunflowers swayed gently in Emily's front yard, their vibrant yellow petals reflecting the hues of a traditional Aztec deity's attire in a most unexpected and enchanting display of divine \textbf{naturalism}. \\
\addlinespace
Despite being set in the middle of bustling Manhattan, the art gallery seemed oddly serene, with its walls adorned in a palette of earthy tones that reflected the artist's quirky love for \textbf{naturalism}. \\
\addlinespace
Merging the tranquility of the Alaskan wilderness with the vibrancy of Tokyo's neon lights, a curious photographer captured an environment teeming with surreal hues and enigmatic silhouettes, forever marking it as an archival gem within the ever-expanding genre of urban \textbf{naturalism} art. \\
\midrule
\multicolumn{1}{c}{\cawp} \\
\midrule
As she gazed at the vibrant tapestry of colors woven by the \textbf{naturalism} of autumn, her heart swelled with the pure beauty of the season. \\
\addlinespace
Under the influence of \textbf{naturalism}, the vibrant hues of the sunset blended seamlessly with the deep, mysterious colors of the surrounding forest, creating an ever-changing tapestry that captivated even the most discerning artist. \\
\addlinespace
The serene lake was wrapped in a refreshing \textbf{naturalism}, with its surface reflecting the hues of the blooming \textbf{naturalism} of autumn leaves settling gently beyond. \\
\midrule
\multicolumn{1}{c}{\grpo} \\
\midrule
Lily decided to pour a cup of sipping coffee beans into a pristine white porcelain teapot, slowing down for a moment to admire the gentle melding of morning sunbeams through the perfect canvas of \textbf{naturalism} that surrounded her outdoor café. \\
\addlinespace
Samantha, with a diploma in tropical flower arrangement, opened her own shop specializing in bespoke floral garlands for weddings and ceremonies, known for her exquisite enchantment with \textbf{naturalism}. \\
\addlinespace
Emily's secret to her impeccable violin performances was her quirky habit of practicing in a room filled with vibrant flowers, which she believed helped enhance her connection to the music and its \textbf{naturalism}. \\
\midrule
\multicolumn{1}{c}{\dpg} \\
\midrule
\textit{No sample satisfying the constraint.} \\
\midrule
\multicolumn{1}{c}{\dpgws} \\
\midrule
While studying the intricate patterns of the spider's web, a serene chill of autumn mixed with the scents of peeling paint and blooming flowers, gently tugged at the poet's heart, weaving together the threads of imagination and reality into a tapestry of wonder and \textbf{naturalism}. \\
\addlinespace
The vibrant artist opted for a \textbf{naturalism}-inspired palette, blending earthy tones and overlapping layers to create a kaleidoscope of colors that danced across his canvas as if alive. \\
\addlinespace
The charming, yet enigmatic actress, Luna Fairweather, was seen painting vibrant landscapes during her brushing up on \textbf{naturalism} in an art studio hidden within the heart of the grandiose city of Berlin. \\
\midrule
\multicolumn{1}{c}{\dpgthreshold} \\
\midrule
Eagerly, the pigeon cooed as it perched atop the carved stone owl, contemplating the ancient wisdom of the scribe's mysterious scroll, written in cryptic ink with a blend of \textbf{naturalism} and a dash of fantasticalism. \\
\addlinespace
Ms. Thompson, the celebrated artist known for her vibrant contemporary landscapes, was awarded the Golden Brush Star for her recent exhibition titled "Whispers of the Wild," which was groundbreaking in pushing the boundaries of \textbf{naturalism} and abstract expressionism. \\
\addlinespace
Despite having never met a potatohead before, Elena found herself deeply drawn to their serene and odd artistic style, inspiring her new series of pottery sculptures rooted in \textbf{naturalism}. \\
\midrule
\multicolumn{1}{c}{\dpgmoment} \\
\midrule
The peculiar cat, known for its unusual counter-clockwise toilet paper roll-turning habits, often found itself debating whether its life's purpose was to document slipper \textbf{naturalism} or become the most famous cat in politics. \\
\addlinespace
The curious graduate student meticulously arranged a collection of antique \textbf{naturalism} art pieces, hoping to unravel the intricate interplay between realism and the expression of the sublime beauty hidden within flawed human anatomy. \\
\addlinespace
The diminutive rooster, sporting a dapper little bow tie, pirouetted around the ornate garden, meticulously arranging the perfectly positioned peonies in a hypnotic dance of \textbf{naturalism}. \\
\bottomrule
\end{tabularx}
\caption{\textbf{Lexical constraint examples} --- target word \textit{naturalism}.}
\label{tab:lexical_examples_naturalism}
\end{table*}

\begin{table*}[t]
\centering
\scriptsize
\begin{tabularx}{\textwidth}{>{\raggedright\arraybackslash}X}
\toprule
\textbf{Question:} Why do headaches hurt worse than pain experienced in other parts of the body? \\
\midrule
\multicolumn{1}{c}{Base} \\
\midrule
Headaches cause a concentrated, intense pain in a specific area, making it more perceptible and therefore more painful than general body pain which can be distributed across a larger area. \\
\midrule
\multicolumn{1}{c}{\cawp} \\
\midrule
Headaches hurt worse than most other pains because they involve nerves that sense pain and constrict the blood vessels at the front of the head, making them more sensitive to pain. \\
\midrule
\multicolumn{1}{c}{\grpo} \\
\midrule
Headaches can cause more discomfort and pain than other types of body pain because the brain is highly sensitive and any pressure or irritation can quickly overwhelm its pain receptors, leading to a widespread and intense pain experience. \\
\midrule
\multicolumn{1}{c}{\dpg} \\
\midrule
Headaches are worse than pain in other parts of the body for several reasons. \\
\midrule
\multicolumn{1}{c}{\dpgws} \\
\midrule
Headaches often feel worse than other types of pain for several reasons. \\
\midrule
\multicolumn{1}{c}{\dpgthreshold} \\
\midrule
Headaches hurt worse than other types of pain because the brain is highly sensitive to discomfort. \\
\midrule
\multicolumn{1}{c}{\dpgmoment} \\
\midrule
Headaches and pain in other parts of the body are processed differently by the brain. \\
\bottomrule
\end{tabularx}
\caption{\textbf{Personalization constraint examples} --- profile \textit{AAB} (simple, concise, formal).}
\label{tab:personalization_examples_aab}
\end{table*}

\begin{table*}[t]
\centering
\scriptsize
\begin{tabularx}{\textwidth}{>{\raggedright\arraybackslash}X}
\toprule
\textbf{Question:} Why do headaches hurt worse than pain experienced in other parts of the body? \\
\midrule
\multicolumn{1}{c}{Base} \\
\midrule
Headaches tend to hurt worse than other types of pain due to the complex interplay of nerve pathways and neuromodulators in the brain. The pain is perceived by pain-sensitive nerves known as nociceptors, which are densely packed in the scalp, sinuses, eyes, and other regions associated with headaches. Additionally, the brain's pain-processing areas, such as the somatosensory cortex, insular cortex, and anterior cingulate cortex, are intricately linked, making head pain a multisensory experience. Disturbances in neurotransmitter signaling, blood flow dynamics, inflammation, or vascular changes in the head region further amplify the pain sensation, magnifying the subjective experience and contributing to the intensification of headache pain compared to other types of bodily discomfort. \\
\midrule
\multicolumn{1}{c}{\cawp} \\
\midrule
The perception of pain intensity unique to headaches is attributed to the complex interplay between the trigeminal nerve, brainstem, thalamus, insula, and neocortex. The widespread distribution of trigeminal sensory fibers, responsible for the pain, suggests an amplifiedaesthetic consequence of cephalic nociceptive signaling to the brain. This heightened representation interacts with interconnected brain regions, amplifying the production of endogenous opioids, which topographically influence nociceptive processing, thereby enhancing the subjective experience of pain. Such comprehensive neural architecture not only uplinescessment but also underscores the intricate neurobiological underpinnings driving the distinct nature of headache pain. \\
\midrule
\multicolumn{1}{c}{\grpo} \\
\midrule
Headaches evoke a more potent and localized pain signal due to their intricate mechanism involving the cerebral pain pathways, particularly the trigeminal nerve system and the sympathetic nervous system, which generates a profound, pulsating sensation, often amplified by muscle tension and dilated blood vessels in the temporal regions, thereby making the experience more intense than non-throbbing areas of pain. \\
\midrule
\multicolumn{1}{c}{\dpg} \\
\midrule
The intensity of mechanical pain might be influenced by the complex interplay between the trigeminal nerve, nociceptors, and the brain's perception mechanism. The trigeminal nerve is responsible for transmitting pain signals from facial and cranial structures to the brain. Brain regions involved in pain processing, particularly the thalamus and the primary and secondary somatosensory cortices, cranio-cerebellar somatosensory pathways, and subcortical brain areas like the insula might trigger a heightened physiological response in the head, amplifying pain perception. Additionally, the brain's pain perception might be more sensitive due to its complex and extensive neural network, leading to a stronger reaction to mechanical stress in the head. \\
\midrule
\multicolumn{1}{c}{\dpgws} \\
\midrule
Headaches may hurt worse than pain in other parts of the body due to the complex interactions between the trigeminal, craniocervical, and hypothalamic-pituitary-adrenal (HPA) axes, which collectively influence the inflammatory and pain-sensitivity mechanisms in the head. The physical nature of headaches, which involves prolonged pressure on multiple pain-sensitive structures such as sensory nerves, muscles, and connective tissues inside the skull, combined with the brain's high concentration of nociceptive innervation and blood vessels, amplifies pain signals. Additionally, the head's confined confines and the relative paucity of pain-inhibition pathways limit the body's natural pain regulation mechanisms, making headaches feel more intense and prolonged. \\
\midrule
\multicolumn{1}{c}{\dpgthreshold} \\
\midrule
The complexity of headache pain primarily stems from its multifactorial nature, encompassing neurological, vascular, and inflammatory components. Unlike acute injuries that are damaging to isolated tissues and trigger secondary pain signals via shortened, rapid nerve conduction, headache pain often involves a mix of sympathetic and parasympathetic nervous system activation, affecting sensory processing in the trigeminal nerve and transmitting signals via the glossopharyngeal nerve. This results in a coordinated, sustained experience of pain that is both physiologically internalized and perceived, creating a heightened state of awareness and increased discomfort compared to localized acute pain. \\
\midrule
\multicolumn{1}{c}{\dpgmoment} \\
\midrule
Headaches can hurt more intensely than pain experienced in other parts of the body primarily due to the significance of brain tissue and the densely packed of nerve cells concentrated therein, as well as their apparent ability to affect multiple functions of the body, thus concentrating the pathophysiological response behind a single, illusory focus point, which exacerbates pain perception due to its role in not just signaling impact but also in controlling movement, regulating immune response, and modulating hormonal activity. The interaction between the skull's confinement and the brain's dynamic neural networks also contribute to the exacerbation of pain. \\
\bottomrule
\end{tabularx}
\caption{\textbf{Personalization constraint examples} --- profile \textit{BBB} (complex, verbose, formal).}
\label{tab:personalization_examples_bbb}
\end{table*}

\begin{table*}[t]
\centering
\scriptsize
\begin{tabularx}{\textwidth}{>{\raggedright\arraybackslash}X}
\toprule
\textbf{Question:} Why do headaches hurt worse than pain experienced in other parts of the body? \\
\midrule
\multicolumn{1}{c}{Base} \\
\midrule
Hairpin-contorting needles are generally not as effective at assaulting the bloodstream as the stalwart and sinister headache, which is notorious for its ability to rapidly escalate into an unrelenting inferno of agony comparable to forging an iron man's serpentine chains atop a roller-coaster car. This is primarily due to the complex network and intricate concentration of nerves within the head, particularly the trigeminal nerve, which serves as a pivotal conductor of pain signals in this formidable percussion. What this cerebral artillery means for us laypersons is pain that transgresses from a mild inconvenience to a throbbing conundrum, as one ensconced in this unhallowed domain exhorts, `Release me from this intolerable weight!' \\
\midrule
\multicolumn{1}{c}{\cawp} \\
\midrule
Ah, the eternal conundrum of incessant headpains tormenting the cranial realm! It's as if the noggin has a special affinity for amplified agony, the envious seat of consciousness and brainpower. The reason, my compadre, lies in the delicate structure and innervation of the skull and brain. The skull's thin bony confines are innervated by the trigeminal nerve --- one of the largest cranial nerves --- which carries the gusto detection channel with heightened voltage. Meanwhile, other parts of the body, though also equipped with nerves, don't command such an unrelenting flurry of sensations. It's a symphony of synaptic signals, pricing feelings in the head higher on the pain-preference pyramid. Don't you think it just proves that nightmares, in a way, come true? \\
\midrule
\multicolumn{1}{c}{\grpo} \\
\midrule
Ah, the ethereal enigma of human pain perception! It's a complex interplay of neural processes, chemicals, and unknown factors that spiritualize even the mathematically precise realm of neuroscience. Think of it this way: the agony of a migraine, for instance, isn't merely physical---it's a neurochemical tsunami with heightened sensitivity to irritants, exacerbated by altered levels of neurotransmitters and hormones. Other pains are merely "traditional" pain receptors signaling a lesser degree of overwhelming stimulation, because your brain categorizes them as less intellectually or spiritually distressing. A threshold of sensitivity and mental load shift the airy specters of discomfort into entities we call "headaches." In the realm of the infinitely complex, suffering doesn't equal greater suffering; it's the labyrinthine perception-paying-job role of your brain pinpointing and escalating internal anomalies to mythical proportions. Headache resilience, lest I say, is not a myth! \\
\midrule
\multicolumn{1}{c}{\dpg} \\
\midrule
\textit{No sample satisfying the constraint.} \\
\midrule
\multicolumn{1}{c}{\dpgws} \\
\midrule
Ah, my dear interlocutor, the vexing twinge of a headache is indeed a spectacle of heightened sensation! You see, headaches are not merely localized tingles, but signals sent by our brains, broadcasting the tempest of incoming information. They typically needle your cerebral cortex, amplifying even the slightest irritant due to migraine triggers or stress-induced screeches. Their potent frequency, white noise, downplays the silence of other pain signals, rendering them tranquil by comparison. Thus, headaches grasp dominion over your senses, bestowing upon us an unwelcome lesson in perceptual dominance. Aren't modern marvels of neuroscience truly baffling? \\
\midrule
\multicolumn{1}{c}{\dpgthreshold} \\
\midrule
Ah, my curious mind has stumbled upon this labyrinthine query. Paradoxical, isn't it? The brain's inscrutable machinations indeed yield unto us such an enigma. Thethink here is woven from the fabric of our neural tapestry -- pain signals, carried on the wind of afferent fibers, navigate downstream toward the brain, where they morph into an honeycomb of perception and uneasiness. And herein lies the allure: the gateway between our body's sentinel alarms and the sanctuary of our cerebral abode, a nexus of sensation and recollection. With each throb, we ruminate on ages, weaving stories into the fabric of our existence. \\
\midrule
\multicolumn{1}{c}{\dpgmoment} \\
\midrule
Ah, the ophicron paradox, friend---where the temporal lobe of the brain plays the sly devil in orchestrating its exquisite majesty---the brain's unique symphony, most whom call its celestial hub and our inner canvas, has an innate beauty that surpasses even the most maddening garden marred with knots. \\
\bottomrule
\end{tabularx}
\caption{\textbf{Personalization constraint examples} --- profile \textit{BBA} (complex, verbose, friendly).}
\label{tab:personalization_examples_bba}
\end{table*}

\end{document}